\PassOptionsToPackage{numbers}{natbib}
\documentclass{article}

\usepackage[main, final]{neurips_2026}

\usepackage[utf8]{inputenc} %
\usepackage[T1]{fontenc}    %
\usepackage{hyperref}       %
\usepackage{url}            %
\usepackage{booktabs}       %
\usepackage{graphicx}       %
\usepackage{amsmath}        %
\usepackage{amssymb}        %
\usepackage{amsthm}         %
\usepackage{amsfonts}       %
\usepackage{nicefrac}       %
\usepackage{microtype}      %
\usepackage{xcolor}         %
\usepackage{multirow}       %
\usepackage{diagbox}        %
\usepackage{subcaption}
\usepackage{wrapfig}
\usepackage{tikz}

\newtheorem{theorem}{Theorem}[section]
\newtheorem{proposition}[theorem]{Proposition}
\newtheorem{lemma}[theorem]{Lemma}
\newtheorem{corollary}[theorem]{Corollary}
\newtheorem{definition}[theorem]{Definition}

\newcommand{\bp}{\mathbf{p}}
\newcommand{\bx}{\mathbf{x}}

\usetikzlibrary{arrows.meta,positioning,calc}
\definecolor{satTurquoise}{HTML}{93D2D6}
\definecolor{satSage}{HTML}{91B989}
\definecolor{satSalmon}{HTML}{EB816F}
\definecolor{satAmber}{HTML}{F6C66E}
\definecolor{satOutline}{HTML}{485456}
\tikzset{
  sat/node/.style={draw=satOutline, line width=0.48pt},
  sat/variable/.style={sat/node, circle, inner sep=0pt, minimum size=5.5mm},
  sat/clause/.style={sat/node, rounded corners=1mm, fill=white,
    inner sep=0.6pt, minimum width=7.5mm, minimum height=4.6mm},
  sat/positive/.style={draw=black!65, line width=0.52pt},
  sat/negative/.style={draw=black!72, line width=0.52pt,
    dash pattern=on 2.2pt off 1.6pt}
}

\tikzset{
  vcg/var/.style={
    circle, draw, thick,
    fill=white,
    minimum size=7mm,
    inner sep=1pt,
  },
  vcg/clause/.style={
    circle, draw, thick,
    fill=black,
    text=white,
    opacity=0.7,
    minimum size=4mm,
    inner sep=2pt,
    font=\small
  },
  vcg/edge/.style={
    line width=2pt,
    opacity=0.9
  },
  vcg/pos edge/.style={vcg/edge, black!80},
  vcg/neg edge/.style={vcg/edge, black!80, dotted},
  vcg/curve/.style={bend left=0},
}

\newcommand{\VcgVar}[3][]{\node[vcg/var,#1] (#2) {#3}}
\newcommand{\Clause}[3][]{\node[vcg/clause,#1] (#2) {#3}}
\newcommand{\PosEdge}[3][vcg/curve]{\draw[vcg/pos edge, #1] (#2) to (#3)}
\newcommand{\NegEdge}[3][vcg/curve]{\draw[vcg/neg edge, #1] (#2) to (#3)}

\title{On the fundamentals of gradient-based SAT solvers}

\author{%
  Nikolaos Karalias\thanks{Equal contribution.} \\
  MIT \\
  \texttt{stalence@mit.edu}
  \And
  Saku Peltonen\footnotemark[1] \\
  ETH Z\"urich \\
  \texttt{speltonen@ethz.ch}
  \And
  Nikita Kostin\footnotemark[1] \\
  TUM \\
  \texttt{nikita.kostin@tum.de}
  \AND
  Stefanie Jegelka \\
  TUM and MIT \\
  \texttt{stefje@mit.edu}
}

\begin{document}

\maketitle

\begin{abstract}
\spaceskip=.24em plus .12em minus .10em\relax
\looseness=-1
Gradient-based methods have received increasing attention for Boolean satisfiability, both in neural-network-based solvers and broadly as continuous local search techniques. We study how problem structure, formula representation, and neural network architecture affect optimization.
We adopt a unified probabilistic perspective in which gradient descent adjusts the probability that each variable is true.
Under independent sampling, the expected number of unsatisfied clauses is a multilinear, generally nonconvex function of these probabilities.
We show that this objective is an upper bound on the probability that a sampled assignment fails to satisfy the formula. We give sufficient conditions for projected gradient descent to find globally optimal solutions. For three-colorable graphs with linearly many triangles per edge, polynomially many random restarts suffice to find a proper three-coloring with high probability. We also highlight an important obstacle posed by formula symmetries.  Formula symmetries can trap gradient descent in invariant subspaces that contain no satisfying assignment.
To remedy this, we show that formula transformations commonly used as SAT preprocessing tools can be repurposed to modulate the optimization landscape. We analyze their effect on problem structure, smoothness, tightness, and expressivity barriers of the neural network.
Empirically, across several benchmarks, these transformations can improve gradient-descent performance. Our experiments also indicate that transformations can improve data efficiency and inference-time performance in self-supervised neural SAT solving. Finally, we demonstrate that neural-parametrized gradient descent can improve over input-space gradient descent across several datasets.
\end{abstract}

\section{Introduction}
Modern advances in machine learning and differentiable programming have drawn increased attention to
gradient-based methods for hard discrete optimization problems. Boolean satisfiability (SAT) is a canonical example in this category as a problem of central importance in computer science \citep{karp1975computational}. Its broad scope
has produced a rich tapestry of insights from a wide range of perspectives and fields. This includes the study of symmetries and symmetry-breaking predicates for solvers
\citep{crawford1996symmetry,shlyakhter2007generating}, community structure in industrial instances \citep{newsham2014impact,ansotegui2019community}, phase
transitions and solution-space geometry
\citep{cheeseman1991really,mezard2002analytic,achlioptas2006solution,krzakala2007gibbs},
continuous relaxations and semidefinite programming approaches
\citep{goemans1995improved,lee2015lower}, heavy-tailed runtime behavior and restart strategies \citep{gomes2000heavy,williams2003connections},
and probabilistic techniques for certifying satisfiability
\citep{moser2010constructive,achlioptas2016focused,gebauer2016local}. The
dominant approaches to SAT are still highly specialized discrete algorithms,
including conflict-driven clause-learning solvers and stochastic local search
methods \citep{biere2013lingeling,selman1993local,een2005effective}. Their
success depends strongly on the representation and structure of the input
formula, including preprocessing, learned clauses, locality, and symmetry
breaking.

At the same time, a broad landscape of diverse methods for gradient-based techniques has emerged. It includes continuous and
Fourier/Walsh-Fourier formulations for SAT and hybrid Boolean constraints
\citep{kyrillidis2020fouriersat,kyrillidis2021continuous,sato2021matsat,zhang2024diffsat,cen2025massively},
differentiable MaxSAT layers and solvers
\citep{wang2019satnet,liu2021can,hosny2024torchmsat,moriyama2025graph},
learning-enhanced hybrid solvers and CDCL guidance \citep{wang2021neurocomb, tonshoff2025learning},
and neural SAT architectures trained through self-supervised objectives
\citep{ozolins2022goal,li2023g4satbench, yau2024graph}. Despite these developments, there is a lack of overall theoretical direction and understanding of fundamental design principles. Our goal in this work is to establish core insights that can guide the development of more successful gradient-based methods. Due to the scope of the problem, establishing insights that carry over to all the aforementioned settings is a nearly impossible undertaking. Consequently, we focus on a simple but general formulation that treats the problem as minimization of a multilinear polynomial objective over the hypercube. This objective represents the expected number of clause violations under a product distribution of independent variables. The minimization is performed with gradient descent, either directly
over the variables, or through the parameters of a model. This view captures important parts
of Fourier-expansion-based SAT methods and of many self-supervised neural combinatorial optimization methods
\citep{karalias2020erdos,karalias2022neural,karalias2025geometric,ozolins2022goal,wenkel2024general},
physics-inspired neural combinatorial optimization
\citep{schuetz2022combinatorial,krutsky2025binarizing}, and
dataless neural networks
\citep{alkhouri2022differentiable,jena2023differentiable,velasquez2026dataless}.

Many key factors that affect the continuous problem mirror those in the discrete setting: symmetry obstructions, initializations, the structure of the formula, and the dynamics of the search algorithm (gradient descent in this case). Our goal is to provide a unifying perspective through a comprehensive set of theoretical results that cover all those aspects.
Our contributions are as follows.
\begin{list}{\textbullet}{%
  \setlength{\leftmargin}{1.2em}%
  \setlength{\labelwidth}{0.7em}%
  \setlength{\labelsep}{0.5em}%
}
  \item We relate our objective to the Fourier expansion objective used in continuous SAT methods. We show that it upper-bounds the exact product-measure probability of unsatisfiability, characterize the tightness of this bound and discuss its effect on optimization.

  \item We give sufficient conditions under which projected gradient descent
  converges to zero expected-unsat objective on satisfiable instances. These
  conditions indicate the role of initialization and yield explicit convergence
  certificates for certain formula families, including a polynomial-restart
  guarantee for three-coloring under a common-neighbor condition, without
  a supplied coloring.

  \item We analyze symmetry obstructions and show that gradient descent can be
  trapped in invariant subspaces induced by formula symmetries, and that
  1-WL-style message-passing neural parametrizations impose related restrictions
  through the architecture.

  \item We propose to use formula transformations to alter the optimization landscape and show how they affect the smoothness of the objective,
  bound tightness, product-measure probabilities, and symmetry structure. We also show how transformations can break symmetry barriers.

  \item Empirically, we validate these mechanisms on specific symmetric families of instances and on a wider range of benchmark instances. The experiments show that our convergence certificates can
  predict projected-gradient success and that formula transformations can improve
  gradient-descent performance. To investigate the effects of parametrization, we also compare neural-parametrized  gradient descent with direct input-space optimization. Finally, we show that transformations can improve data efficiency and inference-time performance in self-supervised neural SAT solving.
\end{list}

\section{Preliminaries}
\label{sec:sat-maxsat-background}

\noindent\textbf{Definitions and notation.}
Throughout the paper, a CNF instance is denoted by $T=(V,\Phi)$, where $V=\{v_1,\dots,v_n\}$ is the set of Boolean variables and
$
\Phi=C_1\land\cdots\land C_m
$
is a conjunction of clauses. A literal is either a variable $v_i$ or its negation $\neg v_i$, and a clause is a disjunction of literals. We assume that tautological clauses have been removed, so no clause contains both a variable and its negation. For each clause $C_j$, let $N^+(j)$ be the set of indices appearing positively in $C_j$, let $N^-(j)$ be the set of indices appearing negated in $C_j$, and let
$
A(j)=N^+(j)\cup N^-(j),
 a(C_j)=|A(j)|.
$
We use $\bx\in\{0,1\}^n$ for a Boolean assignment, with $x_i=1$ denoting $v_i=\mathrm{True}$ and $x_i=0$ denoting $v_i=\mathrm{False}$. We use $p\in[0,1]^n$ for Bernoulli marginals, and $\mu_p$ for the product measure with independent coordinates satisfying $\Pr_{X\sim\mu_p}[X_i=1]=p_i$. An assignment satisfies $\Phi$ if $\Phi(\bx)=1$. The feasible set of satisfying assignments is
$\mathcal{C}=\{\bx\in\{0,1\}^n : \Phi(\bx)=1\}.
$
The SAT decision problem asks whether $\mathcal{C}$ is nonempty; algorithmically, one usually seeks an assignment in $\mathcal{C}$ when such an assignment exists. For ease of exposition, we focus our attention on CNF SAT, although many of the results below do not depend on this particular encoding. We also define the signed typed variable--clause graph \(G_T\). Its nodes are
the variables \(v_i\) and the clauses \(C_j\), with node types distinguishing
variables from clauses. There is an edge between \(v_i\) and \(C_j\) whenever
\(i\in A(j)\); the edge label is \(+\) if \(i\in N^+(j)\) and \(-\) if
\(i\in N^-(j)\). Here, ``typed'' means that color refinement and message passing
respect the variable/clause node types, in addition to the signed edge labels.

The standard optimization variant of the problem is MAX-SAT, which asks for an assignment satisfying as many clauses of a CNF formula as possible. For convenience, we work with the equivalent minimization variant, MinUNSAT, which counts violated clauses: for a CNF instance $T=(V,\Phi)$, define
$
V_T(\bx)=\sum\nolimits_{j=1}^{m}\mathbf{1}\!\left[C_j(\bx)=0\right].
$
MinUNSAT asks for an assignment minimizing $V_T(\bx)$ over $\{0,1\}^n$. A CNF formula is satisfiable when the minimum possible value of $V_T$ is zero.

\noindent\textbf{Continuous optimization setup.}
In the continuous optimization perspective used throughout the paper, we associate
one marginal with each Boolean variable. These marginals are determined by real-valued optimization variables. Abstractly, let
\(z\in\mathcal Z\subseteq\mathbb R^k\) denote these continuous variables, and let
\(\pi:\mathcal Z\to[0,1]^n\) map them to Bernoulli marginals
\(p=\pi(z)\). For direct marginal optimization one can take
\(\mathcal Z=[0,1]^n\) and \(\pi(z)=z\); for an unconstrained parametrization
one may take \(\mathcal Z=\mathbb R^n\) and \(\pi_i(z)=\sigma(z_i)\). For neural parametrizations, $z$ are the parameters of the neural network that outputs $p$. A
continuous SAT formulation is then a differentiable surrogate
\(\mathcal L_T:[0,1]^n\to\mathbb R\), viewed as a real-valued extension of a
discrete SAT or MinUNSAT objective. Under a parametrization \(\pi\), the
objective optimized in the variables \(z\) is \(F_T(z):=\mathcal L_T(\pi(z))\).
Gradient descent updates the continuous variables by
\[
z^{t+1}=z^t-\eta\nabla F_T(z^t),
\]
possibly followed by projection when \(\mathcal Z\) is constrained. The
resulting marginals \(p^t=\pi(z^t)\) can later be decoded into a Boolean
assignment.

\noindent\textbf{Roadmap.}
In Section~\ref{sec:objective-properties}, we introduce the standard expected
violated-clause objective and interpret it as a union bound on the exact
product-measure unsatisfiability probability. We characterize its tightness and
discuss how tightening the bound can help or hinder optimization.
Section~\ref{sec:gd-convergence} then gives sufficient conditions for projected
gradient descent to converge to zero expected clause violations, enabling
recovery of a satisfying assignment. Section~\ref{sec:gd-invariant-subspaces}
examines symmetry obstructions that can trap gradient descent in an invariant
subspace with no satisfying solution under symmetric initialization.
Section~\ref{sec:parametrizing-gd-nn} shows how architecture and input features
can restrict a neural solver's attainable marginals, regardless of the
optimizer. Motivated by these obstructions, we study satisfiability-preserving
formula transformations in Section~\ref{sec:augmentations-main}, showing how
they can break symmetry barriers while also changing the objective's tightness
and smoothness bounds. Section~\ref{sec:experiments} presents experiments on
neural and direct optimization.

\section{Gradient descent on multilinear polynomials for SAT}
\label{sec:SAT_GD}

In this section, we study the properties of the continuous version of the
MinUNSAT problem. We use a standard construction that extends a discrete
function on the vertices \(\{0,1\}^n\) of the hypercube to a continuous
function on the entire hypercube \([0,1]^n\)
\citep{dughmi2009submodular,karalias2022neural}. To obtain a continuous
formulation of the MinUNSAT objective \(V_T\), we take its expectation under
the product measure \(\mu_p\) with marginals \(p\in[0,1]^n\).
At a vertex \(\bx\), this measure
assigns probability one to \(\bx\), so the extension agrees with \(V_T\) there.
For a clause \(C_j\), the violation probability under \(\mu_p\) is the monomial
\(q_j(p):=\Pr_{X\sim\mu_p}[C_j(X)=0]
=\prod_{i\in N^+(j)}(1-p_i)\prod_{i\in N^-(j)} p_i\). This gives the
expected-unsat objective:
\begin{equation}
\label{eq:inst-loss}
\mathcal{L}_T(p)\;
\triangleq \; \mathbb{E}_{X \sim \mu_p}[V_T(X)]
=\sum\nolimits_{j=1}^m q_j(p).
\end{equation}
Several works in the literature on continuous SAT and CSP optimization use
Walsh-Fourier expansions of Boolean constraints
\citep{kyrillidis2020fouriersat,kyrillidis2021continuous,cen2025massively,cen2025fouriercsp}.
A key observation is that, for CNF-SAT, the clausewise Fourier expansion often used in those works is essentially equivalent to
Eq.~\eqref{eq:inst-loss}.
To see this, let \(s\in[-1,1]^n\)  where \(s_i=-1\) corresponds to Boolean
true and \(s_i=+1\) to Boolean false, and set \(p_i=(1-s_i)/2\). For a clause
\(C\), write \(\psi_C(s)\) for its clausewise Fourier contribution. %
\begin{proposition}[Clausewise Fourier expansions and expected clause violations]
\label{prop:fourier-shift}
For a clause \(C\), under the change of variables \(p_i=(1-s_i)/2\), the
clausewise Fourier term satisfies \(\psi_C(s)=2q_C(p)-1\), where
\(q_C(p):=\Pr\nolimits_{X\sim\mu_p}[C(X)=0]\).
\end{proposition}
Summing over clauses gives \(\sum_{C\in\Phi}\psi_C(s)=2\mathcal L_T(p)-m\).
This is the violated-clause form of the randomized-rounding identity in
FourierSAT \citep[Theorem~3]{kyrillidis2020fouriersat}, and it follows directly
from our definition of \(\mathcal L_T\) as the expected number of violated
clauses. Hence, our results straightforwardly extend to those objectives. Additionally, \(\mathcal L_T\) is the \emph{multilinear extension} of \(V_T\). It is a continuous proxy for unsatisfiability because its discrete minimizers
correspond to assignments that minimize the number of violated clauses.
Using the method of conditional expectation, we can decode any marginal
vector \(p\) into a Boolean assignment that violates at most
\(\mathcal L_T(p)\) clauses \citep{alon2016probabilistic,raghavan1988probabilistic}.
The expectation perspective highlights connections with self-supervised
machine-learning approaches to combinatorial optimization that use expectations
or continuous extensions as smooth training objectives for neural networks
\citep{karalias2020erdos,wang2022unsupervised,karalias2022neural,bu2024tackling,sanokowski2024diffusion,nerem2024differentiable,kollovieh2024expected,mundinger2025neural,karalias2025geometric}.
Before we examine this connection more closely in
Section~\ref{sec:parametrizing-gd-nn}, we discuss some fundamental
properties of \(\mathcal L_T\).

\subsection{Properties of the objective}
\label{sec:objective-properties}

We first study the smoothness of the objective~\eqref{eq:inst-loss}.
Smoothness is a standard regularity condition in first-order optimization
\citep{nesterov2018lectures}. Here we can bound the smoothness constant
in terms of the maximum clause width and the maximum variable degree.
\begin{proposition}[Global smoothness of the expected violated-clause objective] \label{thm:smoothness}
Fix a CNF instance $T=(V,\Phi)$ with $\Phi=C_1\land\cdots\land C_m$. Let
\(w:=\max_j a(C_j)\) be the maximum clause width and
\(\Delta:=\max_i\big|\{\,j:\, i\in A(j)\,\}\big|\) the maximum variable degree.
Then \(\mathcal{L}_T\) is globally \((w-1)\Delta\)-smooth on \([0,1]^n\) with respect to the
Euclidean norm, and in particular
\begin{align}\label{eq:smooth-claim}
\|\nabla^2 \mathcal{L}_T(p)\|_2 \;\le\; (w-1)\Delta, \; \text{ for all } p\in[0,1]^n.
\end{align}
\end{proposition}
How often does a random assignment violate \(\Phi\)? It suffices to violate
one clause. Summing the clause violation probabilities gives a union bound.
\begin{proposition}[The expected violated-clause objective upper-bounds the exact unsat probability]
\label{prop:union-bound}
Let \(p\in[0,1]^n\), and let \(X\sim\mu_p\). Then
\(\Pr[\Phi(X)=0]\le \mathcal{L}_T(p)\).
\end{proposition}
When does the union bound exactly equal the probability that \(\Phi\) is
unsatisfied? The union bound counts the probability of each violating
assignment once per violated clause. The exact probability counts each
such assignment only once.
\begin{proposition}[Tightness of the union-bound objective]
\label{thm:hitting-cnf}
Let \(T=(V,\Phi)\) be a CNF instance with non-tautological clauses, and let
\(P_\Phi(p):=\Pr_{X\sim\mu_p}[\Phi(X)=0]\) be the exact product-measure unsat
probability. Then \(P_\Phi\equiv\mathcal{L}_T\) as multilinear polynomials if
and only if \(\Phi\) is a hitting CNF, meaning that every two distinct clauses
contain some variable with opposite polarities.
\end{proposition}
The bound is tight when the structure of the formula forces every assignment
to violate at most one clause, as is the case for hitting CNFs.
Unlike \(\mathcal L_T\), \(P_\Phi\) is generally hard to optimize directly
because exact evaluation under the uniform product measure recovers model
counting and is therefore \(\#P\)-hard \citep{valiant1979complexity}. A natural
question is whether tightening the bound can help us maximize the number
of satisfied clauses. The answer depends on whether the formula is
satisfiable. On satisfiable formulas, \(P_\Phi\) can give a
less biased signal because it does not over-penalize assignments that violate
several clauses. On unsatisfiable formulas, however, \(P_\Phi\equiv 1\), so it
passes no informative gradient. In that setting, tightening the bound can weaken
useful signal for reducing the number of violated clauses.
For a toy example illustrating both effects, see Appendix~\ref{app-tightness-optimization-toy}.

\subsection{Convergence conditions for gradient descent}
\label{sec:gd-convergence}
We would like to understand when gradient descent can find marginals that
achieve zero loss. To this end, we ask when the updates move a set of
marginals monotonically toward their values in a satisfying assignment
and drive the loss to zero. Fix a satisfying
assignment \(y\in\{0,1\}^n\) and an initialization \(p^0\). Define
\[
D_i^y(p):=-(2y_i-1)\tfrac{\partial \mathcal{L}_T}{\partial p_i}(p).
\]
Say that \(p\) lies \emph{between \(p^0\) and \(y\)} on \(S\subseteq[n]\) if, for each \(i\in S\),
\(p_i\) lies between \(p_i^0\) and \(y_i\); equivalently,
\(p_i\ge p_i^0\) if \(y_i=1\), and \(p_i\le p_i^0\) if \(y_i=0\).

\begin{theorem}[Informal: certified basin theorem]
\label{prop:certified-basin-informal}
Suppose every clause \(C_j\) has a designated literal that is true under \(y\),
with selected variable \(r_j\in S\). Assume that throughout the box between \(p^0\) and
\(y\) on \(S\), \(D_i^y(p)\ge 0\) for every \(i\in S\), and whenever
\(q_j(p)>0\), \(D_{r_j}^y(p)>0\).
Then, for every step size \(\eta>0\), projected gradient descent on
\(\mathcal{L}_T\) initialized at \(p^0\) satisfies \(\mathcal{L}_T(p^t)\to~0\).
\end{theorem}
For the formal version of the theorem, see Theorem~\ref{thm:subset-pwa} in
Appendix~\ref{sec:proofs}. When these inequalities hold, projected gradient
descent moves the selected marginals monotonically toward their values in
\(y\), and the loss converges to zero. As a simple example, consider the
formula for the exactly-one constraint. Choosing \(v_r\) as the only true
variable fixes the satisfying assignment \(y=e_r\), so we can check the
inequalities directly.

\begin{corollary}[Exactly-one certificate]
\label{cor:exactly-one-pwa}
Let \(T_{\mathrm{EO}(n)}=(v_1\vee\cdots\vee v_n)\wedge
\bigwedge_{1\le i<j\le n}(\neg v_i\vee \neg v_j)\) be the CNF encoding of the
exactly-one constraint.
Fix \(r\in[n]\). If the initialization satisfies
\[
p_r^0>\tfrac12
\qquad\text{and}\qquad
\prod\nolimits_{i\neq r}(1-p_i^0)
>
\sum\nolimits_{i\neq r}p_i^0,
\tag{EO}
\]
then projected gradient descent on \(\mathcal{L}_T\) satisfies
\(\mathcal{L}_T(p^t)\to 0\).
\end{corollary}

In this example, the initialization and the direction of descent both favor
the same satisfying assignment. The marginal \(p_r\) moves monotonically
toward one and all others toward zero. For a more challenging problem,
how much of a solution must we guess at initialization for gradient descent
to find a global optimum? Consider graph three-coloring. We seek to assign
each vertex one of three colors so that adjacent vertices have different
colors. Once we know the colors of two adjacent vertices, every common
neighbor must take the third color. We obtain the following result for
the standard CNF encoding \(T_G\), where \(x_{vc}\) indicates that vertex
\(v\) has color \(c\). The clauses require exactly one color per vertex
and forbid adjacent vertices from sharing a color.

\begin{corollary}[Three-coloring from random initialization]
\label{cor:common-neighbor-coloring}
Fix \(0<\beta\le1/3\). Let \(G\) be a three-colorable simple graph on
\(N\ge3\) vertices, with no isolated vertices. Suppose the endpoints of
every edge have at least \(\beta N\) common neighbors, that is, vertices
adjacent to both endpoints. For the standard unweighted coloring CNF
\(T_G\), there is a randomized initialization rule using only \(N\)
and \(\beta\) such that for every fixed step size
\(\eta>0\), projected gradient descent on \(\mathcal L_{T_G}\) reaches
a satisfying Boolean assignment within \(\lceil2/\eta\rceil\) iterations
with probability bounded below by an inverse polynomial in \(N\), for
fixed \(\beta\).
\end{corollary}
For these graphs, just \(O_\beta(\log N)\) correct color guesses at
initialization can guide projected gradient descent to a global optimum.
We sample vertex--color pairs uniformly with replacement and initialize
their marginals near one and all others near zero. In the favorable case
shown in Figure~\ref{fig:three-coloring}, the guesses agree with a proper
coloring and each vertex has a guessed neighbor of each of the other two
colors. The edge clauses then drive the two incorrect marginals down at
each vertex, while the clause requiring a color drives the correct marginal
up. Polynomially many independent restarts suffice for any fixed success
probability below one. For the full proof and the probability calculation,
see Appendix~\ref{app:common-neighbor-coloring}.

\begingroup
\setlength{\intextsep}{6pt minus 3pt}
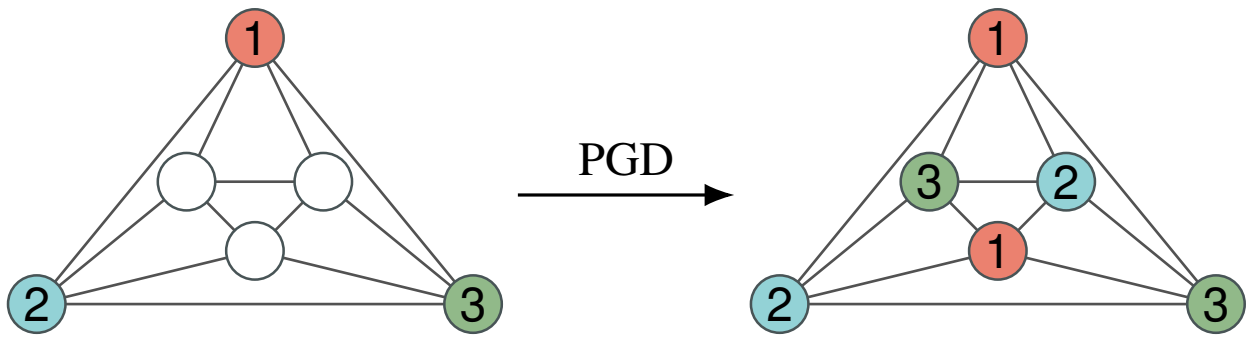
\begin{figure}[ht]
\centering
\captionsetup{skip=4pt}
\begin{tikzpicture}[xscale=0.78, yscale=0.88,
  vertex/.style={sat/variable, minimum size=3.8mm, font=\small\sffamily},
  edge line/.style={draw=black!68, line width=0.5pt}
]
  \foreach \offset/\stage in {0/0,6.3/1}{
    \begin{scope}[xshift=\offset cm]
      \coordinate (a) at (0,2);
      \coordinate (b) at (-1.85,0);
      \coordinate (c) at (1.85,0);
      \coordinate (d) at (0,0.40);
      \coordinate (e) at (0.58,0.92);
      \coordinate (f) at (-0.58,0.92);
      \draw[edge line] (a) -- (b) -- (c) -- cycle;
      \draw[edge line] (d) -- (e) -- (f) -- cycle;
      \draw[edge line] (a) -- (f) -- (b) -- (d) -- (c) -- (e) -- cycle;

      \foreach \outerVertex/\innerVertex/\fillColor/\digit in {a/d/satSalmon/1,b/e/satTurquoise/2,c/f/satSage/3}{
        \node[vertex, fill=\fillColor] at (\outerVertex) {\digit};
        \ifnum\stage=0
          \node[vertex, fill=white] at (\innerVertex) {};
        \else
          \node[vertex, fill=\fillColor] at (\innerVertex) {\digit};
        \fi
      }
    \end{scope}
  }
  \draw[-{Latex[length=2mm]}, semithick] (2.23,0.82) -- (4.07,0.82)
    node[midway,above,font=\small] {PGD};
\end{tikzpicture}
\caption{Both panels show the original graph \(G=K_{2,2,2}\), with random color
guesses on the left. Projected gradient descent (PGD) operates on its CNF
encoding \(T_G\). By Corollary~\ref{cor:common-neighbor-coloring}, PGD recovers
a proper coloring (right) from \(O_\beta(\log N)\) correct guesses when every
vertex has guessed neighbors of both other colors.}
\label{fig:three-coloring}
\end{figure}
\endgroup

\subsection{Invariant subspaces for gradient descent}
\label{sec:gd-invariant-subspaces}

The preceding results show how gradient descent can recover globally optimal
solutions from a sufficiently biased initialization. Intuitively, if the
initialization lies in a subspace induced by a symmetry of the formula,
gradient descent may be unable to leave that subspace even when all solutions
lie outside it. We first give a general criterion for a subspace to remain
invariant under gradient descent.

\begin{proposition}[Invariant affine subspaces]
\label{prop:invariant-subspace}
Let \(L_T:\mathbb R^n\to\mathbb R\) be differentiable, and let \(M=\{p\in\mathbb R^n: Ap=b\}\) be a nonempty affine subspace. Suppose that \(A\nabla L_T(p)=0\) for every \(p\in M\).
Then \(M\) is invariant under gradient descent: if \(p^0\in M\), then every subsequent iterate \(p^t\) remains in \(M\).
\end{proposition}

\begingroup
\addtolength{\parskip}{0pt minus 2pt}
Consider again the exactly-one formula from Corollary~\ref{cor:exactly-one-pwa}
(see Figure~\ref{fig:eo3-invariant-graph} for \(n=3\)).
Its objective is invariant under every permutation of the
variables, so gradient descent preserves the diagonal subspace
\[
M_{\mathrm{sym}}
=
\{p\in[0,1]^n : p_1=\cdots=p_n\}.
\]

\begin{wrapfigure}[12]{r}{0.47\linewidth}
\vspace{-0.8\intextsep}
\centering
\includegraphics[width=\linewidth,trim=0 0 0 7pt]{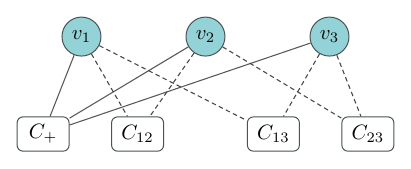}
\captionsetup{skip=2pt,justification=raggedright}
\caption{For the exactly-one formula
\mbox{\((v_1\vee v_2\vee v_3)\wedge
\bigwedge_{1\le i<j\le 3}(\neg v_i\vee\neg v_j)\)}
in Corollary~\ref{cor:exactly-one-pwa}, any permutation of the variables
(circles) extends to a graph automorphism by permuting the clauses (boxes).}
\label{fig:eo3-invariant-graph}
\end{wrapfigure}
Let \(A\) be the \((n-1)\times n\) matrix
with rows \(e_i-e_n\). Then
\(M_{\mathrm{sym}}=\{p:Ap=0\}\). If \(p=\alpha\mathbf 1\), then all gradient
coordinates are equal, and hence
\(A\nabla\mathcal L_T(p)=0\). But every satisfying assignment of
\(T_{\mathrm{EO}(n)}\) is one-hot, so no satisfying assignment lies in
\(M_{\mathrm{sym}}\) when \(n>1\). Thus symmetric initialization traps gradient
descent in an invariant subspace with no zero-objective point.
Corollary~\ref{cor:exactly-one-pwa} shows that this obstruction can be overcome
with an appropriate asymmetric initialization, since the certified basin for
exactly-one contains points that converge to a one-hot satisfying assignment.

The graph representation of a formula can provide additional insight into
symmetry obstructions for gradient descent. Specifically, we consider the
symmetries induced by the signed variable--clause graph \(G_T\) from
Section~\ref{sec:sat-maxsat-background}.
We say that a coloring of \(G_T\) is \emph{stable} if nodes with the
same color have the same type and the same signed multiset of neighboring
colors. Equivalently, it is a fixed point of 1-Weisfeiler-Leman (WL) color
refinement. These color classes are especially relevant for graph neural
networks, a popular architectural choice for Boolean satisfiability and other
constraint satisfaction problems
\citep{amizadeh2018learning,amizadeh2019pdp,selsam2018learning,ozolins2022goal,li2022nsnet,li2023g4satbench,tonshoff2022one,toenshoff2021graph,moriyama2025graph,schuetz2022combinatorial}.
The following theorem shows that gradient descent preserves equal
marginals within each stable color class.

\begin{theorem}[Stable color classes are invariant]
\label{thm:stable-color-invariance}
Let \(T=(V,\Phi)\) be a CNF instance with multilinear objective \(\mathcal L_T\), and let \(\chi\) be a stable coloring of \(G_T\). Suppose that the initialization satisfies \(p_u^0=p_v^0\) whenever \(u,v\in V\) and \(\chi(u)=\chi(v)\). Then,
under gradient descent, \(p_u^t=p_v^t\) for every \(t\ge 0\) whenever \(u,v\in V\) and \(\chi(u)=\chi(v)\).
\end{theorem}
Not only are stable color classes a fixed point for the 1-WL algorithm but they can also trap gradient descent into an invariant subspace, preventing it from reaching satisfying assignments that do not respect those symmetries. If the initialization is constant on each color, gradient descent always assigns the same $p_i$ to all variables in the same color class.
Thus, stable color classes define effective degrees of freedom for direct
gradient descent.
If satisfying
assignments require variables in one color class to take different Boolean
values, such a run cannot reach those assignments without some symmetry-breaking
mechanism. This obstruction is initialization-dependent for direct gradient
descent. For 1-WL message-passing models, the same obstruction can be imposed by the architecture.\par
\endgroup

\subsection{Parametrizing gradient descent with neural networks}
\label{sec:parametrizing-gd-nn}

The gradient update in Section~\ref{sec:sat-maxsat-background} optimized
continuous variables \(z\) through the objective
\(F_T(z)=\mathcal L_T(\pi(z))\). When we parametrize the marginals with a
neural network, we replace \(z\) with the network parameters \(\theta\)
and write the marginals as \(p_\theta(G_T)\in[0,1]^n\). During training,
we optimize the loss with respect to \(\theta\) using the update
\[
F_T(\theta;G_T):=\mathcal L_T(p_\theta(G_T)),
\qquad
\theta^{t+1}=\theta^t-\eta\nabla_\theta F_T(\theta^t;G_T).
\]
Does this parametrization face the same symmetry obstructions we encountered
in Section~\ref{sec:gd-invariant-subspaces}? When we optimize the marginals
directly, gradient descent cannot leave an invariant subspace \(M\) if
it starts in \(M\). With a neural parametrization, the model and its input
features can further restrict which marginal vectors we can attain.
Write \(\rho_T(\theta):=p_\theta(G_T)\). If \(\rho_T(\Theta)\subseteq M\),
then every choice of parameters yields marginals in \(M\), regardless of
the initialization or the optimizer.

We illustrate this restriction with message-passing networks.
For any coloring \(\chi\), let \(M_\chi\) be the
variable color-constant marginal subspace
\[
M_\chi
=
\left\{
    p\in[0,1]^n:
    p_i=p_k \text{ whenever } \chi(v_i)=\chi(v_k)
\right\}.
\]
Let \(\chi^R\) and
\(\chi^\infty\) be the \(R\)-round and stable signed 1-WL colorings of
\(G_T\). Since WL-refinement only splits colors, \(M_{\chi^R}\subseteq M_{\chi^\infty}\). We can relate this observation to the marginals \(p_\theta(G_T)\) generated by 1-WL message-passing GNNs, including GIN-style architectures. Such networks are constant on 1-WL color classes \citep{xu2018how,morris2019weisfeiler}, and so is \(p_\theta(G_T)\).
\begin{theorem}[GNN training cannot leave the 1-WL subspace]
\label{thm:gnn-training-wl-subspace}
\samepage
Consider a depth-\(R\) 1-WL message-passing GNN on \(G_T\), with shared updates, permutation-invariant
aggregation, signed edge labels, node types, and initial features that are
constant on initial node colors. The network has no node
identifiers that distinguish
vertices inside the same initial color class. We produce the marginal
vector \(p_\theta(G_T)\) using a shared readout across all variables.
Then %
every parameter-space training trajectory
\(\{\theta^t\}_{t\ge 0}\) satisfies
\setlength{\belowdisplayskip}{3pt plus 1pt minus 1pt}
\[
p_{\theta^t}(G_T)\in M_{\chi^R}
\quad
\text{and hence}
\quad
p_{\theta^t}(G_T)\in M_{\chi^\infty} \; \text{ for all } t\geq0.
\]
\end{theorem}

Stable color classes can obstruct both direct gradient descent on the
marginals and neural optimization. In the direct setting, the obstruction
depends on the initialization. Under the assumptions of
Theorem~\ref{thm:gnn-training-wl-subspace}, the architecture and input
features enforce equal marginals within each class for every choice of
parameters. We next show how formula transformations can break these
symmetries.

\begingroup
\addtolength{\parskip}{0pt minus 2pt}
\section{Formula transformations}
\label{sec:augmentations-main}

SAT solvers transform formulas before or during search \citep{een2005effective}.
These transformations also serve as label-preserving augmentations for
contrastive learning \citep{duan2022augment}. We study unit propagation
(\texttt{UP}), unit-literal augmentation (\texttt{AU}), pure literal elimination
(\texttt{PL}), subsumed clause elimination (\texttt{SC}) and addition (\texttt{SA}),
clause resolution (\texttt{CR}), and variable elimination (\texttt{VE}).
For definitions, see Appendix~\ref{sec:label_preserving_augmentations}.

Even formulas with the same solutions can have different objectives.
Adding a redundant clause can loosen the union bound on the probability
of failure and increase the smoothness bound for \(\mathcal L_T\).
Removing it can tighten both bounds. Adding or eliminating variables
changes the product space. For example, forcing a new variable to be true
can reduce the probability of sampling a solution. For a comparison, see
Table~\ref{tab:augmentation-effects-summary} in Appendix~\ref{sec:augmentation-effects}.

\noindent\textbf{Effect on symmetries.}
Changing the signed variable--clause graph can break symmetries that
constrain gradient descent and limit the expressive power of 1-WL GNNs
\citep{peltonen2026expressive}. We prove the two claims below in
Appendix~\ref{sec:wl-augmentation-expressivity}
(Theorems~\ref{thm:lpa-wl-separating} and~\ref{thm:unit-literal-wl-identification}).

\begin{theorem}[Informal: formula transformations can break WL barriers]
\samepage
\leavevmode\label{thm:lpa-wl-symmetry-breaking-informal}%
Write \(T\equiv_{\mathrm{WL}}T'\) when their stable 1-WL color multisets agree.
For a formula \(T\), write
\(T_{\mathrm{CR}}\) for a one-step resolution transform,
\(T_{\mathrm{VE}}\) for a variable-elimination transform, and
\(T_{\mathrm{AU}}\) for its random unit-literal augmentation.
\begin{itemize}
    \item There exist satisfiable and unsatisfiable formulas \(T,T'\) with
    \(T\equiv_{\mathrm{WL}}T'\) such that
    \(T_{\mathrm{CR}}\not\equiv_{\mathrm{WL}}T'_{\mathrm{CR}}\), and likewise
    \(T_{\mathrm{VE}}\not\equiv_{\mathrm{WL}}T'_{\mathrm{VE}}\).
    \item For a formula \(T\) with \(m\) clauses and no unit clauses, if
    \(T_{\mathrm{AU}}\) is formed using the \texttt{AU} transformation with
    \(O(\log m)\) random unit literals,
    then \(G_{T_{\mathrm{AU}}}\) is identified by 1-WL with high probability.
\end{itemize}
\end{theorem}

A SAT-preserving transformation can let a 1-WL GNN assign different marginals
to variables it previously could not distinguish. In Figure~\ref{fig:symmetry-breaking},
we apply \texttt{AU} to the exactly-one formula in Figure~\ref{fig:eo3-invariant-graph}.
We add \((y)\) and independently insert \(\neg y\) into each original clause with
probability \(p\in(0,1)\). Repeating this step lets 1-WL distinguish clauses
by their new literals.

\noindent\begin{minipage}{\linewidth}
\centering
\captionsetup{type=figure,font=small,skip=4pt}
\begin{tikzpicture}[
  x=0.63cm, y=0.56cm,
  vertex/.style={sat/variable},
  clause/.style={sat/clause},
  positive/.style={sat/positive},
  negative/.style={sat/negative},
  added/.style={draw=satOutline, line width=0.85pt}
]

  \foreach \offset/\stage/\firstcolor/\othercolor in
      {0/0/satTurquoise/satTurquoise,9.9/1/satSage/satSalmon}{
    \begin{scope}[shift={(\offset,0)},name prefix=graph\stage-]
      \node[vertex,fill=\firstcolor] (v1) at (0,3.65) {\(v_1\)};
      \node[vertex,fill=\othercolor] (v2) at (-3.18,0.87) {\(v_2\)};
      \node[vertex,fill=\othercolor] (v3) at (3.18,0.87) {\(v_3\)};
      \node[clause] (cp) at (0,1.93) {\(C_+\)};
      \node[clause] (c12) at (-1.52,2.27) {\(C_{12}\)};
      \node[clause] (c13) at (1.52,2.27) {\(C_{13}\)};
      \ifnum\stage=0\relax
        \node[clause] (c23) at (0,0.87) {\(C_{23}\)};
      \else
        \node[clause] (c23) at (0,0.87) {\(C'_{23}\)};
        \node[vertex,fill=satAmber] (y) at (0,-0.58) {\(y\)};
        \node[clause] (unit) at (2.05,-0.58) {\((y)\)};
        \draw[negative,added] (c23) -- (y);
        \draw[positive,added] (y) -- (unit);
      \fi
      \foreach \i in {1,2,3}
        \draw[positive] (cp) -- (v\i);
      \foreach \i/\j in {1/2,1/3,2/3}
        \draw[negative] (v\i) -- (c\i\j) -- (v\j);
    \end{scope}
  }
  \draw[-{Latex[length=2mm]},semithick] (3.92,2.27) -- (5.98,2.27)
    node[midway,above] {\texttt{AU}};
  \draw[positive] (-4.25,-0.58) -- (-3.45,-0.58)
    node[anchor=west,font=\small] {positive literal};
  \draw[negative] (0.22,-0.58) -- (1.02,-0.58)
    node[anchor=west,font=\small] {negative literal};
\end{tikzpicture}

\caption{The exactly-one formula (left) is
\(\Phi_{\mathrm{EO}}=C_+\wedge C_{12}\wedge C_{13}\wedge C_{23}\),
where \(C_+=(v_1\vee v_2\vee v_3)\) and \(C_{ij}=(\neg v_i\vee\neg v_j)\).
After \texttt{AU} (right), \(\widehat\Phi=C_+\wedge C_{12}\wedge C_{13}\wedge C'_{23}\wedge(y)\),
where \(C'_{23}=C_{23}\vee\neg y\). Each solution extends uniquely with \(y=1\).
Signed 1-WL singles out \(C'_{23}\) by its three negative edges in round one
and separates \(v_1\) from \(v_2,v_3\) in round two. Variable colors show the stable classes.}
\label{fig:symmetry-breaking}
\end{minipage}\par
\endgroup

\section{Experiments}
\label{sec:experiments}

Our experiments probe the main phenomena discussed in previous
sections, including initialization, symmetry breaking, formula transformations,
and neural parametrization. For full experimental protocols, implementation
details, and extended results, see Appendices~\ref{sec:experiments-appendix}
and~\ref{sec:extended_empirical_results}.

In Appendix~\ref{sec:designchoices}, we compare Adam and gradient descent
under two initialization schemes (symmetric and Gaussian) and two
parametrizations (projection and sigmoid). In Appendix~\ref{sec:exactunsat},
we compare two optimization objectives, the exact probability of violating
at least one clause and the union bound on that probability.

\subsection{Convergence, initialization, and transformations}
\label{sec:experiments-convergence}

\begin{figure}[t]
\centering
\begin{subfigure}[c]{0.32\linewidth}
  \centering
  \includegraphics[width=0.9\linewidth]{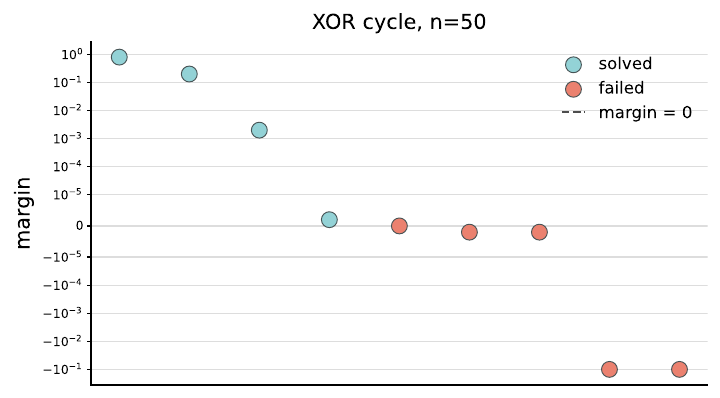}

  \vspace{0.6mm}

  \includegraphics[width=0.9\linewidth]{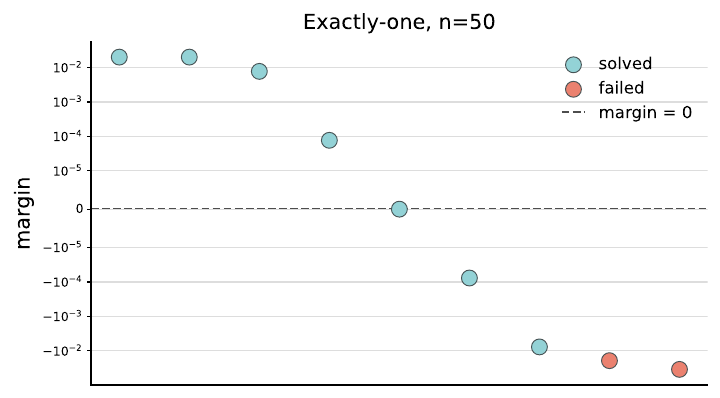}
\end{subfigure}\hfill
\begin{subfigure}[c]{0.61\linewidth}
  \centering
  \includegraphics[width=0.9\linewidth]{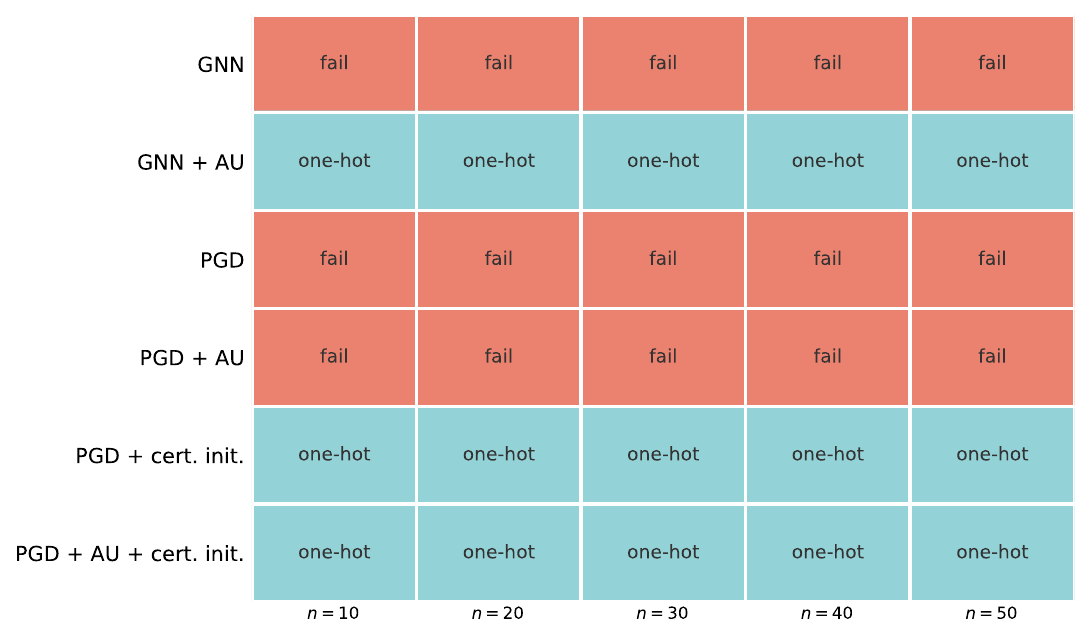}
\end{subfigure}
\caption{Initialization, symmetry, and augmentation diagnostics. The left part
shows certified-basin boundary diagnostics for the \(n=50\) parity-one XOR
cycle (top) and exactly-one CNF (bottom). Turquoise points round to satisfying
assignments and salmon points do not. The right part reports whether each method
converges to a one-hot assignment on the original EO variables.}
\label{fig:main-convergence-diagnostics}
\end{figure}

We first test the certified-basin condition on two symmetric families where it
gives an explicit boundary, the parity-one XOR cycle and the exactly-one CNF.
For each formula, we run projected gradient descent from initializations on both
sides of the certificate boundary and check whether the rounded endpoint
satisfies the formula. In both experiments, all initializations with positive
certificate margins yield satisfying assignments after rounding
(Figure~\ref{fig:main-convergence-diagnostics}, left). For the exactly-one
formula, we also observe convergence for some negative margins, illustrating
that our certificate is sufficient but not necessary.

The right part of Figure~\ref{fig:main-convergence-diagnostics} shows the same exactly-one family
as a symmetry test. Symmetrically initialized projected GD stays in the diagonal subspace, so it
cannot reach a one-hot satisfying assignment. A message-passing GNN without node
identifiers has the same obstruction because all original variables lie in the
same 1-WL class. Unit-literal augmentation changes the graph seen by the GNN and
lets the neural model enter a one-hot basin. The same augmentation does not
make symmetrically initialized projected GD solve the instances, suggesting that
asymmetry by itself is not always enough.

\subsection{Transformation effects in direct optimization}
\label{sec:experiments-transformations}

\begin{wraptable}[9]{r}{0.47\linewidth}
\vspace{-\intextsep}
\centering
\captionsetup{font=small,skip=4pt,justification=raggedright}
\caption{Sigmoid GD with formula transformations.
Win \% is the share of 21 family--difficulty pairs
where a method matches or beats the baseline.}
\label{tab:main-g4satbench-augmentation-summary}
\scriptsize
\setlength{\tabcolsep}{4pt}
\begin{tabular*}{\linewidth}{@{\extracolsep{\fill}}lcc@{}}
\toprule
Method & Mean final original objective \(\downarrow\) & Win \% \(\uparrow\) \\
\midrule
Baseline & \(4.91 \pm 8.41\) & --- \\
Unit literals & \(19.15 \pm 31.57\) & \(4.8\) \\
Subsumed clauses & \(5.09 \pm 8.64\) & \(38.1\) \\
Resolvents & \(5.85 \pm 8.46\) & \(0.0\) \\
\bottomrule
\end{tabular*}
\end{wraptable}
We generate \(588\) formulas across seven benchmark families from
G4SATBench~\citep{li2023g4satbench}. We optimize each formula with and without augmentation and evaluate
the final objective on the original clauses. For sigmoid GD, all three
augmentations raise the mean final objective
(Table~\ref{tab:main-g4satbench-augmentation-summary}). For projected GD,
adding resolvents lowers the mean from \(9.55\) to \(6.38\) (see
Appendix~\ref{sec:experiments-heldout-augmentation-ablation} for the full
results). Adding unit literals raises the mean for both optimizers. This
suggests testing whether simplifying the original formulas by unit propagation
can help gradient descent.

\subsection{Benefits of Parametrization}
\label{sec:experiments-parametrization}

\begin{samepage}
We next ask whether a neural parametrization can improve optimization of the
SAT objective. We compare sigmoid GD and FourierSAT with a message-passing
baseline, \(\mathrm{GNN}_{\texttt{Base}}\), and a local search architecture
inspired by WalkSAT, \(\mathrm{GNN}_{\texttt{WalkSAT}}\). We run the direct
methods separately on each formula. We optimize each GNN separately on each
dataset, sharing its parameters across the formulas in that dataset. We
evaluate all methods on the same formulas used for optimization.
\par
\end{samepage}
\begin{figure*}[t]
\centering
\includegraphics[width=\textwidth]{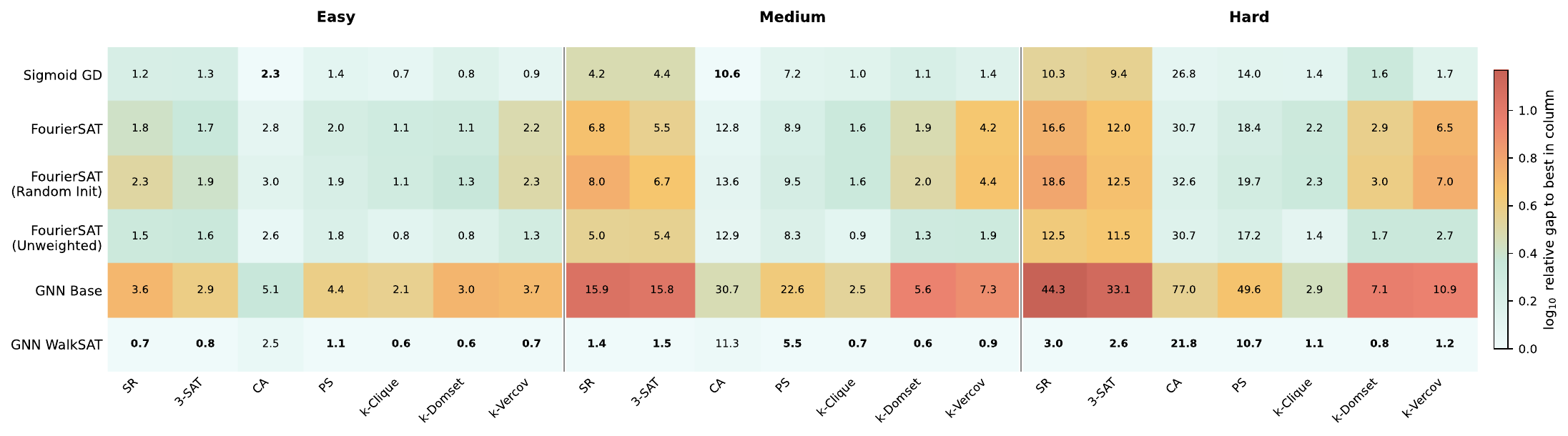}
\caption{Neural and direct optimization on G4SATBench. Each cell gives the
final expected number of unsatisfied clauses averaged over \(100\) formulas
from one family and difficulty level. Colors show the \(\log_{10}\) relative
gap to the best method in each column. Lower values and lighter cells are better.}
\label{fig:main-fouriersat-by-difficulty-family}
\end{figure*}
In Figure~\ref{fig:main-fouriersat-by-difficulty-family},
\(\mathrm{GNN}_{\texttt{WalkSAT}}\) achieves the lowest mean objective on
\(19\) of the \(21\) datasets. Sigmoid GD performs best on the easy and medium
\texttt{CA} datasets and outperforms \(\mathrm{GNN}_{\texttt{Base}}\) on
all \(21\). For architecture details, see Appendix~\ref{sec:architecture_details}.
In Appendix~\ref{sec:extended_empirical_results}, we also report results
from optimizing each GNN jointly over all \(2{,}100\) formulas.

\subsection{Transformations in self-supervised neural SAT}
\label{sec:experiments-self-supervised}

Transformations help neural SAT solvers in two different ways. During training,
they can create artificial data in a self-supervised setting where labeled
instances are scarce. During inference, they can boost performance by performing forward passes over transformations of the same instance.

For the inference-time experiment, we first train each neural architecture
self-supervised on \(1000\) instances from a given G4SATBench dataset and
evaluate on a separate test set of \(100\) instances. At test time, each
instance is run once in its original form and then \(\tau=128\) additional
times. In the \texttt{Restarts} baseline, those additional executions only
change the random initial assignment in \(\{0,1\}^N\) that is given as input to the model. In the augmentation
variants, they also apply a fresh graph transformation before the forward pass. The
inference-time results show that transformations can improve over plain
restarts. For the full results, see Table~\ref{tab:training_time_augmentations}
in Appendix~\ref{sec:experiments-neural-appendix}.

\begin{figure}[t]
  \centering
  \begin{subfigure}[b]{0.48\textwidth}
    \centering
    \includegraphics[width=0.96\textwidth]{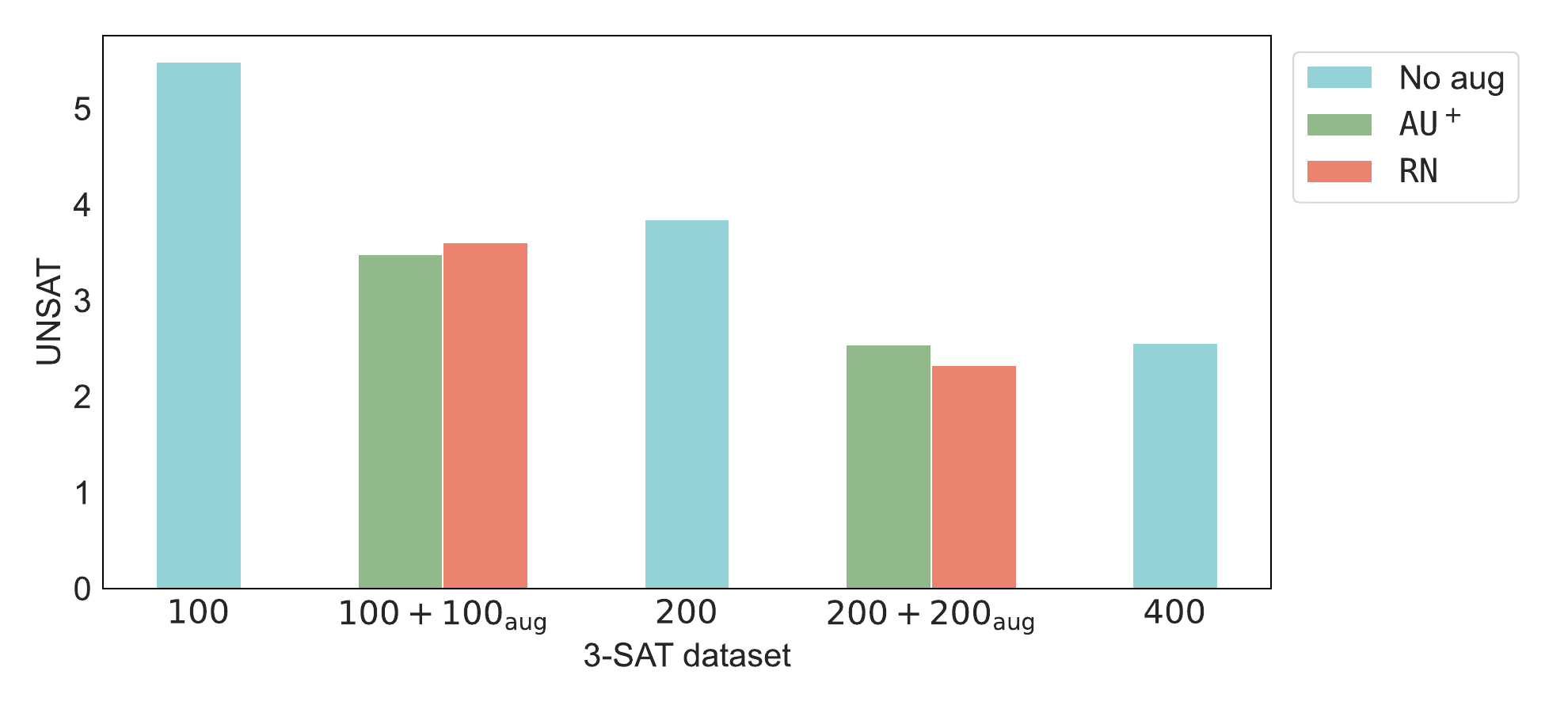}
    \vspace{-7pt}
    \caption{\texttt{3-sat}}
    \label{fig:main-aug-training-3sat}
  \end{subfigure}
  \hfill
  \begin{subfigure}[b]{0.48\textwidth}
    \centering
    \includegraphics[width=0.96\textwidth]{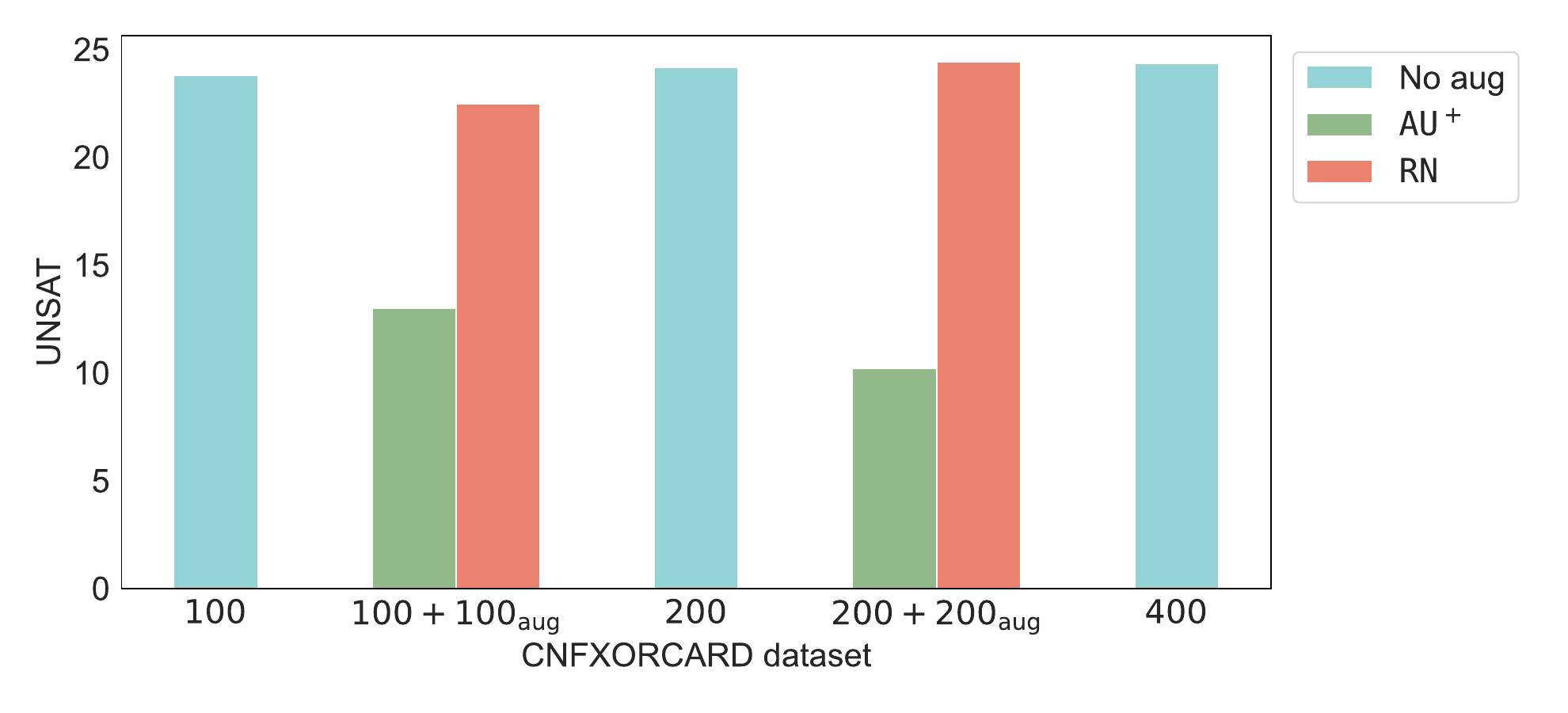}
    \vspace{-7pt}
    \caption{\texttt{cnfxorcard}}
    \label{fig:main-aug-training-cnfxorcard}
  \end{subfigure}
  \caption{Training-time augmentation with \(\mathrm{GNN}_{\texttt{WalkSAT}}\).
  The augmented datasets mix original formulas with transformed copies. On
  \texttt{3-sat}, augmentation nearly closes the gap to using more original
  samples. On the symmetric \texttt{cnfxorcard} family,
  \(\texttt{AU\textsuperscript{+}}\) (see Appendix~\ref{sec:label_preserving_augmentations} for the definition) gives a clear improvement over
  original-only and random (non label-preserving) augmentation  \(\texttt{RN\textsuperscript{}}\).}
  \label{fig:main-aug-training}
\end{figure}
For the training-time experiment, we focus on \(\mathrm{GNN}_{\texttt{WalkSAT}}\)
and compare scarce-data training sets built from original formulas only against
mixed training sets that replace half of those originals with transformed
copies. Concretely, we form original-only datasets of size \(100\), \(200\),
and \(400\), and compare them with mixed datasets of size \(200\) and \(400\)
in which exactly half of the formulas come from the original distribution and
the other half are augmentations of the first half. We evaluate on \(100\) test
instances. In this experiment we report the rounded literal predictions
directly, rather than the discretization procedure used in the inference-time
study.

\begin{samepage}
Figure~\ref{fig:main-aug-training} shows the training-time effect. On
\texttt{3-sat}, augmented data nearly matches the benefit of collecting more
original formulas. On the highly symmetric \texttt{cnfxorcard} family,
unit-literal augmentation gives a larger gain and
clearly beats both original-only training and random augmentation. Together
with the inference-time results, this supports the view that transformations
are not just preprocessing operations. They can also provide useful structural
variation for parametrized gradient descent.
\par
\end{samepage}

\section{Conclusion and Limitations}
\label{sec:limitations}

The purpose of this work is to advance the understanding of gradient-based SAT solving by providing a collection of insights and experimental investigations. Our convergence
conditions are sufficient rather than necessary, so they identify certified
success cases but do not fully characterize when gradient descent on SAT
formulas succeeds or fails. Our results on formula transformations describe
changes in the optimization landscape and statistical trends across instances.
Depending on the formula structure, initialization, and optimization parameters,
the same transformation can help gradient descent on one instance and hinder
it on another. Finally, our proof of WL symmetry invariance assumes exact
arithmetic. In finite precision, rounding errors can accumulate over many
gradient steps, so a symmetric initialization may lead to asymmetric outputs.

\textbf{Conclusion. }
We have presented a comprehensive analysis of a standard continuous formulation of the satisfiability problem and proposed the use of transformations as a method of overcoming symmetry obstructions and improving optimization outcomes. We hope our work provides the basis for further developments in this area. There are many interesting topics that we were not able to cover that could be the subject of future investigations, such as the analysis of learning-augmented solvers or a study of the effect of different SAT encodings in the optimization process.

\begin{ack}
Stefanie Jegelka acknowledges support from NSF AI Institute TILOS and the
Alexander von Humboldt Foundation. Nikolaos Karalias acknowledges support from
NSF AI Institute TILOS.

The authors declare no competing interests.
\end{ack}

\bibliographystyle{plain}

\appendix

\section{Proofs for Section~\ref{sec:SAT_GD}}
\label{sec:proofs}

\subsection{Proof of Proposition~\ref{prop:fourier-shift}}

\begin{proof}
Fix a clause \(C\), and let \(\tau(\ell)=+1\) for a positive literal and
\(\tau(\ell)=-1\) for a negated literal. If \(\ell=v_i\) is a positive literal, then
\[
1-p_i = 1-\frac{1-s_i}{2}=\frac{1+s_i}{2}=\frac{1+\tau(\ell)s_i}{2}.
\]
If \(\ell=\neg v_i\) is a negated literal, then
\[
p_i = \frac{1-s_i}{2}=\frac{1+\tau(\ell)s_i}{2}.
\]
Multiplying the appropriate factors across literals in \(C\) gives
\[
q_C(p)
=\frac{\prod_{\ell \in C}(1+\tau(\ell)s_{|\ell|})}{2^{|C|}}.
\]
By the normalized clausewise Fourier convention, the clause contribution is
\(-1\) on satisfying assignments and \(+1\) on violating assignments.
Substituting the preceding identity into this clause expansion yields
\[
\psi_C(s)=2q_C(p)-1.
\]
\end{proof}

\subsection{Proof of Proposition~\ref{thm:smoothness}}

\begin{proof}
For each clause \(C_j\), define its violation probability by
\begin{equation}
\label{eq:smooth-clause-prob}
q_j(p):=\prod_{i\in N^+(j)}(1-p_i)\prod_{i\in N^-(j)}p_i.
\end{equation}
Then
\begin{equation}
\label{eq:smooth-loss}
\mathcal{L}_T(p)=\sum_{j=1}^m q_j(p).
\end{equation}
Let \(A(j):=N^+(j)\cup N^-(j)\). For each variable index \(i\), define
\begin{equation}
\label{eq:smooth-Li}
L_i(T):=\sum_{j:\,i\in A(j)} \big(a(C_j)-1\big),
\qquad
L(T):=\max_{i\in[n]} L_i(T).
\end{equation}
By \eqref{eq:smooth-loss}, \(\mathcal{L}_T\) is multilinear.
Therefore, for each \(i\in[n]\),
\begin{equation}
\label{eq:smooth-first-deriv}
\frac{\partial \mathcal{L}_T}{\partial p_i}(p)
=\sum_{j:\,i\in A(j)} s_{j,i}
\prod_{\ell\in N^+(j)\setminus\{i\}}(1-p_\ell)
\prod_{\ell\in N^-(j)\setminus\{i\}} p_\ell,
\end{equation}
where
\[
s_{j,i}=
\begin{cases}
-1, & i\in N^+(j),\\
\phantom{-}1, & i\in N^-(j).
\end{cases}
\]
Since \(\mathcal{L}_T\) is affine in each coordinate separately, its diagonal second
derivatives vanish. For distinct \(i\neq k\),
\begin{equation}
\label{eq:smooth-second-deriv}
\frac{\partial^2 \mathcal{L}_T}{\partial p_i\,\partial p_k}(p)
=\sum_{j:\,\{i,k\}\subseteq A(j)} s_{j,i,k}
\prod_{\ell\in N^+(j)\setminus\{i,k\}}(1-p_\ell)
\prod_{\ell\in N^-(j)\setminus\{i,k\}} p_\ell,
\end{equation}
where \(s_{j,i,k}\in\{-1,1\}\) records whether \(i\) and \(k\) occur in \(C_j\) with the
same or opposite polarity.

Every factor in the products in \eqref{eq:smooth-second-deriv} lies in \([0,1]\), so for all
\(p\in[0,1]^n\),
\begin{equation}
\label{eq:smooth-pair-bound}
\left|\frac{\partial^2 \mathcal{L}_T}{\partial p_i\,\partial p_k}(p)\right|
\le c_{ik},
\qquad
c_{ik}:=\big|\{\,j:\,\{i,k\}\subseteq A(j)\,\}\big|.
\end{equation}
Summing the absolute values across the \(i\)-th row of the Hessian and using that the
diagonal entries are zero gives
\begin{align}
\label{eq:smooth-row-sum}
\sum_{k=1}^n \left|\frac{\partial^2 \mathcal{L}_T}{\partial p_i\,\partial p_k}(p)\right|
&=\sum_{k\neq i} \left|\frac{\partial^2 \mathcal{L}_T}{\partial p_i\,\partial p_k}(p)\right| \notag \\
&\le \sum_{k\neq i}\ \sum_{j:\,\{i,k\}\subseteq A(j)} 1 \notag \\
&= \sum_{j:\,i\in A(j)}\ \sum_{k\in A(j)\setminus\{i\}} 1 \notag \\
&= \sum_{j:\,i\in A(j)}\big(a(C_j)-1\big) \notag \\
&= L_i(T)
\le L(T).
\end{align}
Therefore
\begin{equation}
\label{eq:smooth-inf-bound}
\|\nabla^2 \mathcal{L}_T(p)\|_\infty\le L(T).
\end{equation}

Since \(\mathcal{L}_T\) is \(C^2\), its Hessian is symmetric, and so the absolute column sums
equal the absolute row sums. Thus \eqref{eq:smooth-row-sum} also yields
\begin{equation}
\label{eq:smooth-one-bound}
\|\nabla^2 \mathcal{L}_T(p)\|_1\le L(T).
\end{equation}
Using the standard inequality
\[
\|A\|_2\le \sqrt{\|A\|_1\|A\|_\infty},
\]
and combining \eqref{eq:smooth-inf-bound} with \eqref{eq:smooth-one-bound}, we obtain
\[
\|\nabla^2 \mathcal{L}_T(p)\|_2
\le \sqrt{\|\nabla^2 \mathcal{L}_T(p)\|_1\|\nabla^2 \mathcal{L}_T(p)\|_\infty}
\le L(T).
\]
Finally, since \(a(C_j)\le w\) for every clause \(C_j\), we have
\[
L_i(T)=\sum_{j:\,i\in A(j)}\big(a(C_j)-1\big)\le \sum_{j:\,i\in A(j)}(w-1)=d_i(w-1)
\le \Delta(w-1).
\]
Taking the maximum over \(i\) gives \(L(T)\le (w-1)\Delta\), and the bound \(\Delta\le m\)
yields \(L(T)\le (w-1)m\). Hence
\[
\|\nabla^2 \mathcal{L}_T(p)\|_2 \le L(T)\le (w-1)\Delta \le (w-1)m.
\]
This proves \eqref{eq:smooth-claim}.
\end{proof}

\subsection{Proof of Proposition~\ref{prop:union-bound}}

\begin{proof}
For each clause \(C_j\), let \(E_j\) be the event that \(C_j\) is violated by
\(X\sim\mu_p\). Then \(\Phi(X)=0\) if and only if at least one clause is
violated, i.e.,
\[
\{\Phi(X)=0\}=\bigcup_{j=1}^m E_j.
\]
By Boole's inequality,
\[
\Pr[\Phi(X)=0]=\Pr\!\left[\bigcup_{j=1}^m E_j\right]
\le \sum_{j=1}^m \Pr[E_j].
\]
Using the definition of the clause violation monomials \(q_j(p)\), the
right-hand side is exactly
\[
\sum_{j=1}^m \Pr[C_j(X)=0]=\mathcal{L}_T(p),
\]
which proves the claim.
\end{proof}

\subsection{Proof of Proposition~\ref{thm:hitting-cnf}}

\begin{proof}
For each clause \(C_a\), let
\[
E_a:=\{x\in\{0,1\}^n : C_a(x)=0\}
\]
denote its falsification event. Write
\[
C_a=\bigvee_{i\in P_a} x_i \;\vee\; \bigvee_{j\in N_a}\neg x_j,
\qquad
C_b=\bigvee_{i\in P_b} x_i \;\vee\; \bigvee_{j\in N_b}\neg x_j,
\]
with \(P_a\cap N_a=P_b\cap N_b=\varnothing\). To falsify \(C_a\), one must impose
\[
x_i=0 \ \forall i\in P_a,
\qquad
x_j=1 \ \forall j\in N_a,
\]
and similarly for \(C_b\). Hence \(E_a\cap E_b\neq\varnothing\) if and only if these two partial assignments are compatible, i.e. if and only if
\[
P_a\cap N_b=\varnothing
\qquad\text{and}\qquad
N_a\cap P_b=\varnothing.
\]
Equivalently,
\[
E_a\cap E_b=\varnothing
\quad\Longleftrightarrow\quad
(P_a\cap N_b)\cup(N_a\cap P_b)\neq\varnothing.
\]
Thus two distinct clauses have disjoint falsification sets if and only if they contain a complementary literal pair. This proves that \(\Phi\) is hitting if and only if the events \(E_1,\dots,E_m\) are pairwise disjoint, which is in turn equivalent to saying that every assignment falsifies at most one clause.

Write \(B_\Phi(p):=\mathcal L_T(p)\) for the union-bound polynomial. It remains
to show that this is equivalent to \(P_\Phi\equiv B_\Phi\). Both \(P_\Phi\) and
\(B_\Phi\) are multilinear polynomials in \(p_1,\dots,p_n\), so it is enough to
compare them on the Boolean cube \(\{0,1\}^n\). Fix \(x\in\{0,1\}^n\) and
evaluate at \(p=x\). Then \(\mu_x\) is the point mass at the assignment \(x\), so
\[
P_\Phi(x)=
\begin{cases}
1, & \text{if }x\text{ falsifies at least one clause of }\Phi,\\
0, & \text{otherwise,}
\end{cases}
\]
whereas
\[
B_\Phi(x)
=
\sum_{a=1}^m \mathbf{1}_{E_a}(x)
=
\#\{a\in[m]: x\in E_a\},
\]
namely the number of clauses falsified by \(x\). Therefore
\[
P_\Phi(x)=B_\Phi(x)\ \text{for all }x\in\{0,1\}^n
\]
if and only if every assignment falsifies at most one clause. Since multilinear polynomials are determined by their values on \(\{0,1\}^n\), this is equivalent to \(P_\Phi\equiv B_\Phi\).
\end{proof}

\subsubsection{A toy example for tightness and optimization signal}
\label{app-tightness-optimization-toy}

The equality \(P_\Phi\equiv\mathcal L_T\) has different implications depending
on whether the goal is recovering a satisfying assignment or reducing the number
of violated clauses. The following two-variable examples separate these effects
in closed form. Throughout, \(p_i=\Pr[X_i=1]\).

\noindent\textbf{A satisfiable formula.}
Let
\[
F_{\mathrm{sat}}=(v_1)\wedge(v_1\vee v_2),
\qquad
H_{\mathrm{sat}}=(v_1\vee v_2)\wedge(v_1\vee \neg v_2).
\]
Both CNFs are logically equivalent to \((v_1)\), with satisfying assignments
\((1,0)\) and \((1,1)\), so
\(P_{F_{\mathrm{sat}}}(p)=P_{H_{\mathrm{sat}}}(p)=1-p_1\). For the non-hitting
representation,
\[
\begin{aligned}
\mathcal L_{F_{\mathrm{sat}}}(p)
&=(1-p_1)+(1-p_1)(1-p_2)=(1-p_1)(2-p_2),\\
\nabla \mathcal L_{F_{\mathrm{sat}}}(p)
&=\bigl(-(2-p_2),-(1-p_1)\bigr),
\qquad
\nabla P_{F_{\mathrm{sat}}}(p)=(-1,0).
\end{aligned}
\]
Thus \(\mathcal L_{F_{\mathrm{sat}}}\) pushes \(p_2\), even though \(v_2\) is
irrelevant to satisfiability. In contrast, the hitting representation satisfies
\[
\mathcal L_{H_{\mathrm{sat}}}(p)
=(1-p_1)(1-p_2)+(1-p_1)p_2
=1-p_1
=P_{H_{\mathrm{sat}}}(p)
=P_{F_{\mathrm{sat}}}(p),
\]
so the spurious \(p_2\)-gradient disappears.

\noindent\textbf{An unsatisfiable formula.}
Now let
\[
F_{\mathrm{unsat}}=(v_1)\wedge(\neg v_1)\wedge(v_2).
\]
This formula is unsatisfiable, but setting \(v_2=1\) still avoids the extra
violation of the unit clause \((v_2)\). The expected violated-clause objective
keeps this signal.
\[
\begin{aligned}
\mathcal L_{F_{\mathrm{unsat}}}(p)
&=(1-p_1)+p_1+(1-p_2)=2-p_2,\\
\nabla \mathcal L_{F_{\mathrm{unsat}}}(p)&=(0,-1).
\end{aligned}
\]
Minimizing \(\mathcal L_{F_{\mathrm{unsat}}}\) pushes \(p_2\) toward \(1\). By
contrast, since \(F_{\mathrm{unsat}}\) is unsatisfiable, the exact probability is
constant, \(P_{F_{\mathrm{unsat}}}(p)\equiv 1\), with
\(\nabla P_{F_{\mathrm{unsat}}}(p)=0\).
The logically equivalent hitting CNF for false over \((v_1,v_2)\) is
\[
H_{\mathrm{unsat}}
=(v_1\vee v_2)
\wedge (v_1\vee\neg v_2)
\wedge (\neg v_1\vee v_2)
\wedge (\neg v_1\vee\neg v_2).
\]
Every assignment violates exactly one clause, and therefore
\[
\mathcal L_{H_{\mathrm{unsat}}}(p)\equiv 1,
\qquad
\nabla \mathcal L_{H_{\mathrm{unsat}}}(p)=0.
\]
Thus, for reducing violated clauses on an unsatisfiable formula, a perfectly
tight representation can remove useful optimization signal.

\subsection{Formal certified-basin theorem (Proof of Theorem~\ref{prop:certified-basin-informal})}
\label{app:formal-pwa}

For \(y\in\{0,1\}^n\), define \(s_i:=2y_i-1\) and
\[
D_i^y(p):=-s_i\frac{\partial \mathcal{L}_T}{\partial p_i}(p).
\]
Thus \(D_i^y(p)>0\) means that the negative gradient direction moves \(p_i\)
toward the Boolean value \(y_i\). For \(S\subseteq[n]\), define the
\(S\)-restricted forward box
\[
\mathcal B_S(p^0,y)
:=
\left\{
p\in[0,1]^n:
s_i(p_i-p_i^0)\ge 0\ \text{for every } i\in S
\right\}.
\]
Equivalently, for \(i\in S\), this box requires \(p_i\ge p_i^0\) if \(y_i=1\),
and \(p_i\le p_i^0\) if \(y_i=0\). No restriction is imposed on coordinates
outside \(S\).

\begin{theorem}[Subset certified-basin theorem]
\label{thm:subset-pwa}
Let \(T=(V,\Phi)\) be a CNF instance. Fix \(p^0\in[0,1]^n\),
\(y\in\{0,1\}^n\), a set \(S\subseteq[n]\), and a map \(h:[m]\to S\) such that
\(h(j)\in A(j)\) and the literal of \(v_{h(j)}\) in \(C_j\) is true under
\(y\). Assume
\[
D_i^y(p)\ge 0
\qquad
\forall i\in S,\ \forall p\in\mathcal B_S(p^0,y),
\tag{CB}
\]
and that
\[
q_j(p)>0
\quad\Longrightarrow\quad
D_{h(j)}^y(p)>0
\qquad
\forall j\in[m],\ \forall p\in\mathcal B_S(p^0,y).
\tag{SP}
\]
Then, for every step size \(\eta>0\), projected gradient descent on
\(\mathcal{L}_T\) initialized at \(p^0\) satisfies
\(\mathcal{L}_T(p^t)\to 0\).
\end{theorem}

\begin{proof}
For \(i\in S\), the update can be written as
\[
p_i^{t+1}
=
\Pi_{[0,1]}
\left(
p_i^t+\eta s_iD_i^y(p^t)
\right).
\]
As long as \(p^t\in\mathcal B_S(p^0,y)\), condition \((\mathrm{CB})\) implies
\[
s_i(p_i^{t+1}-p_i^t)\ge 0
\qquad
\forall i\in S.
\tag{1}
\]
Indeed, if \(y_i=1\), then \(s_i=1\) and the update attempts to increase \(p_i\); if \(y_i=0\), then \(s_i=-1\) and the update attempts to decrease \(p_i\). Projection onto \([0,1]\) preserves this one-dimensional monotonicity.

Since \(p^0\in\mathcal B_S(p^0,y)\), equation (1) implies by induction that
\[
p^t\in\mathcal B_S(p^0,y)
\qquad
\forall t\ge 0.
\]
Moreover, for each \(i\in S\), the distance
\[
d_i^t:=|p_i^t-y_i|
\]
is nonincreasing and bounded below by \(0\), hence convergent.

We now prove that the objective converges to zero. Suppose otherwise. Since \([0,1]^n\) is compact, there exists a subsequence \(p^{t_k}\to p^\star\in[0,1]^n\) such that
\[
L_T(p^\star)>0.
\]
Because \(\mathcal B_S(p^0,y)\) is closed and all iterates lie in it, we have
\[
p^\star\in\mathcal B_S(p^0,y).
\]
Since \(L_T(p^\star)>0\), there is some clause \(C_j\) with
\[
q_j(p^\star)>0.
\]
Let \(i=h(j)\). By \((\mathrm{SP})\),
\[
D_i^y(p^\star)>0.
\]
Also, because the literal of \(v_i\) in \(C_j\) is true under \(y\), the corresponding violation factor in \(q_j\) vanishes if \(p_i=y_i\). Since \(q_j(p^\star)>0\), we must have
\[
p_i^\star\neq y_i.
\]
Therefore there exist constants \(\gamma>0\), \(\delta>0\), and \(K\) such that for all \(k\ge K\),
\[
D_i^y(p^{t_k})\ge \gamma,
\qquad
|p_i^{t_k}-y_i|\ge \delta.
\]
At each such time \(t_k\), the projected update decreases the distance to \(y_i\) by at least
\[
d_i^{t_k}-d_i^{t_k+1}
\ge
\min\{\eta\gamma,\delta\}
>0.
\tag{2}
\]
But \(d_i^t\) is nonincreasing and bounded below, so the total decrease
\[
\sum_{t=0}^{\infty}(d_i^t-d_i^{t+1})
\]
is finite. This contradicts the existence of infinitely many indices \(t_k\) satisfying (2). Hence no positive-objective limit point exists, and therefore
\[
L_T(p^t)\to 0.
\]
\end{proof}

\subsection{Proof of Corollary~\ref{cor:common-neighbor-coloring}}
\label{app:common-neighbor-coloring}

We first specify the SAT encoding and initialization. Let
\(G=(V_G,E_G)\) have \(N\) vertices. For each vertex \(v\) and color
\(c\in\{1,2,3\}\), we introduce a Boolean variable \(x_{vc}\) that
indicates whether \(v\) receives color \(c\). We use the formula
\[
\Phi_G=
\bigwedge_v(x_{v1}\vee x_{v2}\vee x_{v3})
\ \land\!\!\bigwedge_{v,\,a<b}(\neg x_{va}\vee\neg x_{vb})
\ \land\!\!\bigwedge_{uv\in E_G,\,c}(\neg x_{uc}\vee\neg x_{vc}).
\]
The first group of clauses requires each vertex to receive a color.
The second prevents a vertex from receiving two colors. The third
prevents adjacent vertices from sharing a color. Together, these clauses
encode exactly the proper three-colorings of \(G\). The formula uses
\(3N\) variables and \(4N+3|E_G|\) distinct clauses, all with weight
one; we introduce no auxiliary variables.

Write \(p_{vc}\) for the marginal probability that \(x_{vc}=1\).
We do not require the three marginals at a vertex to sum to one: we
optimize independent Boolean marginals, and the clauses enforce the
exactly-one requirement at a satisfying assignment.
Under the product measure \(\mu_p\), the three groups of clauses give
the three terms in the expected-unsat objective:
\begin{equation}
\label{eq:coloring-loss}
\mathcal L_{T_G}(p)
=\sum_v\prod_{c=1}^3(1-p_{vc})
 +\sum_v\sum_{a<b}p_{va}p_{vb}
 +\sum_{uv\in E_G}\sum_{c=1}^3p_{uc}p_{vc}.
\end{equation}
For example, the positive clause at \(v\) fails exactly when all three
color variables equal zero, which explains its product term.

To initialize the marginals, set
\[
\varepsilon=\frac{1}{24N},\qquad
h=\left\lceil\frac{\log(4N)}{-\log(1-\beta)}\right\rceil,
\qquad \rho=\tfrac12\,3^{-h}.
\]
We draw \(h\) independent uniform pairs from
\(V_G\times\{1,2,3\}\), with replacement. We regard each pair
\((v,c)\) as a guess that vertex \(v\) should receive color \(c\).
After all \(h\) draws, we call each distinct sampled coordinate
\emph{high}. We initialize each high marginal once, uniformly in
\([1-\varepsilon,1]\), and each remaining marginal uniformly in
\([\varepsilon,2\varepsilon]\). Conditional on the sampled pairs,
we draw these marginal values independently. Thus repeated guesses do
not change a coordinate's initialization interval. We allow guesses
that assign different colors to the same vertex; we do not discard
conflicting guesses. After initialization, gradient descent updates
all \(3N\) marginals, including those that start high.
The rule uses only \(N\) and \(\beta\), so it does not inspect the
edges or compute a coloring. The random choices of high coordinates
can be dependent. This does not change the objective: for every fixed
vector \(p\), \(\mu_p\) still samples the Boolean variables independently.

\begin{proof}
We will show that the initialization lands in a certified basin with
probability at least \(\rho\). We first translate the graph assumption
into a statement about the neighbors of each color. We then identify a
favorable event for the random guesses and verify the gradient conditions
of Theorem~\ref{thm:subset-pwa} throughout the resulting forward box.

The assumptions guarantee that \(G\) contains an edge, and the endpoints
of every edge have a common neighbor because \(\beta N>0\).
Thus \(G\) contains a triangle and needs at least three colors.
Since we also assume three-colorability, \(\chi(G)=3\), and every
satisfying assignment of \(\Phi_G\) gives an optimal coloring.

Fix any proper coloring \(f:V_G\to\{1,2,3\}\) for the proof.
The algorithm never receives \(f\). In what follows, a \emph{correct}
color for \(v\) means \(f(v)\), and a \emph{wrong} color means either
of the other two colors; these terms always refer to this fixed coloring.
Write \(N_G(v)\) for the neighbors of \(v\) and \(f^{-1}(c)\) for
the vertices that receive color \(c\).

Choose any vertex \(v\) and one of its neighbors \(u\), which exists
because \(G\) has no isolated vertices. The vertices \(v\) and \(u\)
have different colors. Every common neighbor of \(v,u\) must avoid
both colors, so all their common neighbors have the third color.
The hypothesis therefore gives \(v\) at least \(\beta N\) neighbors
of that third color. Choose one of them, say \(w\). Now apply the same
hypothesis to the edge \(vw\): its common neighbors must have color
\(f(u)\), so \(v\) also has at least \(\beta N\) neighbors of that
color. We have proved
\begin{equation}
\label{eq:coloring-neighbors}
|N_G(v)\cap f^{-1}(c)|\ge\beta N
\qquad\text{for every }v\text{ and }c\ne f(v).
\end{equation}
This is the only neighbor-count bound we need in the rest of the proof.

Let \(\mathcal E\) be the event that every sampled pair \((v,c)\)
guesses the correct color, so \(c=f(v)\). Each independent draw has
probability \(1/3\) of doing so, and hence
\(\Pr(\mathcal E)=3^{-h}\). Conditional on \(\mathcal E\), the
sampled vertices remain independent and uniform: each vertex has exactly
one acceptable color, so conditioning leaves the \(N\) pairs
\((v,f(v))\) equally likely on each draw.

We next require enough correct guesses near every vertex. Let
\(\mathcal F\) be the event that, for every vertex \(v\) and color
\(c\ne f(v)\), some neighbor \(u\) with \(f(u)=c\) has a high
coordinate \((u,c)\). Such a neighbor provides a reason to avoid
assigning color \(c\) to \(v\).
For a fixed vertex \(v\) and wrong color \(c\),
let \(W_{vc}=N_G(v)\cap f^{-1}(c)\). Conditional on \(\mathcal E\),
a draw that chooses a vertex \(u\in W_{vc}\) marks \((u,c)\) high.
The probability that all \(h\) draws miss this set is therefore
\[
\left(1-\frac{|W_{vc}|}{N}\right)^h
\le(1-\beta)^h\le\frac{1}{4N},
\]
where the first inequality uses~\eqref{eq:coloring-neighbors} and the
second uses our choice of \(h\). There are two wrong colors at each
of the \(N\) vertices. A union bound gives
\(\Pr(\mathcal F^c\mid\mathcal E)\le2N/(4N)=1/2\). Therefore
\[
\Pr(\mathcal E\cap\mathcal F)
=\Pr(\mathcal E)\Pr(\mathcal F\mid\mathcal E)
\ge3^{-h}\cdot\tfrac12=\rho.
\]
Thus the original sampling rule produces a favorable initialization
with probability at least \(\rho\). The conditioning above is only part
of the analysis: the algorithm draws its guesses without knowing \(f\).
For the rest of the argument, fix an
initialization in \(\mathcal E\cap\mathcal F\). Every high coordinate
then agrees with \(f\), and every wrong color has the neighboring
high coordinate required by \(\mathcal F\).

Define the satisfying Boolean assignment
\(y_{vc}=\mathbf1\{c=f(v)\}\). We select all \(3N\) coordinates
in Theorem~\ref{thm:subset-pwa}. Its full forward box allows each
correct-color marginal to increase from its initial value toward one,
and each wrong-color marginal to decrease toward zero. At every point
\(p\) in this box, we therefore have
\[
p_{v,f(v)}\ge\varepsilon,\qquad
p_{vc}\le2\varepsilon\quad(c\ne f(v)),\qquad
p_{uc}\ge1-\varepsilon\quad\text{if }(u,c)\text{ is high}.
\]
We will verify the gradient conditions on this entire box, as
Theorem~\ref{thm:subset-pwa} requires.

Differentiate~\eqref{eq:coloring-loss} to obtain
\[
g_{vc}:=\frac{\partial\mathcal L_{T_G}}{\partial p_{vc}}
=-\prod_{a\ne c}(1-p_{va})
 +\sum_{a\ne c}p_{va}+\sum_{u\in N_G(v)}p_{uc}.
\]
The negative term encourages \(v\) to receive a color. The positive
terms penalize choosing an additional color at \(v\) or sharing a color
with a neighbor. Because gradient descent subtracts this derivative,
we want \(g_{v,f(v)}<0\) for the correct color and \(g_{vc}>0\) for
each wrong color.

First consider the correct color \(f(v)\). The other two colors at
\(v\) are wrong, so their marginals are at most \(2\varepsilon\).
Moreover, no neighbor of \(v\) has color \(f(v)\) under the proper
coloring \(f\). Every marginal in the neighbor sum is therefore also
at most \(2\varepsilon\). We can now bound all three terms:
\begin{equation}
\label{eq:coloring-true-gradient}
g_{v,f(v)}
\le-(1-2\varepsilon)^2+4\varepsilon+2\varepsilon\deg_G(v)
\le-1+2\varepsilon(N+3)\le-\tfrac12.
\end{equation}
Here we used \(\deg_G(v)\le N-1\) and
\(\varepsilon=1/(24N)\). The total conflict penalty remains small
enough that a projected gradient step increases each correct marginal
until it reaches one.

Next consider a wrong color \(c\ne f(v)\). In the product
\(\prod_{a\ne c}(1-p_{va})\), one factor is \(1-p_{v,f(v)}\)
and the other lies in \([0,1]\). The product is therefore at most
\(1-p_{v,f(v)}\), so its negative contributes at least
\(-(1-p_{v,f(v)})\) to \(g_{vc}\).
The same-vertex sum contains the positive term \(p_{v,f(v)}\).
Our favorable event also supplies a neighbor \(u\) with a high
correct coordinate \((u,c)\), contributing at least \(1-\varepsilon\)
to the neighbor sum. These two positive contributions come from
different coordinates. Keeping them and discarding the remaining
nonnegative terms gives
\begin{equation}
\label{eq:coloring-false-gradient}
g_{vc}\ge-(1-p_{v,f(v)})+p_{v,f(v)}+(1-\varepsilon)
=2p_{v,f(v)}-\varepsilon\ge\varepsilon.
\end{equation}
The last inequality uses \(p_{v,f(v)}\ge\varepsilon\).
Thus a projected gradient step decreases each wrong marginal until it
reaches zero.

We now apply the certified-basin theorem. For a correct-color coordinate,
\(y_{vc}=1\), so its directional gradient is \(D_{vc}^y=-g_{vc}\ge1/2\).
For a wrong-color coordinate, \(y_{vc}=0\), so
\(D_{vc}^y=g_{vc}\ge\varepsilon\). These inequalities hold for every
point in the forward box and verify condition \((\mathrm{CB})\).
To verify \((\mathrm{SP})\), designate the correct-color literal in
each positive clause. In each negative clause, designate a negative
literal whose variable equals zero under \(y\); such a literal exists
because \(y\) satisfies the clause. Every designated literal has a
strictly positive directional gradient throughout the box, and in
particular whenever its clause has positive violation probability.
Theorem~\ref{thm:subset-pwa} therefore gives
\(\mathcal L_{T_G}(p^t)\to0\) for every fixed \(\eta>0\).

The uniform gradient bounds also give the claimed iteration count.
The updates increase correct marginals and decrease wrong marginals,
so projection keeps every iterate in the forward box. At each update,
a correct marginal either increases by at least \(\eta/2\) or reaches
one by clipping. Its initial distance to one is at most one. Similarly,
a wrong marginal either decreases by at least \(\eta\varepsilon\)
or reaches zero by clipping, and its initial distance to zero is at
most \(2\varepsilon\). Hence all coordinates reach their values in
\(y\) within \(\lceil2/\eta\rceil\) updates. The same gradient signs
keep a coordinate at its target value once it arrives there.

Finally, run this procedure independently \(R\) times. Each run has
success probability at least \(\rho\), so the probability that every
run fails is at most
\[
(1-\rho)^R\le e^{-\rho R}.
\]
Choosing \(R=\lceil\rho^{-1}\log(1/\zeta)\rceil\) makes this at most
\(\zeta\), for any \(0<\zeta<1\). To see why this requires only
polynomially many restarts for fixed \(\beta\), put
\(\lambda=-\log(1-\beta)>0\). Since
\(h\le\log(4N)/\lambda+1\),
\[
\rho=\tfrac12\,3^{-h}
\ge\frac16(4N)^{-\log(3)/\lambda}.
\]
The exponent depends only on \(\beta\), which proves the claimed
inverse-polynomial success bound.
\end{proof}

On the favorable event, the guesses already determine the coloring:
each vertex has a guessed neighbor in both other colors, so only its
color under \(f\) remains compatible with those guesses. The result
certifies that gradient descent carries out this completion.
Most vertices nevertheless start with no color favored by their own
marginals. We mark at most \(h\) coordinates high, so at least
\(\max\{N-h,0\}\) vertices have all three marginals at most
\(2\varepsilon\). The positive clause at each such vertex contributes
at least \((1-2\varepsilon)^3\), giving
\[
\mathcal L_{T_G}(p^0)\ge\max\{N-h,0\}(1-2\varepsilon)^3.
\]
For fixed \(\beta\) and large \(N\), this is \(\Omega(N)\), and
threshold rounding leaves these vertices uncolored.
Thus Theorem~\ref{thm:subset-pwa} certifies convergence from a point
with positive loss and many uncolored vertices. The polynomial restart
bound can be large, particularly when \(\beta\) is small.

The minimum-degree condition \(\delta(G)\ge(1/2+\gamma)N\), where
\(\delta(G)\) denotes the smallest vertex degree and
\(0<\gamma\le1/6\), gives a useful special case. For any edge \(uv\),
the two neighbor sets lie in a universe of \(N\) vertices, so
\[
|N_G(u)\cap N_G(v)|
\ge\deg_G(u)+\deg_G(v)-N\ge2\gamma N.
\]
We can therefore apply the corollary with \(\beta=2\gamma\).

\subsection{Formal symmetric-family certificates}

\begin{proof}[Proof of Corollary~\ref{cor:exactly-one-pwa}]
For \(T_{\mathrm{EO}(n)}\), the multilinear objective is
\[
L_T(p)
=
\prod_{i=1}^n(1-p_i)
+
\sum_{1\le i<j\le n}p_i p_j.
\]
Let \(y=e_r\) and use Theorem~\ref{thm:subset-pwa} with \(S=[n]\). On the forward box \(p_r\ge p_r^0\) and \(p_i\le p_i^0\) for \(i\neq r\). For the winner coordinate,
\[
D_r^{e_r}(p)
=
-\frac{\partial L_T}{\partial p_r}(p)
=
\prod_{i\neq r}(1-p_i)
-
\sum_{i\neq r}p_i.
\]
Thus, throughout the box,
\[
D_r^{e_r}(p)
\ge
\prod_{i\neq r}(1-p_i^0)
-
\sum_{i\neq r}p_i^0
>
0
\]
by condition \((\mathrm{EO})\).

For any loser coordinate \(j\neq r\),
\[
D_j^{e_r}(p)
=
\frac{\partial L_T}{\partial p_j}(p)
=
\sum_{\ell\neq j}p_\ell
-
\prod_{\ell\neq j}(1-p_\ell).
\]
This expression is increasing in each coordinate other than \(p_j\), so its minimum over the box is attained at \(p_r=p_r^0\) and \(p_\ell=0\) for \(\ell\neq j,r\). Hence
\[
D_j^{e_r}(p)
\ge
p_r^0-(1-p_r^0)
=
2p_r^0-1
>
0.
\]
Therefore \(D_i^{e_r}(p)>0\) for every coordinate \(i\) throughout the forward box. Each clause has at least one literal true under \(e_r\): the long positive clause is certified by \(v_r\), and every pairwise negative clause is certified by at least one loser variable. Thus the hypotheses of Theorem~\ref{thm:subset-pwa} hold, and
\[
L_T(p^t)\to 0.
\]
\end{proof}

\begin{corollary}[Parity-one XOR-cycle certificate]
\label{cor:xor-cycle-pwa}
Let \(n\) be even, and let \(T_{\mathrm{XOR}(n)}\) be the CNF
\[
\bigwedge_{i=1}^{n}
\left[(v_i\vee v_{i+1})\wedge(\neg v_i\vee\neg v_{i+1})\right],
\qquad v_{n+1}=v_1.
\]
Fix an alternating satisfying assignment \(y\), so \(y_i\neq y_{i+1}\) for all
\(i\). Suppose the initialization has two levels:
\[
p_i^0=p_T^0 \text{ if } y_i=1,
\qquad
p_i^0=p_F^0 \text{ if } y_i=0,
\]
with \(p_T^0>1/2\) and \(p_F^0<1/2\). Then projected gradient descent on
\(\mathcal{L}_T\) satisfies \(\mathcal{L}_T(p^t)\to 0\). Equivalently, the
two-level margin \(\min\{2p_T^0-1,1-2p_F^0\}\) is positive.
\end{corollary}

\begin{proof}[Proof of Corollary~\ref{cor:xor-cycle-pwa}]
For the XOR cycle,
\[
L_T(p)
=
\sum_{i=1}^n
\left((1-p_i)(1-p_{i+1})+p_i p_{i+1}\right),
\qquad p_{n+1}=p_1,
\]
with indices understood modulo \(n\).
Use Theorem~\ref{thm:subset-pwa} with \(S=[n]\). If \(y_i=1\), then both
neighbors of \(i\) have target value \(0\), and
\[
D_i^y(p)
=
-\frac{\partial L_T}{\partial p_i}(p)
=
(1-2p_{i-1})+(1-2p_{i+1}).
\]
Throughout the forward box, \(p_{i-1},p_{i+1}\le p_F^0<1/2\), so
\(D_i^y(p)>0\). If \(y_i=0\), then both neighbors of \(i\) have target value
\(1\), and
\[
D_i^y(p)
=
\frac{\partial L_T}{\partial p_i}(p)
=
(2p_{i-1}-1)+(2p_{i+1}-1).
\]
Throughout the forward box, \(p_{i-1},p_{i+1}\ge p_T^0>1/2\), so again
\(D_i^y(p)>0\). Thus \((\mathrm{CB})\) holds, and in fact every coordinate has
strictly positive \(D_i^y(p)\) throughout the forward box.

Each edge has one endpoint true and one endpoint false under \(y\). For the
positive clause \((v_i\vee v_{i+1})\), choose the literal at the true endpoint
as the designated literal; for the negative clause
\((\neg v_i\vee\neg v_{i+1})\), choose the literal at the false endpoint as the
designated literal. The corresponding \(D_i^y(p)\) is strictly positive whenever
the clause is active, so \((\mathrm{SP})\) holds. The result follows from
Theorem~\ref{thm:subset-pwa}.
\end{proof}

\subsection{Proof of Proposition~\ref{prop:invariant-subspace}}

\begin{proof}
Let \(p\in M\). Then \(Ap=b\). By assumption,
\[
    A\nabla L_T(p)=0.
\]
Therefore, for one step of gradient descent,
\[
    A\left(p-\eta\nabla L_T(p)\right)
    =
    Ap-\eta A\nabla L_T(p)
    =
    b.
\]
Hence \(p-\eta\nabla L_T(p)\in M\). Thus \(M\) is invariant under the unprojected update. By induction, if \(p^0\in M\), then \(p^t\in M\) for all \(t\ge 0\).

The same computation also yields the projected variant. If the coordinatewise
projection \(\Pi_{[0,1]^n}\) satisfies \(\Pi_{[0,1]^n}(M)\subseteq M\), then
for any \(p\in M\cap[0,1]^n\),
\[
y:=p-\eta\nabla L_T(p)\in M
\]
by the argument above, and therefore
\[
\Pi_{[0,1]^n}(y)\in M\cap[0,1]^n.
\]
So \(M\cap[0,1]^n\) is invariant under projected gradient descent as well.
\end{proof}

\subsection{Proof of Theorem~\ref{thm:stable-color-invariance}}

\begin{proof}
Let the clauses be
\[
    \Phi=C_1\wedge\cdots\wedge C_m.
\]
Recall that
\[
    \mathcal L_T(p)
    =
    \sum_{j=1}^m
    q_j(p),
    \qquad
    q_j(p)
    =
    \prod_{i\in N^+(j)}(1-p_i)
    \prod_{i\in N^-(j)}p_i.
\]
We assume the usual simplification that no variable appears twice in the same clause. The signed typed variable--clause graph \(G_T\) has vertex set
\[
    V\cup\{C_1,\ldots,C_m\}.
\]
There is an edge between \(i\in V\) and \(C_j\) whenever \(i\in N^+(j)\cup N^-(j)\). The edge has sign \(+\) if \(i\in N^+(j)\), and sign \(-\) if \(i\in N^-(j)\).

Stability of \(\chi\) means that vertices of the same color have the same signed color-neighborhood counts. In particular, variables of the same color see the same number of incident clauses of each clause color through positive and negative edges. Similarly, clauses of the same color see the same number of incident variables of each variable color through positive and negative edges.

Let
\[
    M_\chi
    =
    \left\{
        p\in\mathbb R^n:
        p_u=p_v
        \text{ whenever } \chi(u)=\chi(v)
    \right\}.
\]
We will show that
\[
    \nabla \mathcal L_T(p)\in \mathcal{T}_pM_\chi
    \qquad
    \text{for every }p\in M_\chi.
\]
Here \(\mathcal{T}_pM_\chi\) denotes the tangent space of \(M_\chi\) at \(p\). Since \(M_\chi\) is a linear subspace, \(\mathcal{T}_pM_\chi=M_\chi\), so this is equivalent to showing that
\[
    \frac{\partial \mathcal L_T}{\partial p_u}(p)
    =
    \frac{\partial \mathcal L_T}{\partial p_v}(p)
    \qquad
    \text{whenever } \chi(u)=\chi(v).
\]

Fix \(p\in M_\chi\). Thus $p$ is constant on variable color classes. For each variable color \(\alpha\), let \(q_\alpha\) denote the common value of \(p_i\) on variables of color \(\alpha\). Thus
\[
    p_i=q_{\chi(i)}
    \qquad
    \text{for every }i\in V.
\]

For a clause color \(\beta\), stability implies that the following quantities are well-defined:
\[
    a_{\beta,+,\gamma}
    =
    \#\{i\in N^+(j):\chi(i)=\gamma\},
    \qquad
    a_{\beta,-,\gamma}
    =
    \#\{i\in N^-(j):\chi(i)=\gamma\},
\]
where \(C_j\) is any clause with \(\chi(C_j)=\beta\). These counts do not depend on the choice of \(C_j\).

Likewise, for a variable color \(\alpha\), stability implies that
\[
    b_{\alpha,+,\beta}
    =
    \#\{j:u\in N^+(j),\ \chi(C_j)=\beta\},
    \qquad
    b_{\alpha,-,\beta}
    =
    \#\{j:u\in N^-(j),\ \chi(C_j)=\beta\},
\]
are well-defined for any variable \(u\) with \(\chi(u)=\alpha\).

Now fix a variable \(u\) of color \(\alpha\). If \(u\in N^+(j)\), then
\[
    \frac{\partial q_j}{\partial p_u}(p)
    =
    -
    \prod_{i\in N^+(j)\setminus\{u\}}(1-p_i)
    \prod_{i\in N^-(j)}p_i.
\]
If \(\chi(C_j)=\beta\), then because \(p\in M_\chi\), this contribution equals
\[
    D_{\alpha,+,\beta}(q)
    :=
    -
    \prod_{\gamma}
    (1-q_\gamma)^{a_{\beta,+,\gamma}-\mathbf 1_{\gamma=\alpha}}
    \prod_{\gamma}
    q_\gamma^{a_{\beta,-,\gamma}}.
\]
This quantity depends only on \(\alpha\), \(\beta\), and the vector of color-values \(q\), not on the particular choice of \(u\) or \(C_j\).

Similarly, if \(u\in N^-(j)\) and \(\chi(C_j)=\beta\), then
\[
    \frac{\partial q_j}{\partial p_u}(p)
    =
    \prod_{i\in N^+(j)}(1-p_i)
    \prod_{i\in N^-(j)\setminus\{u\}}p_i,
\]
which equals
\[
    D_{\alpha,-,\beta}(q)
    :=
    \prod_{\gamma}
    (1-q_\gamma)^{a_{\beta,+,\gamma}}
    \prod_{\gamma}
    q_\gamma^{a_{\beta,-,\gamma}-\mathbf 1_{\gamma=\alpha}}.
\]

Therefore, for any variable \(u\) with \(\chi(u)=\alpha\),
\[
    \frac{\partial \mathcal L_T}{\partial p_u}(p)
    =
    \sum_{\beta}
    b_{\alpha,+,\beta}D_{\alpha,+,\beta}(q)
    +
    \sum_{\beta}
    b_{\alpha,-,\beta}D_{\alpha,-,\beta}(q).
\]
The right-hand side depends only on the color \(\alpha=\chi(u)\). Hence, if \(\chi(u)=\chi(v)\), then
\[
    \frac{\partial \mathcal L_T}{\partial p_u}(p)
    =
    \frac{\partial \mathcal L_T}{\partial p_v}(p).
\]
Thus \(\nabla \mathcal L_T(p)\in \mathcal{T}_pM_\chi\) for all \(p\in M_\chi\).

By Proposition~\ref{prop:invariant-subspace}, \(M_\chi\) is invariant under gradient descent. Hence if \(p^0\in M_\chi\), then \(p^t\in M_\chi\) for every \(t\ge 0\), which proves the claim.

The same argument gives the projected extension. Coordinatewise projection
preserves equality constraints: if \(y_u=y_v\), then
\[
    \Pi_{[0,1]^n}(y)_u
    =
    \Pi_{[0,1]^n}(y)_v.
\]
Therefore \(\Pi_{[0,1]^n}(M_\chi)\subseteq M_\chi\), and the projected version
follows from the projected extension of Proposition~\ref{prop:invariant-subspace}.
\end{proof}

\subsection{Proof of Theorem~\ref{thm:gnn-training-wl-subspace}}
\label{app:proof-gnn-training-wl-subspace}

\begin{proof}
We first prove the pointwise claim that every parameter value \(\theta\)
produces marginals in the \(R\)-round WL subspace. Write the signed 1-WL
refinement as
\[
\chi^{r+1}(a)
=
\operatorname{HASH}\!\left(
    \chi^r(a),
    \{\!\{(\lambda(a,b),\chi^r(b)): b\in N(a)\}\!\}
\right),
\]
and write the GNN update as
\[
h_a^{r+1}
=
\Psi_r\!\left(
    h_a^r,\,
    \operatorname{AGG}_r
    \{\!\{\Phi_r(h_a^r,h_b^r,\lambda(a,b)):b\in N(a)\}\!\}
\right).
\]
Here the message and update maps are shared across nodes, and
\(\operatorname{AGG}_r\) is permutation-invariant. The shared variable readout
has the form \(z_i=\rho(h_{v_i}^R)\), followed either by
\(p_{\theta,i}(G_T)=\sigma(z_i)\) or by the coordinatewise clamp
\(p_{\theta,i}(G_T)=\Pi_{[0,1]}(z_i)\).

We prove the stronger layerwise claim that, for every \(0\le r\le R\),
\[
    \chi^r(a)=\chi^r(b)
    \quad\Longrightarrow\quad
    h_a^r=h_b^r
\]
for all nodes \(a,b\) of the signed typed variable--clause graph \(G_T\).

The base case \(r=0\) holds because the initial node features are constant on
\(\chi^0\)-classes. Assume the claim holds at layer \(r\), and let
\(\chi^{r+1}(a)=\chi^{r+1}(b)\). By the signed 1-WL refinement rule, this means
\[
    \chi^r(a)=\chi^r(b)
\]
and the signed color-neighborhood multisets agree:
\[
    \{\!\{(\lambda(a,s),\chi^r(s)):s\in N(a)\}\!\}
    =
    \{\!\{(\lambda(b,t),\chi^r(t)):t\in N(b)\}\!\}.
\]
By the induction hypothesis, nodes with the same \(\chi^r\)-color have the
same \(r\)-th layer embedding. Therefore the message multisets received by
\(a\) and \(b\) are equal:
\[
    \{\!\{\Phi_r(h_a^r,h_s^r,\lambda(a,s)):s\in N(a)\}\!\}
    =
    \{\!\{\Phi_r(h_b^r,h_t^r,\lambda(b,t)):t\in N(b)\}\!\}.
\]
The aggregator is permutation-invariant, so the aggregated messages are equal.
Also, \(\chi^r(a)=\chi^r(b)\) implies \(h_a^r=h_b^r\) by the induction
hypothesis. Since the same update map \(\Psi_r\) is used at every node,
\[
    h_a^{r+1}=h_b^{r+1}.
\]
This completes the induction.

In particular, if variable nodes \(v_i,v_k\) satisfy
\(\chi^R(v_i)=\chi^R(v_k)\), then \(h_{v_i}^R=h_{v_k}^R\). The readout
\(\rho\) is shared, so \(z_i=z_k\). Applying either the sigmoid or the
coordinatewise clamp preserves equality, hence
\[
    p_{\theta,i}(G_T)=p_{\theta,k}(G_T).
\]
Thus \(p_\theta(G_T)\in M_{\chi^R}\). Since 1-WL refinement only splits color
classes as the number of rounds increases, \(\chi^R\) is coarser than
\(\chi^\infty\), and therefore \(M_{\chi^R}\subseteq M_{\chi^\infty}\). Hence
\[
    p_\theta(G_T)\in M_{\chi^\infty}.
\]

Any training algorithm produces a sequence of parameter values
\(\theta^0,\theta^1,\theta^2,\ldots\). Applying the pointwise claim to each
\(\theta^t\) gives
\[
    p_{\theta^t}(G_T)\in M_{\chi^R}
    \qquad
    \forall t\ge 0.
\]
The inclusion \(M_{\chi^R}\subseteq M_{\chi^\infty}\) gives the second claim.
\end{proof}

\section{Label-preserving augmentations}
\label{sec:label_preserving_augmentations}

We describe a set of label-preserving augmentations (LPAs) for Boolean satisfiability problems. Each transformation preserves the satisfiability status of a formula $\varphi$, i.e., for the augmented instance $\widehat{\varphi}$ we have
\begin{align*}
    f(\widehat{\varphi}) = f(\varphi),
\end{align*}
where $f$ is the satisfiability function. Thus, if $\varphi$ is satisfiable (resp.\ unsatisfiable), the augmented instance $\widehat{\varphi}$ is also satisfiable (resp.\ unsatisfiable).

\noindent\textbf{Unit Propagation (UP).}
If a formula contains a unit clause $\ell$, one may set $\ell = 1$ and simplify accordingly by removing all clauses satisfied by $\ell$ and deleting $\neg \ell$ from all remaining clauses.
\emph{Example:} $\varphi = (x_1) \wedge (\neg x_1 \vee x_2)$ $\;\;\longrightarrow\;\;$ $\varphi' = (x_2)$.

\noindent\textbf{Add Unit Literal (AU).}
One can introduce a new literal as a unit clause. Furthermore its negation is added to some predetermined number of existing clauses. At last, new random clauses that include the literal are also added. In this work, we examine this augmentation with both random clause addition skipped (notated with \texttt{AU}) and included (notated with \texttt{AU\textsuperscript{+}}). \emph{Example (\texttt{AU\textsuperscript{+}}):} $\varphi = (x_1 \vee x_2)$ $\;\;\longrightarrow\;\;$ $\varphi' = (x_3) \wedge (x_1 \vee x_2 \vee \neg x_3) \wedge (x_3 \vee \neg x_1)$.

\noindent\textbf{Pure Literal Elimination (PL).}
A variable is pure if it occurs only with one polarity in the formula. In this case, all clauses containing the variable can be safely removed.
\emph{Example:} $\varphi = (x_1 \vee x_2) \wedge (x_1 \vee \neg x_3)$ $\;\;\longrightarrow\;\;$ $\varphi' = \top$.

\noindent\textbf{Subsumed Clause Elimination (SC).}
If one clause is a subset of another, the larger clause is redundant and may be deleted.
\emph{Example:} $\varphi = (x_1 \vee x_2) \wedge (x_1 \vee x_2 \vee x_3)$ $\;\;\longrightarrow\;\;$ $\varphi' = (x_1 \vee x_2)$.

\noindent\textbf{Add Subsumed Clause (SA).}
Add a new clause that is subsumed by an existing clause. Note that this is a reverse SC operation.
\emph{Example:} $\varphi = (x_1 \vee x_2)$ $\;\;\longrightarrow\;\;$ $\varphi' = (x_1 \vee x_2) \wedge (x_1 \vee x_2 \vee \neg x_3)$.

\noindent\textbf{Clause Resolution (CR).}
Given two clauses containing complementary literals, one may combine them into a new resolvent clause implied by both.
\emph{Example:} $(x_1 \vee x_2), \; (\neg x_1 \vee x_3)$ $\;\;\longrightarrow\;\;$ resolvent $(x_2 \vee x_3)$.

\noindent\textbf{Variable Elimination (VE).}
For a variable $x$, one considers the set of clauses containing $x$ and those containing $\neg x$, and replaces them with all possible resolvents. This effectively removes $x$ from the formula while maintaining satisfiability.
\emph{Example:} $\varphi = (x_1 \vee x_2) \wedge (\neg x_1 \vee x_3)$ $\;\;\longrightarrow\;\;$ $\varphi' = (x_2 \vee x_3)$.

\medskip
These transformations provide effective label-preserving augmentations for SAT. In the context of contrastive learning, resolution-based augmentations such as \texttt{CR} and \texttt{VE} often yield harder positive pairs, which improve representation quality (see more in \citep{duan2022augment}). In our work, we use the following augmentation parameters: 5\% for added literals and clauses in \texttt{AU} and \texttt{AU\textsuperscript{+}}; 20\% for added resolvents in \texttt{CR}; 10\% for added clauses in \texttt{SA}; and 5\% to remove an existing variable in \texttt{VE}.

\section{WL expressivity of label-preserving augmentations}
\label{sec:wl-augmentation-expressivity}

This appendix records the formal statements and proofs behind
Theorem~\ref{thm:lpa-wl-symmetry-breaking-informal}, with the two claims proved separately in Section~\ref{subsec:proof-wl-separating-lpas} and Section~\ref{subsec:proof-unit-literal-identification}. Throughout, \(G_T\)
denotes the signed typed variable--clause graph of a CNF formula \(T\), with
variable and clause node types and signed edges for positive and negative
literal occurrences.

\begin{definition}[WL indistinguishability and identification]
The 1-WL test compares two signed typed graphs by running color refinement on
their disjoint union, respecting node types and signed edge labels. We write
\(T\equiv_{\mathrm{WL}} T'\) if the stable color multisets of \(G_T\) and
\(G_{T'}\) agree. A signed typed graph \(G\) is \emph{identified by 1-WL} if
1-WL distinguishes \(G\) from every non-isomorphic signed typed graph.
\end{definition}

\begin{definition}[WL-separating LPA]
A label-preserving augmentation \(A\) is \emph{WL-separating} if there exist
CNF formulas \(T,T'\) such that \(T\) is satisfiable, \(T'\) is unsatisfiable,
\(T\equiv_{\mathrm{WL}}T'\), but
\[
A(T)\not\equiv_{\mathrm{WL}}A(T').
\]
\end{definition}

\begin{definition}[Resolution and variable elimination]
One-step resolution augments a CNF formula by adding all non-tautological
resolvents obtainable from one resolution step between two existing clauses.
Variable elimination on \(x_i\) removes the clauses containing \(x_i\) or
\(\neg x_i\) and adds all non-tautological resolvents between opposite-polarity
clauses on \(x_i\). Both transformations preserve satisfiability.
\end{definition}

\subsection{WL-separating resolution and variable elimination}
\label{subsec:proof-wl-separating-lpas}

\newcommand{\resolutionEightCycle}{
    \def\w{2.5cm}  %
    \def\h{2.5cm}  %

    \VcgVar[at={(-\w, 0)}]{x4}{$x_4$};
    \VcgVar[at={(0, \h)}]{x1}{$x_1$};
    \VcgVar[at={(\w, 0)}]{x2}{$x_2$};
    \VcgVar[at={(0, -\h)}]{x3}{$x_3$};

    \Clause[at={($(x1)!0.5!(x2)$)}]{c12}{};
    \Clause[at={($(x2)!0.5!(x3)$)}]{c23}{};
    \Clause[at={($(x3)!0.5!(x4)$)}]{c34}{};
    \Clause[at={($(x4)!0.5!(x1)$)}]{c41}{};

    \Clause[at={($(0,0)!0.6!(c12)$)}]{c24}{};
    \Clause[at={($(0,0)!0.6!(c23)$)}]{c13}{};
    \Clause[at={($(0,0)!0.6!(c34)$)}]{cn24}{};
    \Clause[at={($(0,0)!0.6!(c41)$)}]{cn13}{};

    \NegEdge{x1}{c12};
    \PosEdge{c12}{x2};
    \PosEdge{x2}{c23};
    \PosEdge{c23}{x3};
    \NegEdge{x3}{c34};
    \PosEdge{c34}{x4};
    \PosEdge{x4}{c41};
    \PosEdge{c41}{x1};

    \PosEdge{x2}{c24};
    \PosEdge{c24}{x4};
    \PosEdge{x1}{c13};
    \PosEdge{c13}{x3};
    \NegEdge{x2}{cn24};
    \NegEdge{cn24}{x4};
    \NegEdge{x1}{cn13};
    \NegEdge{cn13}{x3};
}

\newcommand{\resolutionFourCycles}{
    \def\w{2.5cm}
    \def\h{1.7cm}

    \VcgVar[at={(-1.5*\w, 0)}]{x2}{$x_2$};
    \VcgVar[at={(-\w/2, 0)}]{x1}{$x_1$};
    \VcgVar[at={(\w/2, 0)}]{x3}{$x_3$};
    \VcgVar[at={(1.5*\w, 0)}]{x4}{$x_4$};

    \Clause[at={($(x2) + (\w/2,3*\h/4)$)}]{c12}{};
    \Clause[at={($(x2) + (\w/2,-3*\h/4)$)}]{cn12}{};
    \Clause[at={($(x4) + (-\w/2,3*\h/4)$)}]{c34}{};
    \Clause[at={($(x4) + (-\w/2,-3*\h/4)$)}]{cn34}{};

    \Clause[at={(0,\h)}]{cn1n3}{};
    \Clause[at={(0,2*\h/4)}]{c13}{};
    \Clause[at={(0,-\h)}]{cn2n4}{};
    \Clause[at={(0,-2*\h/4)}]{c24}{};

    \PosEdge{x1}{c12};
    \PosEdge{c12}{x2};
    \NegEdge{x1}{cn12};
    \PosEdge{cn12}{x2};
    \PosEdge{x3}{c34};
    \PosEdge{c34}{x4};
    \NegEdge{x3}{cn34};
    \PosEdge{cn34}{x4};
    \NegEdge{x1}{cn1n3};
    \NegEdge{cn1n3}{x3};
    \PosEdge{x1}{c13};
    \PosEdge{c13}{x3};
    \NegEdge{x2}{cn2n4};
    \NegEdge{cn2n4}{x4};
    \PosEdge{x2}{c24};
    \PosEdge{c24}{x4};
}

\begin{figure}[h]
    \centering
    \resizebox{0.32\linewidth}{!}{%
    \begin{tikzpicture}[baseline=(current bounding box.center)]
        \resolutionEightCycle
    \end{tikzpicture}}%
    \hspace{0.03\linewidth}%
    \resizebox{0.45\linewidth}{!}{%
    \begin{tikzpicture}[baseline=(current bounding box.center)]
        \resolutionFourCycles
    \end{tikzpicture}}%
    \caption{Variable-clause graphs of $T$ (left) and $T'$ (right) for Theorem~\ref{thm:lpa-wl-separating}.}
    \label{fig:wl_separating_example}
\end{figure}
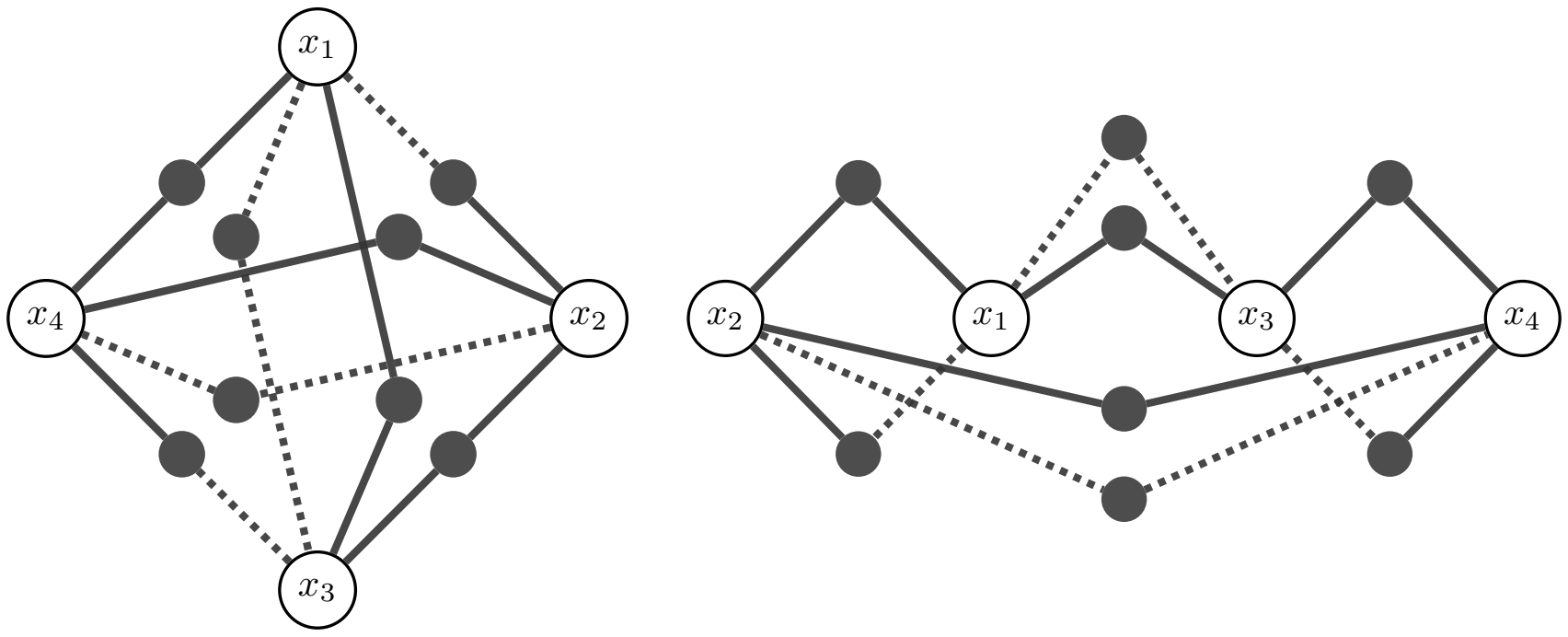

In this section, we show that some label-preserving augmentations are WL-separating. Informally, this implies that they expose structural facts about the formula that were previously unobservable for 1-WL GNNs.

\begin{theorem}[Resolution and variable elimination are WL-separating]

\label{thm:lpa-wl-separating}
One-step resolution and variable elimination are WL-separating
label-preserving augmentations: there exist CNF formulas \(T\) and \(T'\) such
that \(T\) is satisfiable, \(T'\) is unsatisfiable, \(G_T\) and \(G_{T'}\) are
1-WL-indistinguishable, but applying the corresponding augmentation yields
formulas whose signed typed variable--clause graphs are distinguished by 1-WL. This holds regardless of any randomness in the augmentation.
\end{theorem}

\begin{proof}
It is enough to exhibit one satisfiable formula and one unsatisfiable formula
that are initially indistinguishable by 1-WL, but become distinguishable after
the augmentation.

Let
\[
\begin{aligned}
T={}&
(\neg x_1\vee x_2)\wedge(x_2\vee x_3)\wedge(\neg x_3\vee x_4)
\wedge(x_4\vee x_1)\\
&\wedge(x_1\vee x_3)\wedge(\neg x_1\vee\neg x_3)
\wedge(x_2\vee x_4)\wedge(\neg x_2\vee\neg x_4),
\end{aligned}
\]
and
\[
\begin{aligned}
T'={}&
(x_1\vee x_2)\wedge(\neg x_1\vee x_2)\wedge(x_3\vee x_4)
\wedge(\neg x_3\vee x_4)\\
&\wedge(x_1\vee x_3)\wedge(\neg x_1\vee\neg x_3)
\wedge(x_2\vee x_4)\wedge(\neg x_2\vee\neg x_4).
\end{aligned}
\]
The formula \(T\) is satisfiable, for instance by
\((x_1,x_2,x_3,x_4)=(1,1,0,0)\). The formula \(T'\) is unsatisfiable. Indeed,
if \(x_1=1\), then \(\neg x_1\vee\neg x_3\) forces \(x_3=0\), then
\(x_3\vee x_4\) forces \(x_4=1\), and then \(\neg x_2\vee\neg x_4\) forces
\(x_2=0\), contradicting \(\neg x_1\vee x_2\). If \(x_1=0\), then
\(x_1\vee x_3\) forces \(x_3=1\), then \(\neg x_3\vee x_4\) forces \(x_4=1\),
and again \(\neg x_2\vee\neg x_4\) forces \(x_2=0\), contradicting
\(x_1\vee x_2\).

The signed typed variable--clause graphs \(G_T\) and \(G_{T'}\) (Figure~\ref{fig:wl_separating_example}) are
1-WL-indistinguishable. In both formulas, color refinement stabilizes with the
same variable color classes
\[
V_A=\{x_1,x_3\},
\qquad
V_B=\{x_2,x_4\}.
\]
The clause color multiset is also the same in the two graphs: one clause has
signed profile \((+V_A,+V_A)\), one has \((-V_A,-V_A)\), one has
\((+V_B,+V_B)\), one has \((-V_B,-V_B)\), two have \((+V_A,+V_B)\), and two
have \((-V_A,+V_B)\). These profiles define a stable partition, because every
variable in \(V_A\) and every variable in \(V_B\) sees the same signed multiset
of clause-profile colors as the other variable in its class. Hence the stable
color histograms agree, so \(T\equiv_{\mathrm{WL}}T'\).

Now apply one-step resolution. In \(T'\), resolving
\((x_1\vee x_2)\) with \((\neg x_1\vee x_2)\) produces the unit clause
\((x_2)\), and resolving \((x_3\vee x_4)\) with \((\neg x_3\vee x_4)\) produces
\((x_4)\). In \(T\), no one-step resolution produces a unit clause: every
non-tautological resolvent from the displayed binary clauses is again binary.
Thus the one-step resolution augmentations are distinguished by 1-WL, since
the augmented graph for \(T'\) contains unit-clause nodes while the augmented
graph for \(T\) does not. Hence one-step resolution is WL-separating.

Variable elimination is WL-separating using the same pair. Eliminating \(x_1\)
from \(T'\) includes the resolvent \((x_2)\) from
\((x_1\vee x_2)\) and \((\neg x_1\vee x_2)\). In \(T\), there is no variable such that eliminating it yields a unit clause (this follows from the same resolvent inspection above). Therefore the variable-elimination augmentations are also distinguished by 1-WL.
\end{proof}

\subsection{Identification by random unit-literal augmentation}
\label{subsec:proof-unit-literal-identification}

\begin{definition}[Random unit-literal augmentation]
Let \(T\) have original clauses \(C_1,\ldots,C_m\). For each
\(i\in[s]\), introduce a fresh variable \(y_i\), add the unit clause
\((y_i)\), and independently for every original clause \(C_j\), add the
literal \(\neg y_i\) to \(C_j\) with probability \(p\in(0,1)\). The resulting
formula is denoted \(\widehat T\).
\end{definition}

\begin{theorem}[Random unit-literal augmentation identifies formulas]
\label{thm:unit-literal-wl-identification}
Let \(T\) be a CNF formula with \(m\) clauses and no unit clauses. Form
\(\widehat T\) by introducing \(s=\lceil\gamma\log m\rceil\) fresh unit
variables \(y_1,\ldots,y_s\), adding the unit clauses \((y_i)\), and adding
\(\neg y_i\) independently to each original clause with a fixed probability
\(p\in(0,1)\). For a sufficiently large constant \(\gamma=\gamma(p)\), the
signed typed variable--clause graph \(G_{\widehat T}\) is identified by 1-WL with
probability \(1-o(1)\) as \(m\to\infty\).
\end{theorem}

\begin{lemma}
\label{lem:clause-discrete-implies-wl-identified}
Let \(G_T\) be a signed typed variable--clause graph. If the stable 1-WL coloring is
discrete on the clause nodes, then \(G_T\) is identified by 1-WL.
\end{lemma}

\begin{proof}
Suppose \(G_T\) is not identified. Then there is a non-isomorphic signed typed
graph \(H\) with the same stable WL color multiset. Since clause nodes are
initially colored differently from variable nodes, clause colors match only
clause colors. Discreteness on the clauses of \(G_T\) therefore gives a unique
color-preserving bijection from the clause nodes of \(G_T\) to the clause nodes
of \(H\).

For a variable node \(v\), define its signed clause fingerprint by
\[
\operatorname{fp}(v)
=
\left(
\{\chi^\ast(c):c\in N_+(v)\},
\{\chi^\ast(c):c\in N_-(v)\}
\right),
\]
where \(\chi^\ast\) is the stable coloring. Because the clause colors are
unique, this fingerprint records exactly which clauses contain \(v\) positively
and negatively. Stable 1-WL colors determine these fingerprints. Hence any
bijection between same-colored variable nodes, together with the unique clause
bijection above, preserves signed adjacency. This yields an isomorphism,
contradicting the choice of \(H\).
\end{proof}

\begin{lemma}
\label{lem:binomial-distinct-log-many}
Fix \(p\in(0,1)\), let \(D_1,\ldots,D_s\) be i.i.d.\
\(\operatorname{Bin}(m,p)\), and let \(s=O(\log m)\). Then
\[
\Pr(D_1,\ldots,D_s \text{ are pairwise distinct})=1-o(1).
\]
\end{lemma}

\begin{proof}
For \(X,Y\stackrel{\mathrm{i.i.d.}}{\sim}\operatorname{Bin}(m,p)\),
\[
\Pr(X=Y)
=
\sum_k \Pr(X=k)^2
\le
\max_k \Pr(X=k).
\]
By Stirling's formula, \(\max_k\Pr(X=k)\le C_p m^{-1/2}\) for a constant
\(C_p\) depending only on \(p\). A union bound over the \(\binom{s}{2}\) pairs
gives
\[
\Pr(\exists i<j:D_i=D_j)
\le
\binom{s}{2}C_p m^{-1/2}
=o(1),
\]
because \(s=O(\log m)\).
\end{proof}

\begin{lemma}
\label{lem:random-unit-fingerprints}
Fix \(p\in(0,1)\), and let \(s=\lceil\gamma\log m\rceil\). For every original
clause \(C_j\), define its unit-literal fingerprint
\[
\sigma(C_j)
=
\bigl(\mathbf 1[\neg y_1\in C_j],\ldots,\mathbf 1[\neg y_s\in C_j]\bigr)
\in\{0,1\}^s.
\]
For sufficiently large \(\gamma=\gamma(p)\), the fingerprints
\(\sigma(C_1),\ldots,\sigma(C_m)\) are pairwise distinct with probability
\(1-o(1)\).
\end{lemma}

\begin{proof}
For two fixed distinct clauses \(C_j,C_k\), the two bits contributed by a fixed
fresh variable \(y_i\) agree with probability
\[
q:=p^2+(1-p)^2<1.
\]
The \(s\) fresh variables are sampled independently, so
\(\Pr(\sigma(C_j)=\sigma(C_k))=q^s\). By a union bound,
\[
\Pr(\exists j<k:\sigma(C_j)=\sigma(C_k))
\le
\binom{m}{2}q^s.
\]
Choosing \(\gamma>2/(-\log q)\) makes this upper bound \(o(1)\).
\end{proof}

\begin{proof}[Proof of Theorem~\ref{thm:unit-literal-wl-identification}]
Let \(D_i\) be the number of original clauses to which \(\neg y_i\) was added.
Then \(D_i\sim\operatorname{Bin}(m,p)\). Since \(s=\lceil\gamma\log m\rceil\),
Lemma~\ref{lem:binomial-distinct-log-many} implies that, with probability
\(1-o(1)\), all values \(D_i\) are distinct. Also, by increasing \(\gamma\) if
needed, Lemma~\ref{lem:random-unit-fingerprints} implies that, with probability
\(1-o(1)\), all original clauses have distinct unit-literal fingerprints.

Condition on these two high-probability events. Since \(T\) originally has no
unit clauses, the newly added unit clauses \((y_i)\) are distinguished from the
original clauses by signed color refinement: they are clause nodes of signed
degree one, adjacent positively to a fresh variable. Once unit clauses are
distinguished, each fresh variable \(y_i\) is distinguished from every original
variable because it is adjacent to such a unit clause. The fresh variables are
also distinguished from one another because \(y_i\) has exactly \(D_i\) negative
edges to original clauses, and the \(D_i\)'s are pairwise distinct. Therefore
the \(y_i\)'s have unique stable WL colors, and then their unit clauses
\((y_i)\) also have unique stable colors.

Now consider the original clauses after augmentation. Their neighborhoods
include the uniquely colored fresh variables \(y_i\) for precisely the indices
appearing in their fingerprints \(\sigma(C_j)\), all through negative edges.
Because the fingerprints are pairwise distinct, the original clause nodes have
pairwise distinct stable WL colors. The new unit clauses also have pairwise
distinct stable colors, as argued above, and are distinguished from original
clauses. Hence the stable coloring is discrete on all clause nodes of
\(G_{\widehat T}\).

By Lemma~\ref{lem:clause-discrete-implies-wl-identified},
\(G_{\widehat T}\) is identified by 1-WL. The failure probability is the sum of
the two \(o(1)\) error probabilities above, so the identification holds with
probability \(1-o(1)\).
\end{proof}

\noindent\textbf{Note on Canonical vs. Non-canonical Labeling.}

Theorem~\ref{thm:unit-literal-wl-identification} shows that repeated unit literal addition produces a formula which is identified by WL with probability $1-o(1)$. The mechanism is that random degrees and adjacency patterns act as unique node identifiers. From the perspective of GNNs, this added information exposes structure that message passing could not otherwise access. Even though the identifiers are random instead of canonical, recent work studying identifier-agnostic GNNs \cite{soeteman2026expressive} shows that they increase expressivity in a generalizable way, as long as the GNN remains invariant to the particular identifiers used. In our setting, label preservation provides a justification for this non-canonical representation: although the mapping from the original formula to the augmented formula is not one-to-one, it still represents the same SAT decision problem. Thus, a robust neural SAT solver may exploit the additional structure while still making consistent predictions across equivalent augmentations, even in cases where message passing on the original VCG lacks the expressivity to do so \cite{peltonen2026expressive}.

\section{Effects of label-preserving augmentations}
\label{sec:augmentation-effects}

We analyze how several label-preserving augmentations change the
multilinear objective, the exact product-measure unsatisfiability probability, and the
smoothness parameters used in Proposition~\ref{thm:smoothness}. We keep the
notation of Section~\ref{sec:sat-maxsat-background} and
Eq.~\eqref{eq:inst-loss}: a CNF
instance is \(T=(V,\Phi)\), with \(\Phi=C_1\wedge\cdots\wedge C_m\), clause
violation probabilities \(q_j(p)\), and objective
\(\mathcal L_T(p)=\sum_j q_j(p)\). We write
\[
P_\Phi(p):=\Pr_{X\sim\mu_p}[\Phi(X)=0],
\qquad
S_\Phi(p):=1-P_\Phi(p),
\]
and define the union-bound gap
\[
\Gamma_T(p):=\mathcal L_T(p)-P_\Phi(p)\ge 0.
\]
For any displayed clause \(D\), \(q_D(p)\) denotes the same violation monomial
as the main-text clause terms \(q_j(p)\). To track smoothness more precisely,
define
\[
d_T(i):=|\{j:i\in A(j)\}|,
\qquad
\lambda_T(i):=\sum_{j:i\in A(j)}(a(C_j)-1),
\]
and
\[
\Delta(T):=\max_i d_T(i),
\qquad
\Lambda(T):=\max_i\lambda_T(i).
\]
Adding an empty clause leaves both \(\Delta\) and \(\Lambda\) unchanged,
since it contains no variables.
The proof of Proposition~\ref{thm:smoothness} shows the sharper bound
\(\|\nabla^2\mathcal L_T(p)\|_2\le \Lambda(T)\), and
\(\Lambda(T)\le (w-1)\Delta(T)\) for width at most \(w\).

\subsection{Size-increasing transformations}
\label{sec:size-increasing-effects}

\noindent\textbf{Fresh unit-clause augmentation.}
Let \(u\) be a fresh variable, and let \(J\subseteq[m]\) be a set of clauses to
modify. The augmented instance \(\widehat T=(\widehat V,\widehat\Phi)\) is
obtained by adding the unit clause \((u)\), replacing \(C_j\) by
\(C_j\vee\neg u\) for \(j\in J\), and leaving the other clauses unchanged.
Write
\[
Q_J(p):=\sum_{j\in J}q_j(p),
\]
and let \(p_u\) be the Bernoulli marginal of the fresh variable.

\begin{proposition}
The augmented formula satisfies
\[
S_{\widehat\Phi}(p,p_u)=p_u S_\Phi(p),
\qquad
P_{\widehat\Phi}(p,p_u)=1-p_u S_\Phi(p),
\]
and
\[
\mathcal L_{\widehat T}(p,p_u)
=\mathcal L_T(p)+(1-p_u)(1-Q_J(p)).
\]
Consequently,
\[
\Gamma_{\widehat T}(p,p_u)-\Gamma_T(p)
=(1-p_u)(P_\Phi(p)-Q_J(p)).
\]
\end{proposition}

\begin{proof}
For \(j\in J\), \((u)\wedge(C_j\vee\neg u)\) is equivalent to
\((u)\wedge C_j\), so \(\widehat\Phi\) is equivalent to \(u\wedge\Phi\). This
gives the exact satisfiability identity. The new unit clause contributes
\(1-p_u\) to the objective, while a modified clause \(C_j\vee\neg u\) is violated
with probability \(p_u q_j(p)\). Summing the unchanged and modified terms gives
the objective identity, and subtracting the exact unsatisfiability probabilities
gives the gap identity.
\end{proof}

Thus the transformed formula's own gap can move in either direction. However,
if the lower bound is transported back to the original
formula using \(S_\Phi=p_u^{-1}S_{\widehat\Phi}\), then
\[
p_u^{-1}(1-\mathcal L_{\widehat T})-(1-\mathcal L_T)
=-\frac{1-p_u}{p_u}\sum_{j\notin J}q_j(p)\le 0
\qquad (p_u>0),
\]
so this augmentation never improves the transported upper bound on the
original formula's unsatisfiability probability.

Let \(s_i:=|\{j\in J:i\in A(j)\}|\). For the original variables,
\[
d_{\widehat T}(i)=d_T(i),
\qquad
\lambda_{\widehat T}(i)=\lambda_T(i)+s_i,
\]
while the fresh variable satisfies
\[
d_{\widehat T}(u)=|J|+1,
\qquad
\lambda_{\widehat T}(u)=\sum_{j\in J}a(C_j).
\]
Hence the unnormalized smoothness bound typically increases, and the normalized
bound can move either way because both the numerator and the clause count have
changed.

\noindent\textbf{Subsumed clause addition.}
Suppose \(D\) is a non-tautological clause subsumed by an existing clause, i.e.,
some \(C_a\) contains only literals already contained in \(D\). Let
\(\widehat T\) be obtained by adding \(D\) while keeping all original clauses.
Then \(\widehat\Phi\) is logically equivalent to \(\Phi\), so
\[
S_{\widehat\Phi}=S_\Phi,\qquad P_{\widehat\Phi}=P_\Phi,
\]
but
\[
\mathcal L_{\widehat T}=\mathcal L_T+q_D,
\qquad
\Gamma_{\widehat T}=\Gamma_T+q_D.
\]
Thus the transported unsat bound becomes looser, except at points where \(q_D=0\).
Moreover,
\[
\Delta(\widehat T)\le \Delta(T)+1,
\qquad
\Lambda(\widehat T)\le \Lambda(T)+\max\{a(D)-1,0\},
\]
so the unnormalized smoothness bound can only worsen or stay fixed.

\noindent\textbf{Resolution addition with parents kept.}
Let \(C_a=(u\vee A)\) and \(C_b=(\neg u\vee B)\), and assume the resolvent
\(R=A\vee B\) is non-tautological. If \(\widehat T\) is obtained by keeping the
parents and adding \(R\), then \(C_a\wedge C_b\Rightarrow R\), so the Boolean
function is unchanged:
\[
S_{\widehat\Phi}=S_\Phi,\qquad P_{\widehat\Phi}=P_\Phi.
\]
The objective and gap change by
\[
\mathcal L_{\widehat T}=\mathcal L_T+q_R,
\qquad
\Gamma_{\widehat T}=\Gamma_T+q_R.
\]
The transported unsat bound therefore becomes looser or equal. The structural smoothness
parameters obey
\[
\Delta(\widehat T)\le \Delta(T)+1,
\qquad
\Lambda(\widehat T)\le \Lambda(T)+\max\{a(R)-1,0\}.
\]

\subsection{Size-decreasing transformations}
\label{sec:size-decreasing-effects}

\noindent\textbf{Unit propagation.}
Assume \(T\) contains the unit clause \((u)\). Apart from this unit clause,
partition the clauses containing \(u\) as
\[
S_+=\{u\vee A_j\}_j,\qquad
S_-=\{\neg u\vee B_k\}_k,
\]
and let \(R\) denote the clauses that do not mention \(u\). Unit propagation
produces \(T'\) with clauses \(R\cup\{B_k\}_k\). Define
\[
Q_+(p):=\sum_j q_{A_j}(p),
\qquad
Q_-(p):=\sum_k q_{B_k}(p),
\qquad
\mathcal L_R(p):=\sum_{C\in R}q_C(p).
\]
Then
\[
S_\Phi(p,p_u)=p_u S_{\Phi'}(p),
\]
and
\[
\mathcal L_T(p,p_u)
=(1-p_u)(1+Q_+(p))+p_u Q_-(p)+\mathcal L_R(p),
\qquad
\mathcal L_{T'}(p)=Q_-(p)+\mathcal L_R(p).
\]
Consequently,
\[
\mathcal L_{T'}-\mathcal L_T
=(1-p_u)(Q_- -1-Q_+).
\]
Although the transformed formula's own gap need not change monotonically, the
transported upper bound on the original formula's unsatisfiability probability
is always tighter or equal:
\[
p_u(1-\mathcal L_{T'})-(1-\mathcal L_T)
=(1-p_u)(Q_+ + \mathcal L_R)\ge 0.
\]
All surviving clauses are either unchanged or shortened, and some clauses are
removed. Therefore, for every surviving variable \(i\neq u\),
\[
d_{T'}(i)\le d_T(i),
\qquad
\lambda_{T'}(i)\le \lambda_T(i),
\]
so \(\Delta(T')\le\Delta(T)\) and \(\Lambda(T')\le\Lambda(T)\).

\noindent\textbf{Subsumed clause elimination.}
If \(C_a\subseteq C_b\), deleting \(C_b\) gives an equivalent formula \(T'\).
Thus
\[
S_{\Phi'}=S_\Phi,\qquad P_{\Phi'}=P_\Phi,
\]
while
\[
\mathcal L_{T'}=\mathcal L_T-q_{C_b},
\qquad
\Gamma_{T'}=\Gamma_T-q_{C_b}.
\]
The transported unsat bound becomes tighter or equal. The same deletion decreases the
structural smoothness parameters:
\[
\Delta(T')\le \Delta(T),
\qquad
\Lambda(T')\le \Lambda(T).
\]

\noindent\textbf{Pure literal elimination.}
Assume \(u\) is pure positive and appears in clauses
\[
u\vee D_1,\ldots,u\vee D_t.
\]
Let \(T'\) be obtained by deleting these clauses, and let
\[
H:=T'\cup\{D_1,\ldots,D_t\}
\]
be the formula obtained by setting \(u=0\). Then
\[
S_\Phi(p,p_u)=p_u S_{\Phi'}(p)+(1-p_u)S_H(p),
\qquad
S_H(p)\le S_{\Phi'}(p).
\]
Writing \(Q_D(p):=\sum_{r=1}^t q_{D_r}(p)\), the objective relation is
\[
\mathcal L_T(p,p_u)=\mathcal L_{T'}(p)+(1-p_u)Q_D(p),
\]
so
\[
\mathcal L_{T'}-\mathcal L_T=-(1-p_u)Q_D\le 0.
\]
The gap satisfies
\[
\Gamma_{T'}-\Gamma_T
=(1-p_u)\bigl((S_{\Phi'}-S_H)-Q_D\bigr)\le 0,
\]
because \(S_{\Phi'}-S_H\le Q_D\) for the deleted residual clauses. The simplified
formula therefore has a union-bound gap no larger than the original formula's.
Each gap is measured against its own unsatisfiability probability. Recovering
the original probability also requires the residual formula \(H\). Pure literal
elimination also removes clauses and literal occurrences, so
\[
\Delta(T')\le\Delta(T),
\qquad
\Lambda(T')\le\Lambda(T).
\]

Across the size-decreasing transformations above, the unnormalized smoothness
bound improves or stays fixed. For normalized objectives, monotonicity is not
guaranteed because the clause count changes at the same time as the row-sum
parameter.

\noindent\textbf{Comparison across transformations.}
In Table~\ref{tab:augmentation-effects-summary}, we use the abbreviations
from Appendix~\ref{sec:label_preserving_augmentations}.
We compare the unnormalized objective \(\mathcal L_T\) and the structural
smoothness bound \(\Lambda(T)\), the sharper row-sum bound for
Eq.~\eqref{eq:smooth-claim}.

\medskip
\noindent\begin{minipage}{\linewidth}
\centering
\captionsetup{type=table,position=top,skip=5pt}
\caption{Effects of label-preserving transformations. The arrows allow
equality, \(=\) means unchanged, and a dash means either direction is
possible. For tightness, \(\uparrow\) means a tighter bound.}
\label{tab:augmentation-effects-summary}
\begin{tabular*}{\linewidth}{@{\extracolsep{\fill}}lcccc@{}}
\toprule
Transformation & \(\Pr[\Phi(X)=0]\) & Objective & Tightness & Smoothness \\
\midrule
\texttt{AU} & \(\uparrow\) & -- & \(\downarrow\) & \(\uparrow\) \\
\texttt{SA} & \(=\) & \(\uparrow\) & \(\downarrow\) & \(\uparrow\) \\
\texttt{CR} & \(=\) & \(\uparrow\) & \(\downarrow\) & \(\uparrow\) \\
\addlinespace
\texttt{UP} & \(\downarrow\) & -- & \(\uparrow\) & \(\downarrow\) \\
\texttt{SC} & \(=\) & \(\downarrow\) & \(\uparrow\) & \(\downarrow\) \\
\texttt{PL} & \(\downarrow\) & \(\downarrow\) & \(\uparrow\) & \(\downarrow\) \\
\bottomrule
\end{tabular*}
\end{minipage}
\par\medskip

To compare tightness, we transport the upper bound on the probability of
failure back to the original formula whenever possible. Subsumed clause
addition, resolution addition, and subsumed clause elimination preserve the
Boolean function on the original variables. For unit-literal augmentation
and unit propagation, we use the probability identities above. For pure
literal elimination, recovering the original probability requires the residual
term \(S_H\), so we compare each formula's own gap, \(\Gamma_{T'}\le\Gamma_T\).

\section{Detailed experimental protocols and results}
\label{sec:experiments-appendix}

For the G4SATBench experiments, we generate instances with our own code
following its benchmark families~\citep{li2023g4satbench}. We use our own solver
implementations and do not reuse its released datasets or solver code.

\subsection{Certified-basin boundary diagnostics}
\label{sec:experiments-pwa}

We first isolate the certified-basin theorem as a boundary diagnostic,
separate from augmentation.  The goal of this experiment is to compare the sign
and size of the certified-basin margin with the empirical projected-GD basin on two fixed
symmetric formulas: the parity-one XOR cycle and the exactly-one CNF, both with
\(n=50\).  All runs in this diagnostic use projected GD directly on the
marginal vector \(p\), the exact multilinear objective on the unaugmented CNF
clause list, exact analytic gradients in double precision, CPU execution,
projection onto \([0,1]^{50}\) after every update, learning rate \(\eta=1\),
and \(20{,}000\) full-batch steps.  We plot only the certified-basin margin.  A point is
colored blue when the final continuous objective is zero and deterministic
threshold rounding \(p_i\ge 1/2\) satisfies the formula, and red otherwise.

For the XOR-cycle experiment, the formula is
\[
\bigwedge_{i=1}^{50}
\left[(x_i\vee x_{i+1})\wedge(\neg x_i\vee \neg x_{i+1})\right],
\qquad x_{51}=x_1.
\]
We target an alternating satisfying assignment, initialize all variables true
under that target to \(p_T^0\), and initialize all variables false under that
target to \(p_F^0\).  For this two-level family, direct differentiation gives
the certified-basin margin
\[
\min\{2p_T^0-1,\,1-2p_F^0\}.
\]
The complementary alternating assignment has the same expression with the two
classes swapped; the top-left panel of Figure~\ref{fig:main-convergence-diagnostics}
reports the better of the two margins.  Positive margin means one
alternating solution is certified by the condition, zero is the boundary, and
negative margin violates this two-level certified-basin check.

For the exactly-one experiment, the formula is
\[
(x_1\vee\cdots\vee x_{50})
\wedge
\bigwedge_{1\le i<j\le 50}(\neg x_i\vee\neg x_j).
\]
We fix target coordinate \(r=1\), initialize \(p_r^0=0.51\), and set all other
coordinates to a common value \(q\).  The certified-basin margin used in the bottom-left panel of
Figure~\ref{fig:main-convergence-diagnostics} is
\[
\min\left\{2p_r^0-1,\,
\prod_{i\neq r}(1-p_i^0)-\sum_{i\neq r}p_i^0\right\}.
\]
For this one-parameter slice, the certified-basin boundary is
\(q_\star=0.0115500425716365\), where \((1-q_\star)^{49}=49q_\star\).
The scatter uses the same grid as the XOR-cycle experiment: four positive-margin
initializations, one boundary row, and four negative-margin initializations.

\subsection{Symmetry and augmentation on exactly-one}
\label{sec:experiments-eo-symmetry-au}

Table~\ref{tab:eo-gnn-pgd-loss-only} is a separate experiment from the certified-basin
margin diagnostic above.  Here the goal is to test how exact symmetry and
unit-literal augmentation affect optimization on the exactly-one family as
\(n\) varies.  We write EO for the unaugmented exactly-one CNF, which has
$m=1+\binom{n}{2}$ clauses, and EO+AU for the standard unit-literal append
augmentation. In EO+AU we add marker variables $y_1,\ldots,y_s$, add the unit
clauses $(y_a)$, and decorate existing EO clauses by appending negative marker
literals $\neg y_a$. This is the only augmentation used in the EO+AU rows of
Table~\ref{tab:eo-gnn-pgd-loss-only}. The Boolean formula is
satisfiability-preserving under unit propagation, but the continuous objective
optimized in the augmented rows is changed.

The PGD rows probe two initialization regimes: a fully symmetric start and a
certified asymmetric start.  Each PGD run optimizes the exact multilinear
objective of its input formula using analytic gradients in double precision on CPU,
projection to $[0,1]^d$ after every step, learning rate $\eta=1$, and
$20{,}000$ full-batch steps. The PGD+AU rows use $s=\lceil 0.1m\rceil$
markers, and each marker decorates exactly $\lceil 0.1m\rceil$ original EO
clauses chosen uniformly without replacement. The symmetric initialization sets
every input marginal, including markers, to $1/2$. The certified initialization sets
$p_r^0=0.51$, $p_i^0=0.01$ for $i\neq r$, and initializes each marker at
$0.51$, toward the truth value enforced by its unit clause. This certified
initialization satisfies $(1-0.01)^{n-1}>(n-1)0.01$ for every $n$ in the
sweep. All PGD objective values reported in the table are final original EO objective values, even
when the optimized objective is the augmented one.

The GNN rows test the architectural symmetry limitation and the effect of AU on
that limitation.  The unaugmented GNN uses signed message passing without node
identifiers, so it is constrained by 1-WL color classes of the input graph. It
uses degree and signed-degree features, signed sum aggregation, ReLU MLP
updates, a sigmoid output head, Adam with learning rate $10^{-4}$, and
$2{,}000$ full-batch steps on the original EO objective. For GNN+AU, the input and
training objective are both augmented. We use normalized degree/count features,
signed mean aggregation, ReLU MLP updates, a sigmoid output head over all input
variables including markers, Adam with learning rate $10^{-4}$, and $10{,}000$
full-batch steps. Its augmentation schedule keeps $s=\lceil 0.1m\rceil$
markers but uses sparser wiring: each marker decorates
$k=5\lceil n/20\rceil$ original clauses. The GNN+AU objective values are again
evaluated only on the original EO clauses.

\begin{table}[t]
\centering
\scriptsize
\setlength{\tabcolsep}{4pt}
\caption{Symmetry and augmentation sweep on the exactly-one family. Entries
are final original EO multilinear objective values for GNN and PGD variants across $n$.
The GNN row is the unaugmented degree-feature message-passing baseline. Both
augmented rows use only standard unit-literal append augmentation, which adds
marker units $(y_a)$ and appends $\neg y_a$ to existing EO clauses. The GNN+AU
row uses $s=\lceil 0.1m\rceil$ markers and $k=5\lceil n/20\rceil$ decorated
clauses per marker. The PGD+AU rows use $s=\lceil 0.1m\rceil$ markers and
$k=\lceil 0.1m\rceil$ decorated clauses per marker. PGD rows use $20{,}000$
projected-gradient steps with $\eta=1$; GNN+AU uses $10{,}000$ Adam steps.}
\label{tab:eo-gnn-pgd-loss-only}
\begin{tabular}{llrrrrr}
\toprule
Setting & Method & $n=10$ & $n=20$ & $n=30$ & $n=40$ & $n=50$ \\
\midrule
\multirow{2}{*}{\textit{No augmentation}}
& GNN & $0.700238$ & $0.714765$ & $0.719304$ & $0.721521$ & $0.722834$ \\
& PGD & $45$ & $190$ & $435$ & $780$ & $1225$ \\
\midrule
\multirow{2}{*}{\begin{tabular}[c]{@{}l@{}}\textit{Unit-literal}\\\textit{augmentation}\end{tabular}}
& GNN+AU & $9.29{\times}10^{-7}$ & $2.84{\times}10^{-4}$ & $1.03{\times}10^{-5}$ & $5.62{\times}10^{-5}$ & $2.43{\times}10^{-5}$ \\
& PGD+AU & $45$ & $1$ & $1$ & $1$ & $1$ \\
\midrule
\multirow{2}{*}{\textit{Certified initialization}}
& PGD+cert. init. & $0$ & $0$ & $0$ & $0$ & $0$ \\
& PGD+AU+cert. init. & $0$ & $0$ & $0$ & $0$ & $0$ \\
\bottomrule
\end{tabular}
\end{table}

The sweep confirms the qualitative behavior seen at $n=50$. With a large step
size, symmetric projected GD does not recover the one-hot solution: in EO the
even-time endpoint is the all-ones assignment, while the standard EO+AU
symmetric runs for $n\ge 20$ end with all original variables at zero, leaving
only the large positive clause unsatisfied. Thus standard append AU by itself
does not make symmetric PGD solve these instances. The certified
initialization converges to zero original objective value in every EO and EO+AU run. The
unaugmented GNN remains trapped in the 1-WL symmetry class of the original EO
formula, whereas scheduled append AU breaks the architectural color-class tie
strongly enough for the GNN to enter a one-hot basin and drive the original EO
objective close to zero. This is an optimization observation, not a guarantee over
all random augmentations or initializations.

\subsection{Held-out G4SATBench optimization comparison} \label{sec:designchoices}

We next report a controlled study on generated instances following the
G4SATBench benchmark families~\citep{li2023g4satbench}. The purpose of this experiment is not yet to test
augmentations, but to establish a clean optimization baseline for the
unaugmented multilinear objective and to isolate the effect of three design
choices: initialization, parameterization, and optimizer.

\noindent\textbf{Protocol.}
We use a held-out subset of $588$ formulas: $7$ families, $3$ difficulty
levels, and $28$ formulas per family/difficulty cell. The families are
\texttt{sr}, \texttt{3-sat}, \texttt{ca}, \texttt{ps}, \texttt{k-clique},
\texttt{k-domset}, and \texttt{k-vercov}. Each run optimizes only the original
multilinear objective in Eq.~\eqref{eq:inst-loss}, with no augmentation clauses or
selector variables. We compare two initializations, two parameterizations, and
two optimizers. The \emph{symmetric} initialization sets all logits to zero, so
all marginals start at $0.5$. The \emph{Gaussian} initialization draws
$h\sim\mathcal{N}(0,I)$ with a deterministic per-formula seed; under the
sigmoid parameterization we set $z^{(0)}=h$, while under the projected
parameterization we set $p^{(0)}=\sigma(h)$. The parameterization is either
\emph{sigmoid}, which optimizes unconstrained logits with $p_i=\sigma(z_i)$, or
\emph{projection}, which optimizes marginals directly and projects them back to
$[0,1]$ after each step. The optimizer is either vanilla gradient descent or
Adam. All runs use learning rate $0.1$, $20{,}000$ deterministic full-batch
steps, CPU execution, and \texttt{torch.float64}. Table~\ref{tab:g4satbench-family-comparison}
aggregates over difficulty and reports family-level means and standard
deviations over the $84$ formulas from each family.

\noindent\textbf{Results.}
Table~\ref{tab:g4satbench-family-comparison} reports the mean and standard
deviation of the final multilinear objective for each method-family pair. The main
pattern is that symmetric initialization consistently outperforms Gaussian
initialization. Within the symmetric runs, sigmoid parameterization with
vanilla GD is best on \texttt{sr}, \texttt{3-sat}, \texttt{ca}, and
\texttt{ps}. The graph-derived families differ somewhat: \texttt{k-clique} is
best under symmetric projection with Adam, while \texttt{k-domset} and
\texttt{k-vercov} are best under symmetric sigmoid with Adam. We use this
experiment as the optimization baseline that later augmentation experiments
should improve upon.

\begin{table}[t]
\centering
\scriptsize
\setlength{\tabcolsep}{3pt}
\caption{Held-out unaugmented G4SATBench comparison aggregated by family. Rows correspond to initialization, projection rule, and optimizer. Each entry is the mean $\pm$ standard deviation of the final original multilinear-extension objective over all $84$ formulas from the corresponding family, pooled across the three difficulty levels, after $20{,}000$ full-batch gradient steps. Lower is better.}
\label{tab:g4satbench-family-comparison}
\resizebox{\textwidth}{!}{%
\begin{tabular}{lccccccc}
\toprule
Method & sr & 3-sat & ca & ps & k-clique & k-domset & k-vercov \\
\midrule
Symmetric / Sigmoid / GD & $\mathbf{4.87 \pm 4.30}$ & $\mathbf{4.96 \pm 3.90}$ & $\mathbf{11.72 \pm 16.79}$ & $\mathbf{8.85 \pm 8.98}$ & $1.02 \pm 0.63$ & $1.20 \pm 0.76$ & $1.74 \pm 0.93$ \\
Symmetric / Sigmoid / Adam & $5.55 \pm 5.25$ & $5.52 \pm 4.24$ & $12.86 \pm 17.93$ & $9.90 \pm 9.88$ & $1.01 \pm 0.61$ & $\mathbf{0.95 \pm 0.67}$ & $\mathbf{1.51 \pm 0.94}$ \\
Symmetric / Projection / GD & $5.14 \pm 4.64$ & $5.43 \pm 4.21$ & $12.21 \pm 17.39$ & $9.42 \pm 9.64$ & $29.04 \pm 22.18$ & $1.62 \pm 1.02$ & $3.98 \pm 12.32$ \\
Symmetric / Projection / Adam & $6.79 \pm 6.37$ & $7.08 \pm 5.49$ & $14.26 \pm 19.44$ & $11.10 \pm 10.56$ & $\mathbf{0.87 \pm 0.58}$ & $1.21 \pm 0.70$ & $1.93 \pm 1.06$ \\
Gaussian / Sigmoid / GD & $6.56 \pm 5.55$ & $7.07 \pm 5.47$ & $13.90 \pm 19.12$ & $10.96 \pm 10.31$ & $1.09 \pm 0.62$ & $1.68 \pm 0.88$ & $2.33 \pm 1.04$ \\
Gaussian / Sigmoid / Adam & $6.71 \pm 5.81$ & $6.39 \pm 4.82$ & $14.29 \pm 19.66$ & $11.21 \pm 10.77$ & $1.12 \pm 0.63$ & $1.57 \pm 0.85$ & $1.85 \pm 1.09$ \\
Gaussian / Projection / GD & $7.01 \pm 5.91$ & $7.12 \pm 5.35$ & $14.71 \pm 20.54$ & $11.54 \pm 10.86$ & $29.06 \pm 22.16$ & $1.85 \pm 0.78$ & $4.28 \pm 12.18$ \\
Gaussian / Projection / Adam & $8.04 \pm 6.97$ & $7.87 \pm 5.88$ & $15.44 \pm 21.21$ & $12.58 \pm 11.81$ & $0.94 \pm 0.55$ & $1.57 \pm 0.78$ & $1.93 \pm 1.06$ \\
\bottomrule
\end{tabular}%
}
\end{table}

\subsection{Held-out G4SATBench augmentation ablation}
\label{sec:experiments-heldout-augmentation-ablation}

We next revisit the same held-out G4SATBench subset to test whether
label-preserving transformations improve exact full-batch optimization of the
multilinear objective. Unlike the previous subsection, which selected an
optimization baseline, here we fix the benchmark and ask whether optimizing a
transformed formula yields a lower final objective on the \emph{original} formula.

\noindent\textbf{Protocol.}
We use the same $588$ held-out formulas as in the unaugmented comparison above:
$7$ families, $3$ difficulty levels, and $28$ formulas per
family/difficulty cell. Every run starts from the symmetric initialization
$p_i^{(0)}=0.5$ for all original variables. We compare two exact full-batch
optimization rules. The \emph{sigmoid} variant optimizes logits
$z\in\mathbb{R}^n$ with $p_i=\sigma(z_i)$, whereas the \emph{projected}
variant optimizes marginals directly and applies coordinatewise projection back
to $[0,1]$ after each step. Both use learning rate $0.1$, $20{,}000$
deterministic full-batch steps, CPU execution, and exact clausewise objective and
gradient evaluation in double precision. The baseline row uses the original CNF
without augmentation.

We compare three label-preserving transformations. \texttt{AU} is the
append-only unit-literal transform without extra random clauses: it adds
$s=\lceil 0.05n\rceil$ fresh marker variables, rewires exactly
$\lceil 0.05m\rceil$ original clauses per marker by appending $\neg y_a$, and
adds the positive unit clause $(y_a)$. \texttt{SA} samples
$\lceil 0.1m\rceil$ original clauses and adds one non-tautological literal to
each selected clause, thereby creating a weaker subsumed clause while keeping
the parent clause. \texttt{CR} adds up to $\lceil 0.2m\rceil$ distinct
non-tautological resolvents while keeping the parent clauses. All random
augmentation choices use deterministic per-instance seeds. In augmented runs,
optimization is performed on the transformed formula, but all reported objective values
are evaluated on the original clause list.

\noindent\textbf{Results.}
Table~\ref{tab:g4satbench-augmentation-summary} shows that the best overall
method remains unaugmented sigmoid GD. The clearest negative result is the
append-only unit-literal transform: its mean objective value is much larger than baseline
under both optimization rules, and it matches or improves only $4.8\%$ of
family/difficulty cells under sigmoid GD and $23.8\%$ under projected GD. Under
sigmoid GD, clause resolution matches or improves $0.0\%$ of cells, while
subsumed-clause addition reaches $38.1\%$. The projected comparison is more mixed: clause
resolution improves the \emph{overall} mean relative to the projected baseline,
largely because it stabilizes the \texttt{k-clique} cells where the projected
baseline is poor, but it matches or improves only $33.3\%$ of cells. Overall, on
this exact held-out optimization benchmark, the tested label-preserving
augmentations do not improve the strongest unaugmented baseline and often
increase the final objective on the original formula.

\begin{table}[t]
\centering
\scriptsize
\setlength{\tabcolsep}{4pt}
\caption{Held-out G4SATBench augmentation summary on the $588$-formula subset.
Each entry reports the mean $\pm$ standard deviation of the final original
multilinear-extension objective after $20{,}000$ exact full-batch steps. The
``Mean $\Delta$'' column reports the mean paired difference against the
corresponding unaugmented baseline under the same optimization rule, and
``Win \%'' is the percentage of the $21$ family/difficulty cells whose mean
original objective is no larger than that baseline. Lower objective values and higher win
percentage are better.}
\label{tab:g4satbench-augmentation-summary}
\begin{tabular}{lccc}
\toprule
Method & Mean final original objective & Mean $\Delta$ vs same baseline & Win \% \\
\midrule
Sigmoid GD / Baseline & $4.91 \pm 8.41$ & --- & --- \\
Sigmoid GD / AU & $19.15 \pm 31.57$ & $+14.24$ & $4.8$ \\
Sigmoid GD / CR & $5.85 \pm 8.46$ & $+0.94$ & $0.0$ \\
Sigmoid GD / SA & $5.09 \pm 8.64$ & $+0.18$ & $38.1$ \\
\midrule
Projected GD / Baseline & $9.55 \pm 15.06$ & --- & --- \\
Projected GD / AU & $23.31 \pm 32.46$ & $+13.76$ & $23.8$ \\
Projected GD / CR & $6.38 \pm 8.78$ & $-3.17$ & $33.3$ \\
Projected GD / SA & $10.64 \pm 17.94$ & $+1.09$ & $38.1$ \\
\bottomrule
\end{tabular}
\end{table}

\begin{table*}[t]
\centering
\scriptsize
\setlength{\tabcolsep}{2pt}
\caption{Mean final original multilinear-extension objective on the same held-out
G4SATBench subset, grouped by difficulty and family, after $20{,}000$ exact
full-batch steps. Rows compare the unaugmented baseline against three
label-preserving augmentations under sigmoid GD and projected GD. All reported
values are evaluated on the original clause list, not on the transformed objective
used during optimization. Lower is better.}
\label{tab:g4satbench-augmentation-family-difficulty}
\resizebox{\textwidth}{!}{%
\begin{tabular}{lrrrrrrrrrrrrrrrrrrrrr}
\toprule
& \multicolumn{7}{c}{Easy Datasets}
& \multicolumn{7}{c}{Medium Datasets}
& \multicolumn{7}{c}{Hard Datasets} \\
\cmidrule(lr){2-8}\cmidrule(lr){9-15}\cmidrule(lr){16-22}
Method
& SR & 3-SAT & CA & PS & $k$-Clique & $k$-Domset & $k$-Vercov
& SR & 3-SAT & CA & PS & $k$-Clique & $k$-Domset & $k$-Vercov
& SR & 3-SAT & CA & PS & $k$-Clique & $k$-Domset & $k$-Vercov \\
\midrule
Sigmoid GD / Baseline
& 1.12 & 1.19 & 3.37 & 1.05 & 0.69 & 0.95 & 1.34
& 3.26 & 4.55 & 11.41 & 10.51 & 1.19 & 1.15 & 1.81
& 10.24 & 9.14 & 20.40 & 15.00 & 1.18 & 1.49 & 2.07 \\
Sigmoid GD / AU
& 1.30 & 1.26 & 3.58 & 1.33 & 0.69 & 1.49 & 1.90
& 11.47 & 16.23 & 22.17 & 23.25 & 1.19 & 3.33 & 5.12
& 74.12 & 56.17 & 99.25 & 60.27 & 1.36 & 6.81 & 9.91 \\
Sigmoid GD / CR
& 1.19 & 1.36 & 3.69 & 1.12 & 1.75 & 1.23 & 1.84
& 3.29 & 4.80 & 11.73 & 10.76 & 3.90 & 1.92 & 4.07
& 10.34 & 9.60 & 21.12 & 16.07 & 4.71 & 2.62 & 5.81 \\
Sigmoid GD / SA
& 1.15 & 1.19 & 3.40 & 1.08 & 0.69 & 0.88 & 1.45
& 3.15 & 4.91 & 11.19 & 10.37 & 1.12 & 1.29 & 2.06
& 10.20 & 9.75 & 21.17 & 16.46 & 1.60 & 1.70 & 2.13 \\
\midrule
Projected GD / Baseline
& 1.04 & 1.36 & 3.57 & 1.25 & 5.10 & 1.07 & 1.39
& 3.46 & 5.04 & 11.68 & 10.89 & 28.82 & 1.71 & 1.79
& 10.93 & 9.89 & 21.39 & 16.11 & 53.18 & 2.07 & 8.75 \\
Projected GD / AU
& 1.35 & 1.41 & 3.47 & 1.18 & 4.23 & 1.84 & 2.53
& 12.46 & 17.96 & 23.37 & 24.66 & 21.54 & 4.30 & 6.90
& 79.18 & 60.62 & 104.23 & 64.32 & 34.64 & 7.52 & 11.72 \\
Projected GD / CR
& 1.18 & 1.32 & 3.74 & 1.11 & 1.98 & 1.32 & 2.13
& 3.54 & 4.89 & 12.03 & 10.77 & 4.32 & 2.14 & 5.89
& 11.35 & 10.10 & 21.69 & 16.89 & 4.75 & 2.64 & 10.12 \\
Projected GD / SA
& 1.25 & 1.29 & 3.57 & 1.18 & 5.06 & 1.11 & 1.36
& 3.64 & 5.18 & 11.59 & 10.84 & 29.88 & 1.75 & 1.71
& 11.00 & 10.29 & 21.96 & 17.21 & 60.97 & 2.11 & 20.40 \\
\bottomrule
\end{tabular}%
}
\end{table*}

\subsection{Exact unsatisfiability probability versus expected violated clauses} \label{sec:exactunsat}

We next compare the multilinear extension in Eq.~\eqref{eq:inst-loss} against
the true product-measure unsatisfiability probability on a separate
exact-evaluable benchmark. For clause-unsat events $A_1,\dots,A_m$, the exact
objective is
\[
P_{\mathrm{unsat}}(\bp)=\Pr_{\bx\sim\bp}\!\Bigl[\bigcup_{a=1}^m A_a\Bigr],
\]
which we compute exactly by the full inclusion-exclusion expansion over all
nonempty clause subsets. The surrogate is
\[
E[\#\mathrm{unsat}](\bp)=\sum_{a=1}^m \Pr_{\bx\sim\bp}[A_a]
=\mathcal{L}_T(\bp),
\]
the expected number of violated clauses already used above.

\noindent\textbf{Protocol.}
Because exact inclusion-exclusion is exponential in the number of clauses, we
construct a dedicated small benchmark with $420$ formulas: the same seven
G4SATBench families, the same three difficulty levels, and $20$ newly sampled
instances per family/difficulty cell, with rejection sampling to keep the exact
representation tractable. Every run uses the same Bernoulli product
distribution with logits $z\in\mathbb{R}^n$ and marginals $p_i=\sigma(z_i)$.
We compare two objectives, $P_{\mathrm{unsat}}$ and $E[\#\mathrm{unsat}]$,
each optimized with either vanilla GD or Adam. All runs start from $z=0$, use
learning rate $0.1$, run for $20{,}000$ deterministic full-batch steps in
double precision, and use exact analytic gradients. For
$P_{\mathrm{unsat}}$ we evaluate the complete inclusion-exclusion formula, with
no truncation, no Monte Carlo estimation, and no SAT-solver shortcut. After
optimization, we also form a discrete assignment by rounding each marginal with
the rule $p_i\ge 0.5 \mapsto 1$ and $p_i<0.5 \mapsto 0$, and report the
fraction of instances whose rounded assignment satisfies the original CNF.

\noindent\textbf{Results.}
Across all $420$ formulas, optimizing $P_{\mathrm{unsat}}$ gives higher rounded
satisfaction rates than optimizing $E[\#\mathrm{unsat}]$ under both
optimizers: $301/420=0.717$ for GD and $306/420=0.729$ for Adam, versus
$273/420=0.650$ for GD and $255/420=0.607$ for Adam when optimizing
$E[\#\mathrm{unsat}]$. Table~\ref{tab:exact-vs-expected-unsat} reports the
family-level means. The largest gap appears on the graph-derived families
\texttt{k-clique} and \texttt{k-domset}, where directly optimizing
$P_{\mathrm{unsat}}$ substantially lowers the true unsat probability and
improves the rounded satisfaction rate. By contrast, the two objectives are
nearly identical on \texttt{3-sat} and \texttt{k-vercov}. Adam further widens
the advantage of the exact objective on the rounded metric.

\begin{table*}[t]
\centering
\small
\setlength{\tabcolsep}{6pt}
\renewcommand{\arraystretch}{1.08}
\caption{Family-level comparison between optimizing the exact unsat probability
$P_{\mathrm{unsat}}$ and optimizing the expected number of violated clauses
$E[\#\mathrm{unsat}]$ on the $420$ exact-evaluable formulas. Each entry is the
mean over the $60$ formulas from the corresponding family. In both panels,
lower is better for $P_{\mathrm{unsat}}$ and $E[\#\mathrm{unsat}]$, while higher
is better for the rounded satisfaction rate.}
\label{tab:exact-vs-expected-unsat}
\begin{tabular*}{\textwidth}{@{\extracolsep{\fill}}lcccccc@{}}
\toprule
\multicolumn{7}{c}{\textbf{Panel A: Optimize $P_{\mathrm{unsat}}$}} \\
\midrule
& \multicolumn{3}{c}{GD} & \multicolumn{3}{c}{Adam} \\
\cmidrule(lr){2-4}\cmidrule(lr){5-7}
Family & $P_{\mathrm{unsat}}$ & $E[\#\mathrm{unsat}]$ & Rounded sat. & $P_{\mathrm{unsat}}$ & $E[\#\mathrm{unsat}]$ & Rounded sat. \\
\midrule
3-SAT & 0.035 & 0.059 & 0.967 & 0.033 & 0.056 & 0.967 \\
CA & 0.044 & 0.044 & 0.917 & 0.033 & 0.033 & 0.933 \\
$k$-Clique & 0.004 & 0.005 & 1.000 & 0.000 & 0.000 & 1.000 \\
$k$-Domset & 0.483 & 1.905 & 0.517 & 0.417 & 1.754 & 0.583 \\
$k$-Vercov & 0.884 & 3.897 & 0.117 & 0.883 & 3.896 & 0.117 \\
PS & 0.002 & 0.002 & 1.000 & 0.000 & 0.000 & 1.000 \\
SR & 0.501 & 1.554 & 0.500 & 0.500 & 1.552 & 0.500 \\
\bottomrule
\end{tabular*}

\vspace{1.2ex}

\begin{tabular*}{\textwidth}{@{\extracolsep{\fill}}lcccccc@{}}
\toprule
\multicolumn{7}{c}{\textbf{Panel B: Optimize $E[\#\mathrm{unsat}]$}} \\
\midrule
& \multicolumn{3}{c}{GD} & \multicolumn{3}{c}{Adam} \\
\cmidrule(lr){2-4}\cmidrule(lr){5-7}
Family & $P_{\mathrm{unsat}}$ & $E[\#\mathrm{unsat}]$ & Rounded sat. & $P_{\mathrm{unsat}}$ & $E[\#\mathrm{unsat}]$ & Rounded sat. \\
\midrule
3-SAT & 0.035 & 0.035 & 0.967 & 0.033 & 0.033 & 0.967 \\
CA & 0.044 & 0.044 & 0.917 & 0.050 & 0.050 & 0.900 \\
$k$-Clique & 0.127 & 0.128 & 0.750 & 0.242 & 0.242 & 0.517 \\
$k$-Domset & 0.684 & 0.784 & 0.317 & 0.683 & 0.781 & 0.317 \\
$k$-Vercov & 0.884 & 1.020 & 0.117 & 0.883 & 1.017 & 0.117 \\
PS & 0.001 & 0.002 & 1.000 & 0.017 & 0.017 & 0.983 \\
SR & 0.517 & 0.519 & 0.483 & 0.550 & 0.567 & 0.450 \\
\bottomrule
\end{tabular*}
\end{table*}

\subsection{Benefits of using augmentations for neural baselines}
\label{sec:experiments-neural-appendix}

In this section, we report the influence of using augmentation in the setting of neural architectures. In particular, we take a look at the two following scenarios: (i) using augmentations to improve performance at inference time and (ii) using augmentations as a method for generating artificial data samples to improve training performance. To ensure the robustness of our observations, we look at two different GNN architectures: a lightweight $\text{GNN}_\texttt{Base}$ consisting of several GINE layers and a $\text{GNN}_\texttt{WalkSAT}$ that is inspired by the WalkSAT algorithm and improves the current solution iteratively. See Appendix~\ref{sec:architecture_details} for detailed architecture descriptions. All model training here is executed using the multilinear loss extension from Eq.~\eqref{eq:inst-loss} and a learning rate that decreases from $10^{-3}$ to $10^{-5}$ during training. All experiments in this subsection were executed on a single Nvidia A100/H100 GPU.

\noindent\textbf{Inference-time augmentations.} For evaluation of the inference methods, we first train both of the models for each dataset using the SSL approach. We use 1000 instances in our training set and 100 instances in our test set. The gist of our neural methods is as follows: (i) \texttt{Restarts} uses a random initial assignment from $\{0, 1\}^N$ where $N$ is the number of variables and (ii) \texttt{Aug} uses random initial assignments plus the structural perturbation of the graph obtained using the selected augmentation. We report the results on both label-preserving augmentations (see Appendix~\ref{sec:label_preserving_augmentations} for augmentation definitions) or non-label-preserving (denoted as $\text{Aug}_\texttt{RN}$), in which case the original formula is extended via adding 10\% of the random existing literals to random existing clauses. We further report the results on WalkSAT as the baseline.

In Table~\ref{tab:training_time_augmentations} we report the empirical results of each method on \textit{easy} and \textit{medium} datasets from G4SATBench. Note: the results are reported after the discretization procedure. The number of restarts $\tau$ corresponds to the number of additional executions performed on top of the inference on the original data. Augmentations generally improve on the \texttt{Restarts} baseline across the tested datasets. The best-performing augmentation is $\text{Aug}_\texttt{SA}$, having the average rank of 2.00. The best performing label-preserving augmentation (excluding \texttt{RN}) per dataset ranks 1.25 on average. Pure restarts come with the average rank of 4.43. Appendix~\ref{sec:extended_empirical_results} provides results on additional augmentations and a further breakdown of the results per restart count.

\noindent\textbf{Training-time augmentations.} When training the network on a problem with scarce data, augmentations can provide a way to generate artificial samples. In this experiment, we take a look at the effectiveness of this method on the \texttt{3-sat} and the extremely symmetric \texttt{cnfxorcard} dataset. To do so, we generate 3 sets of size 100, 200, and 400 containing only formulas from the original distribution, and compare them to 2 sets of size 200, and 400, where only half of the formulas come from the original distribution, and the other half is augmented from the first. We evaluate the performance of $\text{GNN}_\texttt{WalkSAT}$ trained on these datasets on a test set of 100 instances. Note: the results in this section are based on rounding the literal predictions to the nearest integer instead of using the discretization procedure. As can be seen in Figure~\ref{fig:main-aug-training}, using the augmented formulas on \texttt{3-sat} allows to practically close the gap to their original counterparts. Notably, on \texttt{cnfxorcard} usage of $\texttt{AU\textsuperscript{+}}$ allows the model to break symmetry and clearly outperform both the dataset of original formulas and the $\texttt{RN}$-augmented version.

\begin{table*}[t]
\centering
\scriptsize
\setlength{\tabcolsep}{2pt}
\caption{Average number of UNSAT clauses ($\downarrow$) depending on the number of additional executions $\tau$. The numbers are reported on a 100-instance test set after the discretization procedure.}
\label{tab:training_time_augmentations}
\resizebox{\textwidth}{!}{%
\begin{tabular}{lrrrrrrrrrrrrrr}
\toprule
& \multicolumn{7}{c}{Easy Datasets}
& \multicolumn{7}{c}{Medium Datasets} \\
\cmidrule(lr){2-8}\cmidrule(lr){9-15}
Method
& SR & 3-SAT & CA & PS & $k$-Clique & $k$-Domset & $k$-Vercov
& SR & 3-SAT & CA & PS & $k$-Clique & $k$-Domset & $k$-Vercov \\
\midrule
$\textbf{WalkSAT}$ ($\tau = 128$)
& $0.50$ & $0.60$ & $1.80$ & $0.80$ & $0.51$ & $0.53$ & $0.60$
& $0.53$ & $0.59$ & $9.07$ & $4.96$ & $0.51$ & $0.60$ & $0.74$ \\
\midrule
\multicolumn{15}{l}{$\textbf{GNN}_{\textbf{WalkSAT}}$} \\
$\texttt{Restarts}$ ($\tau = 128$)
& $0.57$ & $0.78$ & $2.10$ & $\mathbf{0.84}$ & $\mathbf{0.51}$ & $\mathbf{0.53}$ & $0.61$
& $1.15$ & $1.13$ & $8.78$ & $5.06$ & $0.55$ & $0.61$ & $0.84$ \\
$\text{Aug}_{\texttt{AU\textsuperscript{+}}}$ ($\tau = 128$)
& $0.55$ & $0.67$ & $1.94$ & $0.85$ & $\mathbf{0.51}$ & $\mathbf{0.53}$ & $0.61$
& $\mathbf{0.84}$ & $0.86$ & $8.06$ & $4.53$ & $0.69$ & $0.62$ & $0.95$ \\
$\text{Aug}_{\texttt{CR}}$ ($\tau = 128$)
& $0.55$ & $\mathbf{0.65}$ & $\mathbf{1.86}$ & $0.88$ & $0.60$ & $\mathbf{0.53}$ & $0.65$
& $0.97$ & $\mathbf{0.76}$ & $\mathbf{7.92}$ & $4.83$ & $0.70$ & $0.61$ & $0.92$ \\
$\text{Aug}_{\texttt{SA}}$ ($\tau = 128$)
& $0.55$ & $\mathbf{0.65}$ & $1.93$ & $0.87$ & $\mathbf{0.51}$ & $\mathbf{0.53}$ & $\mathbf{0.60}$
& $0.93$ & $0.82$ & $7.98$ & $4.63$ & $\mathbf{0.52}$ & $\mathbf{0.60}$ & $\mathbf{0.77}$ \\
$\text{Aug}_{\texttt{RN}}$ ($\tau = 128$)
& $\mathbf{0.54}$ & $\mathbf{0.65}$ & $1.91$ & $0.85$ & $\mathbf{0.51}$ & $\mathbf{0.53}$ & $\mathbf{0.60}$
& $0.98$ & $0.93$ & $8.13$ & $\mathbf{4.52}$ & $\mathbf{0.52}$ & $\mathbf{0.60}$ & $0.80$ \\
\midrule
\multicolumn{15}{l}{$\textbf{GNN}_{\textbf{Base}}$} \\
$\texttt{Restarts}$ ($\tau = 128$)
& $0.85$ & $0.90$ & $2.13$ & $1.09$ & $0.52$ & $0.67$ & $\mathbf{0.84}$
& $4.55$ & $4.43$ & $12.02$ & $8.00$ & $0.54$ & $0.93$ & $1.44$ \\
$\text{Aug}_{\texttt{AU\textsuperscript{+}}}$ ($\tau = 128$)
& $0.82$ & $0.79$ & $1.98$ & $1.10$ & $0.90$ & $0.64$ & $1.69$
& $\mathbf{4.38}$ & $4.61$ & $11.24$ & $\mathbf{7.00}$ & $1.22$ & $1.01$ & $1.21$ \\
$\text{Aug}_{\texttt{CR}}$ ($\tau = 128$)
& $\mathbf{0.77}$ & $0.84$ & $\mathbf{1.97}$ & $1.06$ & $1.01$ & $0.96$ & $1.84$
& $4.55$ & $4.08$ & $11.25$ & $7.18$ & $1.26$ & $1.65$ & $1.41$ \\
$\text{Aug}_{\texttt{SA}}$ ($\tau = 128$)
& $0.81$ & $\mathbf{0.77}$ & $1.98$ & $\mathbf{1.02}$ & $\mathbf{0.51}$ & $\mathbf{0.61}$ & $0.98$
& $4.46$ & $4.08$ & $\mathbf{11.23}$ & $7.24$ & $0.58$ & $\mathbf{0.70}$ & $1.01$ \\
$\text{Aug}_{\texttt{RN}}$ ($\tau = 128$)
& $0.80$ & $0.79$ & $2.01$ & $1.06$ & $0.62$ & $0.68$ & $1.52$
& $4.45$ & $\mathbf{4.03}$ & $11.31$ & $7.36$ & $\mathbf{0.53}$ & $0.92$ & $\mathbf{0.97}$ \\
\bottomrule
\end{tabular}%
}
\end{table*}

\subsection{FourierSAT comparison on the mixed G4SATBench split}

We finally compare the logit-space multilinear objective against a
FourierSAT-style continuous SAT baseline \citep{kyrillidis2020fouriersat} on a
larger mixed split of G4SATBench. This experiment uses $2{,}100$ DIMACS CNF
instances: the same seven families, three difficulty levels
(\emph{easy}, \emph{medium}, and \emph{hard}), and $100$ formulas per
family/difficulty cell. Each cell contains both satisfiable and unsatisfiable
instances. All methods are evaluated on the original CNF clause lists, with no
augmentation clauses or SAT preprocessing beyond tautology removal.

\noindent\textbf{Protocol.}
For the GNN rows, we optimize the network parameters through their output marginals to minimize \(\mathcal{L}_T\). We report the final objective values on the instances being optimized.
The GD row is the deterministic multilinear baseline from
Eq.~\eqref{eq:inst-loss}: it optimizes logits $z\in\mathbb{R}^n$ with
$p_i=\sigma(z_i)$, starts from $z=0$, and runs exact full-batch GD with
learning rate $0.1$ for $20{,}000$ steps in double precision. FourierSAT
optimizes continuous variables $x\in[-1,1]^n$, where $x_i=-1$ means Boolean
true and $x_i=+1$ means Boolean false. It optimizes the clausewise FourierSAT
objective with one SciPy SLSQP call, analytic gradients, box constraints
$[-1,1]^n$, and tolerance $10^{-12}$. By
Proposition~\ref{prop:fourier-shift}, under the
change of variables $p_i=(1-x_i)/2$ this objective is an affine transform of
the clause-failure probability, so for comparison to GD we report all
FourierSAT variants using the same expected number of unsatisfied clauses
\(\mathcal{L}_T(p)\) from Eq.~\eqref{eq:inst-loss}. The \emph{FourierSAT} row uses the deterministic zero
initialization $x=0$, matching $p_i=0.5$, length-weighted clauses, and a
maximum of $100$ SLSQP iterations. The \emph{FourierSAT (Random Init)}
row uses one deterministic per-instance draw from $\mathrm{Uniform}[-1,1]^n$
with global seed $0$, again with length-weighted clauses and maximum $100$
iterations. The \emph{FourierSAT (Unweighted)} row uses the same symmetric zero
initialization as FourierSAT, but optimizes uniform clause weights for up to
$1000$ SLSQP iterations.

\noindent\textbf{Results.}
The figure reports mean final expected
unsatisfied clauses grouped by difficulty and family. Lower is better. Among the direct-optimization
baselines, GD performs best in most cells, especially on medium and hard instances, while
optimizing FourierSAT with uniform clause weights improves the reported
unweighted objective relative to the length-weighted FourierSAT baseline on
most family/difficulty cells, with the largest gains on graph-derived families.

\section{Architecture details.}
\label{sec:architecture_details}

\noindent\textbf{Base GNN.} To explore the influence of augmentations, we first introduce a simple shallow network with GINE layers, SiLU activations, and LayerNorm, which is intended to serve as the baseline. We use 32 randomized $\{0, 1\}^N$ assignments concatenated with positional encodings obtained with Random Walk as the input features to the model and set the hidden dimension to 128. To add robustness, the features are perturbed by small $\mathcal{N}(0, 10^{-4})$ Gaussian noise. In order to convert the logits to soft probabilities, the model uses sigmoid.

\noindent\textbf{WalkSAT GNN.} Inspired by the structure of the WalkSAT algorithm, we design a custom neural architecture that iteratively improves the solution using $T = 5$ differentiable local-search iterations ran over parallel soft assignments. Similar to $\text{GNN}_\texttt{Base}$, the input features to the model are the 32 randomized assignments sampled uniformly from $\{0, 1\}^N$ and the positional Random Walk encodings. The hidden dimension is set to 128. Each iteration consists of three stages:

\begin{enumerate}
    \item \textbf{Exploration block.} To escape local minima, the network generates 10 assignments out of each input assignment with random $25\%$ of the variables flipped. The 32 best-scoring candidates according to the self-supervised loss are chosen to pass forward together with the 32 input assignments.
    \item \textbf{Parallel operation blocks.} In order to improve the solution from iteration to iteration, we let the assignment pass through 5 parallel learnable operation blocks. Each operation is controlled with a data-dependent per-variable parameter $\lambda$ chosen by the network. The 5 operations are as follows: (i) $\texttt{NOT}(x, \lambda) := \lambda(1 - x) + (1 - \lambda)x$; (ii) $\texttt{SET}_0(x, \lambda) := \lambda \cdot 0 + (1 - \lambda)x$; (iii) $\texttt{SET}_1(x, \lambda) := \lambda \cdot 1 + (1 - \lambda)x$; (iv) $\texttt{RESET}(x, \lambda) := \lambda \cdot 0.5 + (1 - \lambda)x$; (v) $\texttt{NOOP}(x, \lambda) := x$. The union of the resulting assignments is passed to the next block.
    \item \textbf{Decider block.} To prevent the number of assignments exploding, this stage reduces the candidates back to 32 assignments through a learned convolution block.
\end{enumerate}

$\text{GNN}_\texttt{WalkSAT}$ uses a mix of GINE and linear layers, SiLU activations and LayerNorm. Similar to $\text{GNN}_\texttt{Base}$, this model uses sigmoid to obtain the soft probabilities from logits. To ensure robustness the input to each iteration is perturbed by $\mathcal{N}(0, 10^{-4})$ Gaussian noise.

\section{Architecture ablations}
\label{sec:architecture-ablations}

\begin{table*}[h!]
\centering
\caption{Effect of model scale. We compare $\text{GNN}_\texttt{Base}$ with two configurations of $\text{GNN}_\texttt{WalkSAT}$. Here, $K$ denotes the number of iterative steps and $H$ is the GNN width. The $K = 2, H = 32$ and $K = 5, H = 128$ variants contain approximately 120,000 and 3 million parameters, respectively. Within the $\text{GNN}_\texttt{WalkSAT}$ architecture, the larger configuration leads to consistent improvements across the different family-difficulty combinations.}
\label{tab:ablation_scale}
\resizebox{\textwidth}{!}{
\begin{tabular}{lccccccc}
\toprule
Method & \texttt{SR} & \texttt{3-SAT} & \texttt{CA} & \texttt{PS} & \texttt{K-Clique} & \texttt{K-Domset} & \texttt{K-Vercov} \\
\midrule
\multicolumn{8}{l}{\texttt{Easy}} \\
\midrule
$\textbf{GNN}_{\textbf{Base}}$ & 3.65 & 2.91 & 5.11 & 4.41 & 2.13 & 3.04 & 3.69 \\
$\textbf{GNN}_{\textbf{WalkSAT}}$ ($K{=}2, H{=}32$) & 0.89 & 1.13 & 2.53 & 1.38 & 0.62 & 0.65 & 0.75 \\
$\textbf{GNN}_{\textbf{WalkSAT}}$ ($K{=}5, H{=}128$) & 0.70 & 0.75 & 2.53 & 1.14 & 0.58 & 0.57 & 0.73 \\
\midrule
\multicolumn{8}{l}{\texttt{Medium}} \\
\midrule
$\textbf{GNN}_{\textbf{Base}}$ & 15.95 & 15.75 & 30.72 & 22.65 & 2.50 & 5.59 & 7.35 \\
$\textbf{GNN}_{\textbf{WalkSAT}}$ ($K{=}2, H{=}32$) & 2.23 & 2.42 & 11.97 & 6.29 & 0.88 & 0.90 & 0.98 \\
$\textbf{GNN}_{\textbf{WalkSAT}}$ ($K{=}5, H{=}128$) & 1.43 & 1.49 & 11.31 & 5.46 & 0.73 & 0.64 & 0.95 \\
\midrule
\multicolumn{8}{l}{\texttt{Hard}} \\
\midrule
$\textbf{GNN}_{\textbf{Base}}$ & 44.26 & 33.09 & 77.03 & 49.58 & 2.93 & 7.06 & 10.86 \\
$\textbf{GNN}_{\textbf{WalkSAT}}$ ($K{=}2, H{=}32$) & 4.54 & 5.21 & 24.21 & 14.54 & 1.22 & 1.22 & 2.59 \\
$\textbf{GNN}_{\textbf{WalkSAT}}$ ($K{=}5, H{=}128$) & 3.01 & 2.61 & 21.82 & 10.65 & 1.07 & 0.77 & 1.23 \\
\bottomrule
\end{tabular}
}
\end{table*}

\begin{table*}[h!]
\centering
\caption{Effect of randomized components. At fixed model scale ($K = 2, H = 32$), we remove both the exploration block and the Gaussian perturbations described in Appendix F. The randomized components improve performance in nearly all tested family-difficulty combinations.}
\label{tab:ablation_rand}
\resizebox{\textwidth}{!}{
\begin{tabular}{lccccccc}
\toprule
Method & \texttt{SR} & \texttt{3-SAT} & \texttt{CA} & \texttt{PS} & \texttt{K-Clique} & \texttt{K-Domset} & \texttt{K-Vercov} \\
\midrule
\multicolumn{8}{l}{\texttt{Easy}} \\
\midrule
$\textbf{GNN}_{\textbf{WalkSAT}}$ ($K{=}2, H{=}32$) & 0.89 & 1.13 & 2.53 & 1.38 & 0.62 & 0.65 & 0.75 \\
$\textbf{GNN}_{\textbf{WalkSAT}}$ ($K{=}2, H{=}32$, norand) & 1.43 & 1.28 & 3.12 & 1.57 & 0.73 & 0.70 & 0.82 \\
\midrule
\multicolumn{8}{l}{\texttt{Medium}} \\
\midrule
$\textbf{GNN}_{\textbf{WalkSAT}}$ ($K{=}2, H{=}32$) & 2.23 & 2.42 & 11.97 & 6.29 & 0.88 & 0.90 & 0.98 \\
$\textbf{GNN}_{\textbf{WalkSAT}}$ ($K{=}2, H{=}32$, norand) & 2.88 & 3.49 & 12.07 & 7.27 & 1.15 & 1.13 & 1.61 \\
\midrule
\multicolumn{8}{l}{\texttt{Hard}} \\
\midrule
$\textbf{GNN}_{\textbf{WalkSAT}}$ ($K{=}2, H{=}32$) & 4.54 & 5.21 & 24.21 & 14.54 & 1.22 & 1.22 & 2.59 \\
$\textbf{GNN}_{\textbf{WalkSAT}}$ ($K{=}2, H{=}32$, norand) & 5.96 & 5.98 & 24.41 & 16.19 & 1.30 & 1.48 & 2.18 \\
\bottomrule
\end{tabular}
}
\end{table*}

\clearpage

\section{Runtime measurements}
\label{sec:runtime-measurements}

\begin{table*}[h!]
\centering
\caption{To measure the processing time, we ran our inference pipeline on 10 instances of the 3-SAT medium dataset. The table below contains a breakdown of the total time required for transformation, training (1000 steps) and inference time on both $\text{GNN}_\texttt{Base}$ and $\text{GNN}_\texttt{WalkSAT}$, as well as for GD optimization (10000 steps).}
\label{tab:processing_time}
\resizebox{\textwidth}{!}{
\begin{tabular}{lcccccc}
\toprule
Transformation & t(Transformation) & t($\textbf{GNN}_{\textbf{Base}}$ train.) & t($\textbf{GNN}_{\textbf{WalkSAT}}$ train.) & t($\textbf{GNN}_{\textbf{Base}}$ inf.) & t($\textbf{GNN}_{\textbf{WalkSAT}}$ inf.) & t(GD) \\
\midrule
--- & --- & 13.37s & 334.35s & 0.03s & 1.38s & 91.70s \\
\texttt{AU}$^{+}$ & 0.23s & 13.70s & 340.51s & 0.03s & 1.04s & 95.22s \\
\texttt{AU} & 0.11s & 13.73s & 342.06s & 0.03s & 1.00s & 91.46s \\
\texttt{CR} & 0.25s & 13.69s & 338.49s & 0.03s & 1.01s & 92.79s \\
\texttt{VE} & 3.06s & 14.51s & 343.47s & 0.03s & 1.10s & 109.99s \\
\texttt{SA} & 0.13s & 14.09s & 339.87s & 0.03s & 1.05s & 91.45s \\
\texttt{RN} & 0.27s & 13.41s & 338.26s & 0.03s & 1.00s & 91.22s \\
\bottomrule
\end{tabular}
}
\end{table*}

\section{Extended empirical results}
\label{sec:extended_empirical_results}

This section reports the complete neural optimization and augmentation results. Table~\ref{tab:aug_training} reports the final objective values from neural optimization on individual datasets, and Tables~\ref{tab:aug_inference_3sat}--\ref{tab:aug_inference_sr} give a breakdown of inference results per dataset and number of additional executions $\tau \in \{1, 4, 32, 128\}$. \textit{Hard} problem instances are omitted for inference due to time constraints. We further report the final objective values from neural optimization on a mixed 2100-instance dataset with 100 instances per group: 3.50 for $\text{GNN}_{\texttt{WalkSAT}}$ and 20.32 for $\text{GNN}_{\texttt{Base}}$.

\begin{table*}[h!]
\centering
\caption{Final objective value from neural optimization per dataset and difficulty level.}
\label{tab:aug_training}
\begin{tabular}{llcc}
\toprule
Dataset & Level & $\textbf{GNN}_{\textbf{WalkSAT}}$ & $\textbf{GNN}_{\textbf{Base}}$ \\
\midrule
\texttt{3-SAT} & \texttt{Easy} & 0.75 & 2.91 \\
\texttt{3-SAT} & \texttt{Medium} & 1.49 & 15.75 \\
\texttt{3-SAT} & \texttt{Hard} & 2.61 & 33.09 \\
\midrule
\texttt{CA} & \texttt{Easy} & 2.53 & 5.11 \\
\texttt{CA} & \texttt{Medium} & 11.31 & 30.72 \\
\texttt{CA} & \texttt{Hard} & 21.82 & 77.03 \\
\midrule
\texttt{K-Clique} & \texttt{Easy} & 0.58 & 2.13 \\
\texttt{K-Clique} & \texttt{Medium} & 0.73 & 2.50 \\
\texttt{K-Clique} & \texttt{Hard} & 1.07 & 2.93 \\
\midrule
\texttt{K-Domset} & \texttt{Easy} & 0.57 & 3.04 \\
\texttt{K-Domset} & \texttt{Medium} & 0.64 & 5.59 \\
\texttt{K-Domset} & \texttt{Hard} & 0.77 & 7.06 \\
\midrule
\texttt{K-Vercov} & \texttt{Easy} & 0.73 & 3.69 \\
\texttt{K-Vercov} & \texttt{Medium} & 0.95 & 7.35 \\
\texttt{K-Vercov} & \texttt{Hard} & 1.23 & 10.86 \\
\midrule
\texttt{PS} & \texttt{Easy} & 1.14 & 4.41 \\
\texttt{PS} & \texttt{Medium} & 5.46 & 22.65 \\
\texttt{PS} & \texttt{Hard} & 10.65 & 49.58 \\
\midrule
\texttt{SR} & \texttt{Easy} & 0.70 & 3.65 \\
\texttt{SR} & \texttt{Medium} & 1.43 & 15.95 \\
\texttt{SR} & \texttt{Hard} & 3.01 & 44.26 \\
\bottomrule
\end{tabular}
\end{table*}

\clearpage
\null\vfill

\begin{table*}[h!]
\centering
\scriptsize
\setlength{\tabcolsep}{2pt}
\caption{Average number of UNSAT clauses ($\downarrow$) on 3-SAT. Superscripts report the standard deviation across the 100 test instances.}
\label{tab:aug_inference_3sat}
\resizebox{\textwidth}{!}{
\begin{tabular}{l||cccc||cccc}
\toprule
& \multicolumn{4}{c||}{Easy Dataset}
& \multicolumn{4}{c}{Medium Dataset} \\
\cmidrule(lr){2-5}\cmidrule(lr){6-9}
Method
& $\tau\!=\!1$ & $\tau\!=\!4$ & $\tau\!=\!32$ & $\tau\!=\!128$
& $\tau\!=\!1$ & $\tau\!=\!4$ & $\tau\!=\!32$ & $\tau\!=\!128$ \\
\midrule
\textbf{WalkSAT}
& $1.08^{\pm 0.90}$ & $0.64^{\pm 0.67}$ & $0.60^{\pm 0.67}$ & $0.60^{\pm 0.67}$
& $2.71^{\pm 2.16}$ & $1.55^{\pm 1.21}$ & $0.79^{\pm 0.80}$ & $0.59^{\pm 0.62}$ \\
\midrule
\multicolumn{9}{l}{$\textbf{GNN}_{\textbf{WalkSAT}}$} \\
$\texttt{Restarts}$
& $0.88^{\pm 0.76}$ & $0.83^{\pm 0.75}$ & $0.80^{\pm 0.72}$ & $0.78^{\pm 0.72}$
& $1.44^{\pm 1.02}$ & $1.37^{\pm 0.99}$ & $1.21^{\pm 0.88}$ & $1.13^{\pm 0.82}$ \\
$\text{Aug}_{\texttt{AU\textsuperscript{+}}}$
& $0.88^{\pm 0.77}$ & $0.80^{\pm 0.74}$ & $\mathbf{0.68}^{\pm 0.68}$ & $0.67^{\pm 0.68}$
& $1.46^{\pm 1.02}$ & $1.35^{\pm 1.07}$ & $1.12^{\pm 0.96}$ & $0.86^{\pm 0.82}$ \\
$\text{Aug}_{\texttt{AU}}$
& $0.87^{\pm 0.75}$ & $0.85^{\pm 0.72}$ & $0.75^{\pm 0.69}$ & $0.70^{\pm 0.69}$
& $1.47^{\pm 1.03}$ & $1.38^{\pm 1.01}$ & $1.17^{\pm 0.91}$ & $1.04^{\pm 0.85}$ \\
$\text{Aug}_{\texttt{CR}}$
& $\mathbf{0.82}^{\pm 0.73}$ & $0.77^{\pm 0.71}$ & $\mathbf{0.68}^{\pm 0.68}$ & $\mathbf{0.65}^{\pm 0.67}$
& $1.35^{\pm 0.98}$ & $1.20^{\pm 0.85}$ & $\mathbf{0.87}^{\pm 0.72}$ & $\mathbf{0.76}^{\pm 0.68}$ \\
$\text{Aug}_{\texttt{VE}}$
& $0.87^{\pm 0.72}$ & $\mathbf{0.76}^{\pm 0.67}$ & $\mathbf{0.68}^{\pm 0.66}$ & $\mathbf{0.65}^{\pm 0.67}$
& $1.49^{\pm 1.04}$ & $1.38^{\pm 1.01}$ & $1.09^{\pm 0.90}$ & $0.93^{\pm 0.79}$ \\
$\text{Aug}_{\texttt{SA}}$
& $0.86^{\pm 0.71}$ & $0.79^{\pm 0.70}$ & $0.69^{\pm 0.69}$ & $\mathbf{0.65}^{\pm 0.67}$
& $\mathbf{1.33}^{\pm 0.90}$ & $\mathbf{1.17}^{\pm 0.85}$ & $0.88^{\pm 0.70}$ & $0.82^{\pm 0.70}$ \\
$\text{Aug}_{\texttt{RN}}$
& $0.83^{\pm 0.73}$ & $0.77^{\pm 0.74}$ & $0.69^{\pm 0.69}$ & $\mathbf{0.65}^{\pm 0.69}$
& $1.73^{\pm 1.19}$ & $1.59^{\pm 1.09}$ & $1.19^{\pm 0.91}$ & $0.93^{\pm 0.74}$ \\
\midrule
\multicolumn{9}{l}{$\textbf{GNN}_{\textbf{Base}}$} \\
$\texttt{Restarts}$
& $1.66^{\pm 1.08}$ & $1.31^{\pm 0.90}$ & $1.03^{\pm 0.78}$ & $0.90^{\pm 0.75}$
& $6.70^{\pm 3.24}$ & $6.08^{\pm 3.08}$ & $4.98^{\pm 2.69}$ & $4.43^{\pm 2.57}$ \\
$\text{Aug}_{\texttt{AU\textsuperscript{+}}}$
& $1.74^{\pm 1.09}$ & $1.40^{\pm 1.01}$ & $0.98^{\pm 0.77}$ & $0.79^{\pm 0.74}$
& $7.12^{\pm 3.58}$ & $6.57^{\pm 3.52}$ & $5.52^{\pm 3.32}$ & $4.61^{\pm 2.99}$ \\
$\text{Aug}_{\texttt{AU}}$
& $1.77^{\pm 1.21}$ & $1.33^{\pm 1.04}$ & $0.99^{\pm 0.78}$ & $0.88^{\pm 0.77}$
& $6.69^{\pm 3.34}$ & $6.01^{\pm 3.05}$ & $4.91^{\pm 2.72}$ & $4.18^{\pm 2.34}$ \\
$\text{Aug}_{\texttt{CR}}$
& $1.67^{\pm 1.08}$ & $\mathbf{1.30}^{\pm 0.90}$ & $\mathbf{0.94}^{\pm 0.75}$ & $0.84^{\pm 0.71}$
& $\mathbf{6.67}^{\pm 3.42}$ & $6.08^{\pm 3.15}$ & $\mathbf{4.66}^{\pm 2.67}$ & $4.08^{\pm 2.60}$ \\
$\text{Aug}_{\texttt{VE}}$
& $1.76^{\pm 1.16}$ & $1.38^{\pm 1.06}$ & $0.97^{\pm 0.80}$ & $\mathbf{0.76}^{\pm 0.71}$
& $7.06^{\pm 3.52}$ & $6.81^{\pm 3.54}$ & $5.83^{\pm 3.40}$ & $5.13^{\pm 3.15}$ \\
$\text{Aug}_{\texttt{SA}}$
& $\mathbf{1.61}^{\pm 1.11}$ & $1.32^{\pm 0.92}$ & $0.95^{\pm 0.74}$ & $0.77^{\pm 0.71}$
& $6.97^{\pm 3.36}$ & $\mathbf{5.98}^{\pm 3.15}$ & $4.72^{\pm 2.63}$ & $4.08^{\pm 2.44}$ \\
$\text{Aug}_{\texttt{RN}}$
& $1.75^{\pm 1.15}$ & $1.36^{\pm 0.97}$ & $0.96^{\pm 0.76}$ & $0.79^{\pm 0.71}$
& $6.74^{\pm 3.35}$ & $6.05^{\pm 3.11}$ & $4.77^{\pm 2.76}$ & $\mathbf{4.03}^{\pm 2.46}$ \\
\bottomrule
\end{tabular}
}
\end{table*}

\begin{table*}[h!]
\centering
\scriptsize
\setlength{\tabcolsep}{2pt}
\caption{Average number of UNSAT clauses ($\downarrow$) on CA. Superscripts report the standard deviation across the 100 test instances.}
\label{tab:aug_inference_ca}
\resizebox{\textwidth}{!}{
\begin{tabular}{l||cccc||cccc}
\toprule
& \multicolumn{4}{c||}{Easy Dataset}
& \multicolumn{4}{c}{Medium Dataset} \\
\cmidrule(lr){2-5}\cmidrule(lr){6-9}
Method
& $\tau\!=\!1$ & $\tau\!=\!4$ & $\tau\!=\!32$ & $\tau\!=\!128$
& $\tau\!=\!1$ & $\tau\!=\!4$ & $\tau\!=\!32$ & $\tau\!=\!128$ \\
\midrule
\textbf{WalkSAT}
& $2.17^{\pm 2.74}$ & $1.90^{\pm 2.31}$ & $1.80^{\pm 2.16}$ & $1.80^{\pm 2.16}$
& $13.68^{\pm 16.62}$ & $11.88^{\pm 14.64}$ & $10.06^{\pm 12.13}$ & $9.07^{\pm 11.05}$ \\
\midrule
\multicolumn{9}{l}{$\textbf{GNN}_{\textbf{WalkSAT}}$} \\
$\texttt{Restarts}$
& $2.27^{\pm 2.47}$ & $2.21^{\pm 2.46}$ & $2.14^{\pm 2.40}$ & $2.10^{\pm 2.35}$
& $9.80^{\pm 10.20}$ & $9.53^{\pm 10.15}$ & $9.08^{\pm 9.96}$ & $8.78^{\pm 9.64}$ \\
$\text{Aug}_{\texttt{AU\textsuperscript{+}}}$
& $2.28^{\pm 2.49}$ & $2.14^{\pm 2.36}$ & $2.01^{\pm 2.30}$ & $1.94^{\pm 2.26}$
& $9.91^{\pm 10.31}$ & $9.43^{\pm 10.19}$ & $8.52^{\pm 9.62}$ & $8.06^{\pm 9.16}$ \\
$\text{Aug}_{\texttt{AU}}$
& $2.37^{\pm 2.53}$ & $2.18^{\pm 2.39}$ & $1.99^{\pm 2.32}$ & $1.96^{\pm 2.27}$
& $9.97^{\pm 10.28}$ & $9.60^{\pm 10.12}$ & $9.02^{\pm 9.93}$ & $8.53^{\pm 9.75}$ \\
$\text{Aug}_{\texttt{CR}}$
& $2.29^{\pm 2.52}$ & $\mathbf{2.06}^{\pm 2.36}$ & $\mathbf{1.92}^{\pm 2.27}$ & $\mathbf{1.86}^{\pm 2.20}$
& $9.70^{\pm 10.18}$ & $9.24^{\pm 9.87}$ & $\mathbf{8.24}^{\pm 9.21}$ & $\mathbf{7.92}^{\pm 8.95}$ \\
$\text{Aug}_{\texttt{VE}}$
& $2.37^{\pm 2.56}$ & $2.22^{\pm 2.47}$ & $2.01^{\pm 2.37}$ & $1.95^{\pm 2.32}$
& $10.21^{\pm 10.28}$ & $10.13^{\pm 10.30}$ & $9.97^{\pm 10.34}$ & $9.65^{\pm 10.27}$ \\
$\text{Aug}_{\texttt{SA}}$
& $2.29^{\pm 2.51}$ & $2.12^{\pm 2.38}$ & $1.96^{\pm 2.30}$ & $1.93^{\pm 2.26}$
& $\mathbf{9.58}^{\pm 10.08}$ & $\mathbf{9.05}^{\pm 9.87}$ & $8.26^{\pm 9.24}$ & $7.98^{\pm 9.03}$ \\
$\text{Aug}_{\texttt{RN}}$
& $\mathbf{2.22}^{\pm 2.47}$ & $2.12^{\pm 2.45}$ & $1.94^{\pm 2.25}$ & $1.91^{\pm 2.22}$
& $9.75^{\pm 10.13}$ & $9.28^{\pm 9.93}$ & $8.48^{\pm 9.41}$ & $8.13^{\pm 9.14}$ \\
\midrule
\multicolumn{9}{l}{$\textbf{GNN}_{\textbf{Base}}$} \\
$\texttt{Restarts}$
& $2.76^{\pm 2.82}$ & $2.54^{\pm 2.74}$ & $2.21^{\pm 2.53}$ & $2.13^{\pm 2.41}$
& $14.59^{\pm 12.66}$ & $13.76^{\pm 12.24}$ & $12.62^{\pm 11.79}$ & $12.02^{\pm 11.67}$ \\
$\text{Aug}_{\texttt{AU\textsuperscript{+}}}$
& $2.75^{\pm 2.85}$ & $2.46^{\pm 2.62}$ & $2.11^{\pm 2.40}$ & $1.98^{\pm 2.31}$
& $14.78^{\pm 12.63}$ & $13.75^{\pm 12.22}$ & $\mathbf{11.95}^{\pm 11.84}$ & $11.24^{\pm 11.60}$ \\
$\text{Aug}_{\texttt{AU}}$
& $2.77^{\pm 2.82}$ & $2.50^{\pm 2.74}$ & $2.17^{\pm 2.48}$ & $2.05^{\pm 2.32}$
& $15.50^{\pm 13.18}$ & $15.17^{\pm 13.34}$ & $14.63^{\pm 13.38}$ & $14.11^{\pm 13.48}$ \\
$\text{Aug}_{\texttt{CR}}$
& $2.77^{\pm 2.95}$ & $2.39^{\pm 2.71}$ & $\mathbf{2.04}^{\pm 2.38}$ & $\mathbf{1.97}^{\pm 2.30}$
& $14.88^{\pm 12.74}$ & $13.57^{\pm 12.46}$ & $12.16^{\pm 11.79}$ & $11.25^{\pm 11.38}$ \\
$\text{Aug}_{\texttt{VE}}$
& $2.84^{\pm 2.92}$ & $2.62^{\pm 2.83}$ & $2.08^{\pm 2.39}$ & $1.99^{\pm 2.31}$
& $15.70^{\pm 13.10}$ & $15.56^{\pm 13.16}$ & $15.05^{\pm 13.36}$ & $14.67^{\pm 13.20}$ \\
$\text{Aug}_{\texttt{SA}}$
& $2.77^{\pm 2.88}$ & $\mathbf{2.36}^{\pm 2.59}$ & $2.06^{\pm 2.39}$ & $1.98^{\pm 2.31}$
& $\mathbf{14.57}^{\pm 12.57}$ & $13.76^{\pm 12.52}$ & $12.05^{\pm 12.06}$ & $\mathbf{11.23}^{\pm 11.48}$ \\
$\text{Aug}_{\texttt{RN}}$
& $\mathbf{2.67}^{\pm 2.81}$ & $2.46^{\pm 2.63}$ & $2.11^{\pm 2.41}$ & $2.01^{\pm 2.30}$
& $14.58^{\pm 12.63}$ & $\mathbf{13.50}^{\pm 12.11}$ & $12.04^{\pm 11.80}$ & $11.31^{\pm 11.50}$ \\
\bottomrule
\end{tabular}
}
\end{table*}

\vfill\null
\clearpage
\null\vfill

\begin{table*}[h!]
\centering
\scriptsize
\setlength{\tabcolsep}{2pt}
\caption{Average number of UNSAT clauses ($\downarrow$) on K-Clique. Superscripts report the standard deviation across the 100 test instances.}
\label{tab:aug_inference_kclique}
\resizebox{\textwidth}{!}{
\begin{tabular}{l||cccc||cccc}
\toprule
& \multicolumn{4}{c||}{Easy Dataset}
& \multicolumn{4}{c}{Medium Dataset} \\
\cmidrule(lr){2-5}\cmidrule(lr){6-9}
Method
& $\tau\!=\!1$ & $\tau\!=\!4$ & $\tau\!=\!32$ & $\tau\!=\!128$
& $\tau\!=\!1$ & $\tau\!=\!4$ & $\tau\!=\!32$ & $\tau\!=\!128$ \\
\midrule
\textbf{WalkSAT}
& $0.59^{\pm 0.51}$ & $0.52^{\pm 0.52}$ & $0.51^{\pm 0.52}$ & $0.51^{\pm 0.52}$
& $0.66^{\pm 0.52}$ & $0.51^{\pm 0.52}$ & $0.51^{\pm 0.52}$ & $0.51^{\pm 0.52}$ \\
\midrule
\multicolumn{9}{l}{$\textbf{GNN}_{\textbf{WalkSAT}}$} \\
$\texttt{Restarts}$
& $\mathbf{0.59}^{\pm 0.51}$ & $\mathbf{0.55}^{\pm 0.52}$ & $0.53^{\pm 0.52}$ & $\mathbf{0.51}^{\pm 0.52}$
& $\mathbf{0.73}^{\pm 0.53}$ & $\mathbf{0.61}^{\pm 0.53}$ & $0.58^{\pm 0.54}$ & $0.55^{\pm 0.52}$ \\
$\text{Aug}_{\texttt{AU\textsuperscript{+}}}$
& $0.68^{\pm 0.55}$ & $0.62^{\pm 0.51}$ & $0.53^{\pm 0.52}$ & $\mathbf{0.51}^{\pm 0.52}$
& $0.81^{\pm 0.54}$ & $0.81^{\pm 0.54}$ & $0.75^{\pm 0.48}$ & $0.69^{\pm 0.49}$ \\
$\text{Aug}_{\texttt{AU}}$
& $0.64^{\pm 0.50}$ & $0.58^{\pm 0.52}$ & $\mathbf{0.51}^{\pm 0.52}$ & $\mathbf{0.51}^{\pm 0.52}$
& $0.79^{\pm 0.54}$ & $0.77^{\pm 0.55}$ & $0.61^{\pm 0.53}$ & $0.54^{\pm 0.52}$ \\
$\text{Aug}_{\texttt{CR}}$
& $0.72^{\pm 0.53}$ & $0.70^{\pm 0.52}$ & $0.64^{\pm 0.54}$ & $0.60^{\pm 0.53}$
& $0.76^{\pm 0.53}$ & $0.76^{\pm 0.53}$ & $0.76^{\pm 0.53}$ & $0.70^{\pm 0.52}$ \\
$\text{Aug}_{\texttt{VE}}$
& $0.71^{\pm 0.56}$ & $0.71^{\pm 0.56}$ & $0.69^{\pm 0.56}$ & $0.66^{\pm 0.52}$
& $0.83^{\pm 0.57}$ & $0.83^{\pm 0.57}$ & $0.82^{\pm 0.58}$ & $0.77^{\pm 0.57}$ \\
$\text{Aug}_{\texttt{SA}}$
& $0.66^{\pm 0.55}$ & $0.57^{\pm 0.52}$ & $0.52^{\pm 0.52}$ & $\mathbf{0.51}^{\pm 0.52}$
& $0.77^{\pm 0.53}$ & $0.67^{\pm 0.53}$ & $\mathbf{0.54}^{\pm 0.52}$ & $\mathbf{0.52}^{\pm 0.52}$ \\
$\text{Aug}_{\texttt{RN}}$
& $0.63^{\pm 0.51}$ & $0.58^{\pm 0.52}$ & $\mathbf{0.51}^{\pm 0.52}$ & $\mathbf{0.51}^{\pm 0.52}$
& $0.79^{\pm 0.48}$ & $0.73^{\pm 0.49}$ & $0.58^{\pm 0.54}$ & $\mathbf{0.52}^{\pm 0.52}$ \\
\midrule
\multicolumn{9}{l}{$\textbf{GNN}_{\textbf{Base}}$} \\
$\texttt{Restarts}$
& $\mathbf{0.94}^{\pm 0.55}$ & $\mathbf{0.76}^{\pm 0.55}$ & $\mathbf{0.55}^{\pm 0.54}$ & $0.52^{\pm 0.52}$
& $1.18^{\pm 0.58}$ & $\mathbf{0.95}^{\pm 0.41}$ & $0.67^{\pm 0.49}$ & $0.54^{\pm 0.52}$ \\
$\text{Aug}_{\texttt{AU\textsuperscript{+}}}$
& $1.10^{\pm 0.54}$ & $1.02^{\pm 0.53}$ & $0.92^{\pm 0.54}$ & $0.90^{\pm 0.56}$
& $1.43^{\pm 0.64}$ & $1.42^{\pm 0.65}$ & $1.32^{\pm 0.57}$ & $1.22^{\pm 0.52}$ \\
$\text{Aug}_{\texttt{AU}}$
& $0.98^{\pm 0.49}$ & $0.92^{\pm 0.51}$ & $0.59^{\pm 0.55}$ & $0.54^{\pm 0.52}$
& $1.39^{\pm 0.63}$ & $1.27^{\pm 0.63}$ & $0.89^{\pm 0.53}$ & $0.68^{\pm 0.53}$ \\
$\text{Aug}_{\texttt{CR}}$
& $1.12^{\pm 0.57}$ & $1.11^{\pm 0.57}$ & $1.07^{\pm 0.54}$ & $1.01^{\pm 0.56}$
& $1.44^{\pm 0.64}$ & $1.43^{\pm 0.64}$ & $1.37^{\pm 0.56}$ & $1.26^{\pm 0.52}$ \\
$\text{Aug}_{\texttt{VE}}$
& $1.04^{\pm 0.51}$ & $0.97^{\pm 0.50}$ & $0.71^{\pm 0.48}$ & $0.66^{\pm 0.50}$
& $1.42^{\pm 0.64}$ & $1.41^{\pm 0.62}$ & $1.26^{\pm 0.68}$ & $1.18^{\pm 0.69}$ \\
$\text{Aug}_{\texttt{SA}}$
& $1.06^{\pm 0.51}$ & $0.97^{\pm 0.48}$ & $0.61^{\pm 0.55}$ & $\mathbf{0.51}^{\pm 0.52}$
& $1.20^{\pm 0.55}$ & $0.98^{\pm 0.45}$ & $\mathbf{0.66}^{\pm 0.50}$ & $0.58^{\pm 0.52}$ \\
$\text{Aug}_{\texttt{RN}}$
& $1.06^{\pm 0.51}$ & $0.98^{\pm 0.47}$ & $0.82^{\pm 0.46}$ & $0.62^{\pm 0.51}$
& $\mathbf{1.17}^{\pm 0.59}$ & $0.98^{\pm 0.47}$ & $0.69^{\pm 0.51}$ & $\mathbf{0.53}^{\pm 0.52}$ \\
\bottomrule
\end{tabular}
}
\end{table*}

\begin{table*}[h!]
\centering
\scriptsize
\setlength{\tabcolsep}{2pt}
\caption{Average number of UNSAT clauses ($\downarrow$) on K-Domset. Superscripts report the standard deviation across the 100 test instances.}
\label{tab:aug_inference_kdomset}
\resizebox{\textwidth}{!}{
\begin{tabular}{l||cccc||cccc}
\toprule
& \multicolumn{4}{c||}{Easy Dataset}
& \multicolumn{4}{c}{Medium Dataset} \\
\cmidrule(lr){2-5}\cmidrule(lr){6-9}
Method
& $\tau\!=\!1$ & $\tau\!=\!4$ & $\tau\!=\!32$ & $\tau\!=\!128$
& $\tau\!=\!1$ & $\tau\!=\!4$ & $\tau\!=\!32$ & $\tau\!=\!128$ \\
\midrule
\textbf{WalkSAT}
& $0.68^{\pm 0.58}$ & $0.55^{\pm 0.56}$ & $0.53^{\pm 0.56}$ & $0.53^{\pm 0.56}$
& $0.93^{\pm 0.74}$ & $0.63^{\pm 0.69}$ & $0.60^{\pm 0.68}$ & $0.60^{\pm 0.68}$ \\
\midrule
\multicolumn{9}{l}{$\textbf{GNN}_{\textbf{WalkSAT}}$} \\
$\texttt{Restarts}$
& $0.57^{\pm 0.57}$ & $0.55^{\pm 0.58}$ & $\mathbf{0.53}^{\pm 0.56}$ & $\mathbf{0.53}^{\pm 0.56}$
& $0.63^{\pm 0.71}$ & $\mathbf{0.62}^{\pm 0.69}$ & $0.62^{\pm 0.69}$ & $0.61^{\pm 0.69}$ \\
$\text{Aug}_{\texttt{AU\textsuperscript{+}}}$
& $0.58^{\pm 0.57}$ & $\mathbf{0.54}^{\pm 0.58}$ & $\mathbf{0.53}^{\pm 0.56}$ & $\mathbf{0.53}^{\pm 0.56}$
& $0.64^{\pm 0.70}$ & $0.64^{\pm 0.70}$ & $0.62^{\pm 0.69}$ & $0.62^{\pm 0.69}$ \\
$\text{Aug}_{\texttt{AU}}$
& $0.56^{\pm 0.57}$ & $\mathbf{0.54}^{\pm 0.58}$ & $\mathbf{0.53}^{\pm 0.56}$ & $\mathbf{0.53}^{\pm 0.56}$
& $0.66^{\pm 0.70}$ & $0.65^{\pm 0.70}$ & $0.62^{\pm 0.69}$ & $0.61^{\pm 0.69}$ \\
$\text{Aug}_{\texttt{CR}}$
& $0.58^{\pm 0.57}$ & $0.55^{\pm 0.56}$ & $0.54^{\pm 0.56}$ & $\mathbf{0.53}^{\pm 0.56}$
& $0.65^{\pm 0.70}$ & $0.65^{\pm 0.70}$ & $0.62^{\pm 0.69}$ & $0.61^{\pm 0.68}$ \\
$\text{Aug}_{\texttt{VE}}$
& $0.59^{\pm 0.57}$ & $0.59^{\pm 0.57}$ & $0.58^{\pm 0.57}$ & $0.56^{\pm 0.56}$
& $0.65^{\pm 0.70}$ & $0.65^{\pm 0.70}$ & $0.65^{\pm 0.70}$ & $0.65^{\pm 0.70}$ \\
$\text{Aug}_{\texttt{SA}}$
& $\mathbf{0.55}^{\pm 0.56}$ & $\mathbf{0.54}^{\pm 0.56}$ & $\mathbf{0.53}^{\pm 0.56}$ & $\mathbf{0.53}^{\pm 0.56}$
& $\mathbf{0.62}^{\pm 0.69}$ & $\mathbf{0.62}^{\pm 0.69}$ & $\mathbf{0.60}^{\pm 0.68}$ & $\mathbf{0.60}^{\pm 0.68}$ \\
$\text{Aug}_{\texttt{RN}}$
& $0.57^{\pm 0.57}$ & $0.55^{\pm 0.56}$ & $\mathbf{0.53}^{\pm 0.56}$ & $\mathbf{0.53}^{\pm 0.56}$
& $0.63^{\pm 0.71}$ & $\mathbf{0.62}^{\pm 0.71}$ & $0.61^{\pm 0.69}$ & $\mathbf{0.60}^{\pm 0.68}$ \\
\midrule
\multicolumn{9}{l}{$\textbf{GNN}_{\textbf{Base}}$} \\
$\texttt{Restarts}$
& $1.36^{\pm 0.77}$ & $1.08^{\pm 0.66}$ & $0.73^{\pm 0.60}$ & $0.67^{\pm 0.59}$
& $1.51^{\pm 0.92}$ & $1.25^{\pm 0.83}$ & $1.01^{\pm 0.72}$ & $0.93^{\pm 0.69}$ \\
$\text{Aug}_{\texttt{AU\textsuperscript{+}}}$
& $1.42^{\pm 0.75}$ & $1.21^{\pm 0.70}$ & $0.80^{\pm 0.65}$ & $0.64^{\pm 0.56}$
& $1.70^{\pm 0.97}$ & $1.58^{\pm 0.93}$ & $1.27^{\pm 0.89}$ & $1.01^{\pm 0.81}$ \\
$\text{Aug}_{\texttt{AU}}$
& $1.37^{\pm 0.71}$ & $1.00^{\pm 0.67}$ & $0.74^{\pm 0.54}$ & $0.62^{\pm 0.56}$
& $1.55^{\pm 0.88}$ & $1.34^{\pm 0.77}$ & $0.97^{\pm 0.74}$ & $0.77^{\pm 0.71}$ \\
$\text{Aug}_{\texttt{CR}}$
& $1.55^{\pm 0.83}$ & $1.43^{\pm 0.82}$ & $1.17^{\pm 0.74}$ & $0.96^{\pm 0.68}$
& $1.76^{\pm 1.02}$ & $1.74^{\pm 0.99}$ & $1.71^{\pm 0.98}$ & $1.65^{\pm 0.98}$ \\
$\text{Aug}_{\texttt{VE}}$
& $1.46^{\pm 0.72}$ & $1.25^{\pm 0.67}$ & $0.89^{\pm 0.57}$ & $0.72^{\pm 0.53}$
& $1.72^{\pm 0.96}$ & $1.64^{\pm 0.92}$ & $1.45^{\pm 0.82}$ & $1.32^{\pm 0.78}$ \\
$\text{Aug}_{\texttt{SA}}$
& $\mathbf{1.22}^{\pm 0.69}$ & $\mathbf{0.93}^{\pm 0.61}$ & $\mathbf{0.64}^{\pm 0.58}$ & $\mathbf{0.61}^{\pm 0.58}$
& $\mathbf{1.37}^{\pm 0.86}$ & $\mathbf{1.11}^{\pm 0.72}$ & $\mathbf{0.78}^{\pm 0.69}$ & $\mathbf{0.70}^{\pm 0.70}$ \\
$\text{Aug}_{\texttt{RN}}$
& $1.45^{\pm 0.77}$ & $1.18^{\pm 0.80}$ & $0.74^{\pm 0.66}$ & $0.68^{\pm 0.58}$
& $1.60^{\pm 0.94}$ & $1.34^{\pm 0.86}$ & $1.12^{\pm 0.84}$ & $0.92^{\pm 0.75}$ \\
\bottomrule
\end{tabular}
}
\end{table*}

\vfill\null
\clearpage
\null\vfill

\begin{table*}[h!]
\centering
\scriptsize
\setlength{\tabcolsep}{2pt}
\caption{Average number of UNSAT clauses ($\downarrow$) on K-Vercov. Superscripts report the standard deviation across the 100 test instances.}
\label{tab:aug_inference_kvercov}
\resizebox{\textwidth}{!}{
\begin{tabular}{l||cccc||cccc}
\toprule
& \multicolumn{4}{c||}{Easy Dataset}
& \multicolumn{4}{c}{Medium Dataset} \\
\cmidrule(lr){2-5}\cmidrule(lr){6-9}
Method
& $\tau\!=\!1$ & $\tau\!=\!4$ & $\tau\!=\!32$ & $\tau\!=\!128$
& $\tau\!=\!1$ & $\tau\!=\!4$ & $\tau\!=\!32$ & $\tau\!=\!128$ \\
\midrule
\textbf{WalkSAT}
& $0.83^{\pm 0.68}$ & $0.61^{\pm 0.68}$ & $0.60^{\pm 0.68}$ & $0.60^{\pm 0.68}$
& $1.07^{\pm 1.01}$ & $0.77^{\pm 0.91}$ & $0.74^{\pm 0.91}$ & $0.74^{\pm 0.91}$ \\
\midrule
\multicolumn{9}{l}{$\textbf{GNN}_{\textbf{WalkSAT}}$} \\
$\texttt{Restarts}$
& $0.66^{\pm 0.73}$ & $\mathbf{0.62}^{\pm 0.69}$ & $0.61^{\pm 0.68}$ & $0.61^{\pm 0.68}$
& $\mathbf{0.92}^{\pm 1.06}$ & $\mathbf{0.86}^{\pm 1.03}$ & $0.85^{\pm 1.04}$ & $0.84^{\pm 1.01}$ \\
$\text{Aug}_{\texttt{AU\textsuperscript{+}}}$
& $0.69^{\pm 0.72}$ & $0.68^{\pm 0.72}$ & $0.64^{\pm 0.70}$ & $0.61^{\pm 0.68}$
& $0.95^{\pm 1.06}$ & $0.95^{\pm 1.06}$ & $0.95^{\pm 1.06}$ & $0.95^{\pm 1.06}$ \\
$\text{Aug}_{\texttt{AU}}$
& $\mathbf{0.65}^{\pm 0.70}$ & $0.64^{\pm 0.70}$ & $0.61^{\pm 0.69}$ & $\mathbf{0.60}^{\pm 0.68}$
& $0.93^{\pm 1.03}$ & $0.90^{\pm 1.02}$ & $0.89^{\pm 1.01}$ & $0.85^{\pm 1.01}$ \\
$\text{Aug}_{\texttt{CR}}$
& $0.71^{\pm 0.73}$ & $0.70^{\pm 0.73}$ & $0.68^{\pm 0.72}$ & $0.65^{\pm 0.72}$
& $\mathbf{0.92}^{\pm 1.06}$ & $0.92^{\pm 1.06}$ & $0.92^{\pm 1.06}$ & $0.92^{\pm 1.06}$ \\
$\text{Aug}_{\texttt{VE}}$
& $0.70^{\pm 0.73}$ & $0.70^{\pm 0.73}$ & $0.68^{\pm 0.72}$ & $0.67^{\pm 0.71}$
& $0.95^{\pm 1.07}$ & $0.95^{\pm 1.07}$ & $0.95^{\pm 1.07}$ & $0.95^{\pm 1.07}$ \\
$\text{Aug}_{\texttt{SA}}$
& $\mathbf{0.65}^{\pm 0.70}$ & $0.63^{\pm 0.71}$ & $0.62^{\pm 0.69}$ & $\mathbf{0.60}^{\pm 0.68}$
& $0.96^{\pm 1.05}$ & $0.95^{\pm 1.03}$ & $\mathbf{0.82}^{\pm 0.95}$ & $\mathbf{0.77}^{\pm 0.93}$ \\
$\text{Aug}_{\texttt{RN}}$
& $0.68^{\pm 0.71}$ & $0.63^{\pm 0.69}$ & $\mathbf{0.60}^{\pm 0.68}$ & $\mathbf{0.60}^{\pm 0.68}$
& $0.94^{\pm 1.03}$ & $0.93^{\pm 1.01}$ & $0.84^{\pm 0.93}$ & $0.80^{\pm 0.93}$ \\
\midrule
\multicolumn{9}{l}{$\textbf{GNN}_{\textbf{Base}}$} \\
$\texttt{Restarts}$
& $\mathbf{1.70}^{\pm 0.92}$ & $\mathbf{1.37}^{\pm 0.92}$ & $\mathbf{0.96}^{\pm 0.78}$ & $\mathbf{0.84}^{\pm 0.75}$
& $1.79^{\pm 1.27}$ & $1.61^{\pm 1.06}$ & $1.49^{\pm 0.99}$ & $1.44^{\pm 0.98}$ \\
$\text{Aug}_{\texttt{AU\textsuperscript{+}}}$
& $2.02^{\pm 1.07}$ & $1.96^{\pm 1.12}$ & $1.75^{\pm 1.19}$ & $1.69^{\pm 1.23}$
& $1.93^{\pm 1.27}$ & $1.75^{\pm 1.05}$ & $1.43^{\pm 1.08}$ & $1.21^{\pm 1.05}$ \\
$\text{Aug}_{\texttt{AU}}$
& $1.90^{\pm 1.09}$ & $1.65^{\pm 1.12}$ & $1.21^{\pm 0.97}$ & $0.93^{\pm 0.84}$
& $2.01^{\pm 1.40}$ & $1.92^{\pm 1.40}$ & $1.58^{\pm 1.04}$ & $1.40^{\pm 0.96}$ \\
$\text{Aug}_{\texttt{CR}}$
& $2.06^{\pm 1.07}$ & $2.04^{\pm 1.08}$ & $1.95^{\pm 1.14}$ & $1.84^{\pm 1.19}$
& $2.02^{\pm 1.41}$ & $1.97^{\pm 1.37}$ & $1.75^{\pm 1.13}$ & $1.41^{\pm 1.13}$ \\
$\text{Aug}_{\texttt{VE}}$
& $2.01^{\pm 1.10}$ & $1.90^{\pm 1.11}$ & $1.71^{\pm 1.09}$ & $1.55^{\pm 1.10}$
& $2.02^{\pm 1.37}$ & $2.02^{\pm 1.37}$ & $1.99^{\pm 1.27}$ & $1.98^{\pm 1.26}$ \\
$\text{Aug}_{\texttt{SA}}$
& $1.93^{\pm 1.06}$ & $1.61^{\pm 1.11}$ & $1.28^{\pm 1.05}$ & $0.98^{\pm 0.92}$
& $1.81^{\pm 1.24}$ & $1.57^{\pm 1.07}$ & $1.19^{\pm 0.98}$ & $1.01^{\pm 0.96}$ \\
$\text{Aug}_{\texttt{RN}}$
& $2.04^{\pm 1.06}$ & $1.98^{\pm 1.07}$ & $1.69^{\pm 1.21}$ & $1.52^{\pm 1.23}$
& $\mathbf{1.69}^{\pm 1.08}$ & $\mathbf{1.47}^{\pm 1.09}$ & $\mathbf{1.10}^{\pm 1.02}$ & $\mathbf{0.97}^{\pm 0.96}$ \\
\bottomrule
\end{tabular}
}
\end{table*}

\begin{table*}[h!]
\centering
\scriptsize
\setlength{\tabcolsep}{2pt}
\caption{Average number of UNSAT clauses ($\downarrow$) on PS. Superscripts report the standard deviation across the 100 test instances.}
\label{tab:aug_inference_ps}
\resizebox{\textwidth}{!}{
\begin{tabular}{l||cccc||cccc}
\toprule
& \multicolumn{4}{c||}{Easy Dataset}
& \multicolumn{4}{c}{Medium Dataset} \\
\cmidrule(lr){2-5}\cmidrule(lr){6-9}
Method
& $\tau\!=\!1$ & $\tau\!=\!4$ & $\tau\!=\!32$ & $\tau\!=\!128$
& $\tau\!=\!1$ & $\tau\!=\!4$ & $\tau\!=\!32$ & $\tau\!=\!128$ \\
\midrule
\textbf{WalkSAT}
& $1.30^{\pm 1.62}$ & $0.89^{\pm 1.21}$ & $0.80^{\pm 1.03}$ & $0.80^{\pm 1.03}$
& $8.50^{\pm 12.50}$ & $6.78^{\pm 10.90}$ & $5.40^{\pm 9.24}$ & $4.96^{\pm 8.71}$ \\
\midrule
\multicolumn{9}{l}{$\textbf{GNN}_{\textbf{WalkSAT}}$} \\
$\texttt{Restarts}$
& $1.34^{\pm 1.43}$ & $1.12^{\pm 1.31}$ & $\mathbf{0.91}^{\pm 1.16}$ & $\mathbf{0.84}^{\pm 1.09}$
& $5.89^{\pm 6.63}$ & $5.63^{\pm 6.52}$ & $5.20^{\pm 6.34}$ & $5.06^{\pm 6.29}$ \\
$\text{Aug}_{\texttt{AU\textsuperscript{+}}}$
& $1.31^{\pm 1.45}$ & $\mathbf{1.09}^{\pm 1.32}$ & $0.92^{\pm 1.13}$ & $0.85^{\pm 1.10}$
& $5.85^{\pm 6.52}$ & $\mathbf{5.40}^{\pm 6.34}$ & $\mathbf{4.77}^{\pm 6.20}$ & $4.53^{\pm 6.09}$ \\
$\text{Aug}_{\texttt{AU}}$
& $1.35^{\pm 1.47}$ & $1.13^{\pm 1.29}$ & $0.92^{\pm 1.10}$ & $0.85^{\pm 1.06}$
& $5.91^{\pm 6.53}$ & $5.63^{\pm 6.53}$ & $5.02^{\pm 6.22}$ & $4.72^{\pm 6.12}$ \\
$\text{Aug}_{\texttt{CR}}$
& $\mathbf{1.28}^{\pm 1.40}$ & $1.13^{\pm 1.32}$ & $0.97^{\pm 1.18}$ & $0.88^{\pm 1.09}$
& $5.92^{\pm 6.81}$ & $5.56^{\pm 6.58}$ & $5.08^{\pm 6.30}$ & $4.83^{\pm 6.16}$ \\
$\text{Aug}_{\texttt{VE}}$
& $1.37^{\pm 1.54}$ & $1.19^{\pm 1.35}$ & $1.01^{\pm 1.23}$ & $0.91^{\pm 1.13}$
& $6.11^{\pm 6.75}$ & $5.95^{\pm 6.72}$ & $5.60^{\pm 6.49}$ & $5.38^{\pm 6.33}$ \\
$\text{Aug}_{\texttt{SA}}$
& $1.32^{\pm 1.42}$ & $1.12^{\pm 1.27}$ & $0.93^{\pm 1.13}$ & $0.87^{\pm 1.12}$
& $\mathbf{5.78}^{\pm 6.65}$ & $5.50^{\pm 6.54}$ & $4.84^{\pm 6.10}$ & $4.63^{\pm 6.07}$ \\
$\text{Aug}_{\texttt{RN}}$
& $1.37^{\pm 1.47}$ & $1.18^{\pm 1.39}$ & $0.92^{\pm 1.14}$ & $0.85^{\pm 1.07}$
& $5.86^{\pm 6.57}$ & $5.57^{\pm 6.52}$ & $4.93^{\pm 6.31}$ & $\mathbf{4.52}^{\pm 6.18}$ \\
\midrule
\multicolumn{9}{l}{$\textbf{GNN}_{\textbf{Base}}$} \\
$\texttt{Restarts}$
& $\mathbf{1.86}^{\pm 1.70}$ & $1.65^{\pm 1.59}$ & $1.27^{\pm 1.33}$ & $1.09^{\pm 1.21}$
& $10.29^{\pm 8.63}$ & $9.40^{\pm 8.24}$ & $8.41^{\pm 8.04}$ & $8.00^{\pm 7.92}$ \\
$\text{Aug}_{\texttt{AU\textsuperscript{+}}}$
& $1.87^{\pm 1.69}$ & $1.63^{\pm 1.52}$ & $1.17^{\pm 1.30}$ & $1.10^{\pm 1.23}$
& $10.34^{\pm 8.87}$ & $9.34^{\pm 8.25}$ & $\mathbf{7.70}^{\pm 7.48}$ & $\mathbf{7.00}^{\pm 7.15}$ \\
$\text{Aug}_{\texttt{AU}}$
& $1.99^{\pm 1.83}$ & $1.63^{\pm 1.61}$ & $1.22^{\pm 1.31}$ & $1.12^{\pm 1.22}$
& $10.40^{\pm 8.93}$ & $9.60^{\pm 8.38}$ & $8.24^{\pm 7.90}$ & $7.50^{\pm 7.39}$ \\
$\text{Aug}_{\texttt{CR}}$
& $1.95^{\pm 1.78}$ & $1.68^{\pm 1.56}$ & $1.18^{\pm 1.33}$ & $1.06^{\pm 1.20}$
& $10.42^{\pm 8.96}$ & $9.43^{\pm 8.27}$ & $7.95^{\pm 7.59}$ & $7.18^{\pm 7.25}$ \\
$\text{Aug}_{\texttt{VE}}$
& $1.88^{\pm 1.72}$ & $1.65^{\pm 1.60}$ & $1.23^{\pm 1.38}$ & $1.10^{\pm 1.30}$
& $10.91^{\pm 8.97}$ & $10.63^{\pm 8.86}$ & $9.68^{\pm 8.19}$ & $9.09^{\pm 7.96}$ \\
$\text{Aug}_{\texttt{SA}}$
& $1.92^{\pm 1.73}$ & $1.60^{\pm 1.56}$ & $\mathbf{1.16}^{\pm 1.27}$ & $\mathbf{1.02}^{\pm 1.15}$
& $10.20^{\pm 8.69}$ & $\mathbf{9.21}^{\pm 8.52}$ & $7.83^{\pm 7.82}$ & $7.24^{\pm 7.62}$ \\
$\text{Aug}_{\texttt{RN}}$
& $1.89^{\pm 1.67}$ & $\mathbf{1.56}^{\pm 1.41}$ & $1.18^{\pm 1.26}$ & $1.06^{\pm 1.20}$
& $\mathbf{10.15}^{\pm 8.58}$ & $9.24^{\pm 8.31}$ & $7.88^{\pm 7.86}$ & $7.36^{\pm 7.60}$ \\
\bottomrule
\end{tabular}
}
\end{table*}

\vfill\null
\clearpage
\null\vfill

\begin{table*}[h!]
\centering
\scriptsize
\setlength{\tabcolsep}{2pt}
\caption{Average number of UNSAT clauses ($\downarrow$) on SR. Superscripts report the standard deviation across the 100 test instances.}
\label{tab:aug_inference_sr}
\resizebox{\textwidth}{!}{
\begin{tabular}{l||cccc||cccc}
\toprule
& \multicolumn{4}{c||}{Easy Dataset}
& \multicolumn{4}{c}{Medium Dataset} \\
\cmidrule(lr){2-5}\cmidrule(lr){6-9}
Method
& $\tau\!=\!1$ & $\tau\!=\!4$ & $\tau\!=\!32$ & $\tau\!=\!128$
& $\tau\!=\!1$ & $\tau\!=\!4$ & $\tau\!=\!32$ & $\tau\!=\!128$ \\
\midrule
\textbf{WalkSAT}
& $0.88^{\pm 0.77}$ & $0.53^{\pm 0.52}$ & $0.50^{\pm 0.50}$ & $0.50^{\pm 0.50}$
& $2.25^{\pm 1.57}$ & $1.12^{\pm 0.77}$ & $0.67^{\pm 0.47}$ & $0.53^{\pm 0.50}$ \\
\midrule
\multicolumn{9}{l}{$\textbf{GNN}_{\textbf{WalkSAT}}$} \\
$\texttt{Restarts}$
& $0.78^{\pm 0.60}$ & $0.73^{\pm 0.58}$ & $0.60^{\pm 0.49}$ & $0.57^{\pm 0.50}$
& $1.53^{\pm 0.88}$ & $1.40^{\pm 0.77}$ & $1.21^{\pm 0.70}$ & $1.15^{\pm 0.67}$ \\
$\text{Aug}_{\texttt{AU\textsuperscript{+}}}$
& $0.79^{\pm 0.57}$ & $\mathbf{0.66}^{\pm 0.54}$ & $0.59^{\pm 0.51}$ & $0.55^{\pm 0.50}$
& $1.42^{\pm 0.81}$ & $1.24^{\pm 0.79}$ & $\mathbf{0.95}^{\pm 0.59}$ & $\mathbf{0.84}^{\pm 0.56}$ \\
$\text{Aug}_{\texttt{AU}}$
& $0.79^{\pm 0.57}$ & $0.68^{\pm 0.55}$ & $0.56^{\pm 0.50}$ & $\mathbf{0.54}^{\pm 0.50}$
& $1.52^{\pm 0.95}$ & $1.35^{\pm 0.90}$ & $1.00^{\pm 0.64}$ & $0.89^{\pm 0.55}$ \\
$\text{Aug}_{\texttt{CR}}$
& $0.79^{\pm 0.61}$ & $0.70^{\pm 0.58}$ & $0.58^{\pm 0.50}$ & $0.55^{\pm 0.50}$
& $1.47^{\pm 0.83}$ & $1.29^{\pm 0.70}$ & $1.11^{\pm 0.63}$ & $0.97^{\pm 0.64}$ \\
$\text{Aug}_{\texttt{VE}}$
& $0.80^{\pm 0.62}$ & $0.70^{\pm 0.54}$ & $0.59^{\pm 0.49}$ & $0.57^{\pm 0.50}$
& $1.60^{\pm 0.97}$ & $1.60^{\pm 0.97}$ & $1.55^{\pm 0.96}$ & $1.49^{\pm 0.95}$ \\
$\text{Aug}_{\texttt{SA}}$
& $\mathbf{0.75}^{\pm 0.58}$ & $0.68^{\pm 0.53}$ & $0.57^{\pm 0.50}$ & $0.55^{\pm 0.50}$
& $\mathbf{1.40}^{\pm 0.82}$ & $\mathbf{1.21}^{\pm 0.66}$ & $1.06^{\pm 0.57}$ & $0.93^{\pm 0.56}$ \\
$\text{Aug}_{\texttt{RN}}$
& $0.82^{\pm 0.63}$ & $0.69^{\pm 0.58}$ & $\mathbf{0.55}^{\pm 0.50}$ & $\mathbf{0.54}^{\pm 0.50}$
& $1.56^{\pm 0.84}$ & $1.43^{\pm 0.82}$ & $1.13^{\pm 0.68}$ & $0.98^{\pm 0.59}$ \\
\midrule
\multicolumn{9}{l}{$\textbf{GNN}_{\textbf{Base}}$} \\
$\texttt{Restarts}$
& $\mathbf{1.58}^{\pm 0.97}$ & $1.31^{\pm 0.79}$ & $1.00^{\pm 0.64}$ & $0.85^{\pm 0.59}$
& $7.17^{\pm 2.87}$ & $\mathbf{6.30}^{\pm 2.49}$ & $5.18^{\pm 2.16}$ & $4.55^{\pm 2.07}$ \\
$\text{Aug}_{\texttt{AU\textsuperscript{+}}}$
& $1.72^{\pm 1.11}$ & $1.33^{\pm 0.85}$ & $0.95^{\pm 0.67}$ & $0.82^{\pm 0.59}$
& $7.24^{\pm 2.81}$ & $6.48^{\pm 2.63}$ & $\mathbf{5.02}^{\pm 2.17}$ & $\mathbf{4.38}^{\pm 2.03}$ \\
$\text{Aug}_{\texttt{AU}}$
& $1.62^{\pm 1.03}$ & $1.31^{\pm 0.87}$ & $1.02^{\pm 0.68}$ & $0.86^{\pm 0.59}$
& $7.29^{\pm 2.86}$ & $6.41^{\pm 2.64}$ & $5.15^{\pm 2.43}$ & $4.73^{\pm 2.26}$ \\
$\text{Aug}_{\texttt{CR}}$
& $1.62^{\pm 0.94}$ & $1.33^{\pm 0.83}$ & $0.99^{\pm 0.64}$ & $\mathbf{0.77}^{\pm 0.58}$
& $7.28^{\pm 3.05}$ & $6.43^{\pm 2.73}$ & $5.21^{\pm 2.25}$ & $4.55^{\pm 2.14}$ \\
$\text{Aug}_{\texttt{VE}}$
& $1.74^{\pm 1.02}$ & $1.51^{\pm 0.92}$ & $1.08^{\pm 0.72}$ & $0.89^{\pm 0.62}$
& $7.90^{\pm 3.22}$ & $7.77^{\pm 3.17}$ & $7.29^{\pm 3.05}$ & $6.72^{\pm 2.94}$ \\
$\text{Aug}_{\texttt{SA}}$
& $1.65^{\pm 0.96}$ & $\mathbf{1.26}^{\pm 0.82}$ & $0.94^{\pm 0.68}$ & $0.81^{\pm 0.56}$
& $\mathbf{7.03}^{\pm 2.87}$ & $6.35^{\pm 2.59}$ & $5.10^{\pm 2.25}$ & $4.46^{\pm 1.93}$ \\
$\text{Aug}_{\texttt{RN}}$
& $1.65^{\pm 1.04}$ & $1.35^{\pm 0.85}$ & $\mathbf{0.92}^{\pm 0.63}$ & $0.80^{\pm 0.59}$
& $7.30^{\pm 2.93}$ & $6.34^{\pm 2.65}$ & $5.10^{\pm 2.28}$ & $4.45^{\pm 2.06}$ \\
\bottomrule
\end{tabular}
}
\end{table*}

\vfill\null
\clearpage

\newpage
\section*{NeurIPS Paper Checklist}

\begin{enumerate}

\item {\bf Claims}
    \item[] Question: Do the main claims made in the abstract and introduction accurately reflect the paper's contributions and scope?
    \item[] Answer: \answerYes{} %
    \item[] Justification: Yes, all claims are either theoretically or empirically validated.

\item {\bf Limitations}
    \item[] Question: Does the paper discuss the limitations of the work performed by the authors?
    \item[] Answer: \answerYes{} %
    \item[] Justification: Section~\ref{sec:limitations} explicitly discusses the present paper's limitations.

\item {\bf Theory assumptions and proofs}
    \item[] Question: For each theoretical result, does the paper provide the full set of assumptions and a complete (and correct) proof?
    \item[] Answer: \answerYes{} %
    \item[] Justification: The full set of assumptions and a complete proof are provided in either the main paper or the appendix.

    \item {\bf Experimental result reproducibility}
    \item[] Question: Does the paper fully disclose all the information needed to reproduce the main experimental results of the paper to the extent that it affects the main claims and/or conclusions of the paper (regardless of whether the code and data are provided or not)?
    \item[] Answer: \answerYes{} %
    \item[] Justification: The paper provides detailed descriptions of the experiments in the Appendix.

\item {\bf Open access to data and code}
    \item[] Question: Does the paper provide open access to the data and code, with sufficient instructions to faithfully reproduce the main experimental results, as described in supplemental material?
    \item[] Answer: \answerNo{} %
    \item[] Justification: We provide detailed explanations of the experimental setup, and upon publication we plan to release the code.

\item {\bf Experimental setting/details}
    \item[] Question: Does the paper specify all the training and test details (e.g., data splits, hyperparameters, how they were chosen, type of optimizer) necessary to understand the results?
    \item[] Answer: \answerYes{} %
    \item[] Justification: The experiments section specifies the benchmark families, the number of formulas per family and difficulty, whether a sigmoid is used, the initialization, the optimizer and the learning rate.

\item {\bf Experiment statistical significance}
    \item[] Question: Does the paper report error bars suitably and correctly defined or other appropriate information about the statistical significance of the experiments?
    \item[] Answer: \answerYes{} %
    \item[] Justification: Tables~\ref{tab:aug_inference_3sat}--\ref{tab:aug_inference_sr} report means with standard deviations across 100 test instances per dataset and difficulty level. The direct-optimization tables specify the corresponding means and standard deviations over instances.

\item {\bf Experiments compute resources}
    \item[] Question: For each experiment, does the paper provide sufficient information on the computer resources (type of compute workers, memory, time of execution) needed to reproduce the experiments?
    \item[] Answer: \answerNo{} %
    \item[] Justification: We report the main experimental setup and hardware used for the main experiments. Appendix~\ref{sec:runtime-measurements} contains a partial runtime breakdown on a representative subset of instances. However, we did not track the memory and total runtime across all experiments.

\item {\bf Code of ethics}
    \item[] Question: Does the research conducted in the paper conform, in every respect, with the NeurIPS Code of Ethics \url{https://neurips.cc/public/EthicsGuidelines}?
    \item[] Answer: \answerYes{} %
    \item[] Justification: This paper is methodological in scope and does not involve human subjects, hidden data collection, or anonymity-breaking disclosures.

\item {\bf Broader impacts}
    \item[] Question: Does the paper discuss both potential positive societal impacts and negative societal impacts of the work performed?
    \item[] Answer: \answerNA{} %
    \item[] Justification: This paper studies theoretical properties of gradient-based SAT solving. Any broader impact is therefore indirect and depends on future uses of these techniques.

\item {\bf Safeguards}
    \item[] Question: Does the paper describe safeguards that have been put in place for responsible release of data or models that have a high risk for misuse (e.g., pre-trained language models, image generators, or scraped datasets)?
    \item[] Answer: \answerNA{} %
    \item[] Justification: This paper does not release models, datasets, or other assets that create a special misuse risk.

\item {\bf Licenses for existing assets}
    \item[] Question: Are the creators or original owners of assets (e.g., code, data, models), used in the paper, properly credited and are the license and terms of use explicitly mentioned and properly respected?
    \item[] Answer: \answerNA{} %
    \item[] Justification: We use our own code and generate all experimental instances ourselves. We cite G4SATBench~\citep{li2023g4satbench} for its benchmark families but do not reuse its released datasets or code.

\item {\bf New assets}
    \item[] Question: Are new assets introduced in the paper well documented and is the documentation provided alongside the assets?
    \item[] Answer: \answerNA{} %
    \item[] Justification: The paper does not release new assets.

\item {\bf Crowdsourcing and research with human subjects}
    \item[] Question: For crowdsourcing experiments and research with human subjects, does the paper include the full text of instructions given to participants and screenshots, if applicable, as well as details about compensation (if any)?
    \item[] Answer: \answerNA{} %
    \item[] Justification: The paper does not involve crowdsourcing or research with human subjects.

\item {\bf Institutional review board (IRB) approvals or equivalent for research with human subjects}
    \item[] Question: Does the paper describe potential risks incurred by study participants, whether such risks were disclosed to the subjects, and whether Institutional Review Board (IRB) approvals (or an equivalent approval/review based on the requirements of your country or institution) were obtained?
    \item[] Answer: \answerNA{} %
    \item[] Justification: This paper does not involve crowdsourcing or research with human subjects.

\item {\bf Declaration of LLM usage}
    \item[] Question: Does the paper describe the usage of LLMs if it is an important, original, or non-standard component of the core methods in this research? Note that if the LLM is used only for writing, editing, or formatting purposes and does \emph{not} impact the core methodology, scientific rigor, or originality of the research, declaration is not required.
    \item[] Answer: \answerNA{} %
    \item[] Justification: LLMs are not part of the paper's core method, and no non-standard methodological use of LLMs is claimed in the research content.

\end{enumerate}

\end{document}